\documentclass[twoside,11pt]{article}

\usepackage{blindtext}
\usepackage{graphicx}
\usepackage{float}
\usepackage{tikz} 
\usetikzlibrary{matrix, arrows.meta, positioning, decorations.pathreplacing, calc}
\usepackage{subfigure}
\usepackage{booktabs} 

\usepackage{floatflt} 
\usepackage{adjustbox}
\usetikzlibrary{matrix,arrows.meta}
\usepackage{wrapfig}
\usepackage{tabularx,array}

\usepackage{amsmath}
\usepackage{amssymb}
\usepackage{mathtools}
\usepackage{amsthm}
\usepackage{dsfont} 
\newcommand{\E}{\mathbb E}
\newcommand{\N}{\mathbb N}

\usepackage[nohyperref, preprint]{jmlr2e}

\usepackage{algorithm}
\usepackage{algorithmic}
\usepackage{hyperref}

\usepackage[capitalize,noabbrev]{cleveref}
\theoremstyle{plain}
\newtheorem{assumption}[theorem]{Assumption}

\renewenvironment{proof}
  {\par\noindent\textbf{Proof}\ }
  {\hfill\BlackBox\par\vspace{2mm}}

\usepackage{lastpage}
\jmlrheading{X}{2026}{1-\pageref{LastPage}}{MM/YYYY}{MM/YYYY}{MM/YYYY}{Benedikt Wille, Simon Weissmann, Tilman Aach, Sebastian Kassing, Leif Döring}

\ShortHeadings{Target Update Schedules in Q-learning}{Wille, Weissmann, Aach, Kassing, Döring}
\firstpageno{1}

\begin{document}

\title{On Target Update Schedules in Q-learning Under Independent and Markovian Sampling}

\author{\name Benedikt Wille \email benedikt.wille@uni-mannheim.de \\
       \addr Institute for Mathematics, University of Mannheim, Mannheim, Germany
       \AND
       \name Simon Weissmann \email simon.weissmann@uni-mannheim.de \\
       \addr Institute for Mathematics, University of Mannheim, Mannheim, Germany
       \AND
       \name Tilman Aach \email tilman.aach@uni-mannheim.de \\
       \addr Institute for Mathematics, University of Mannheim, Mannheim, Germany
       \AND
       \name Sebastian Kassing \email kassing@uni-wuppertal.de \\
       \addr Department of Mathematics \& Informatics, University of Wuppertal, Wuppertal, Germany
       \AND
       \name Leif Döring \email leif.doering@uni-mannheim.de \\
       \addr Institute for Mathematics, University of Mannheim, Mannheim, Germany
       \AND
       }
       
\editor{Action Editor}

\maketitle
\renewcommand\thefootnote{}\footnote{Preprint. Under review at the Journal of Machine Learning Research (JMLR).}
\addtocounter{footnote}{-1}

\begin{abstract}   
The target network update frequency (TUF) is a central stabilization mechanism in (deep) Q-learning. However, its selection remains poorly understood and it is often treated as a tunable hyperparameter rather than a principled design decision. This work provides a theoretical analysis of target fixing in tabular Q-learning through the lens of approximate dynamic programming. We view periodic Q-learning as a nested optimization scheme in which each outer iteration applies an inexact Bellman optimality operator, approximated by a generic inner loop optimizer. Specializing to stochastic gradient descent, we establish finite-time convergence bounds for exogenous asynchronous sampling with uniformly lower bounded probabilities and for Markov trajectories under uniform reachability, without stationary initialization or mixing-time burn-in. State-action dependent stepsizes retain the error rate without MDP-dependent coefficient calibration. Lower-bound examples establish that key dependencies of the inner loop bounds are unavoidable. Our results explicitly characterize the bias-variance trade-off induced by the target update period and provide a principled schedule for this hyperparameter. Optimizing the resulting inner--outer error bound yields geometrically decreasing TUFs and removes the additional logarithmic accuracy dependence in the corresponding fixed-period sample-complexity bound. This allocation is quasi-optimal for the derived bound.
\end{abstract}


\section{Introduction}
\label{sec:Intro}

\begin{figure*}[!b]
\vspace{-0mm}
\begin{center}
\includegraphics[width=0.475\textwidth]{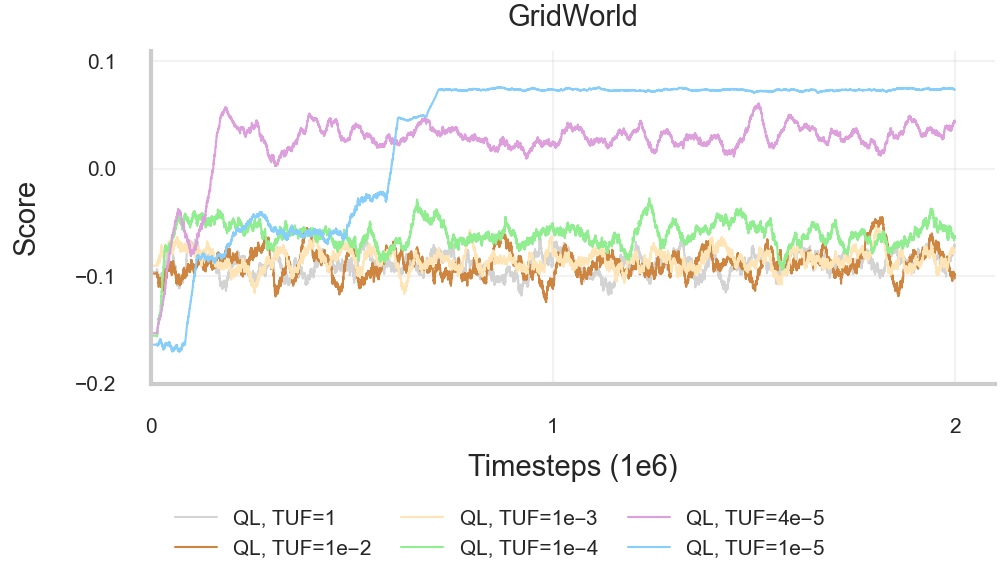}
\includegraphics[width=0.475\textwidth]{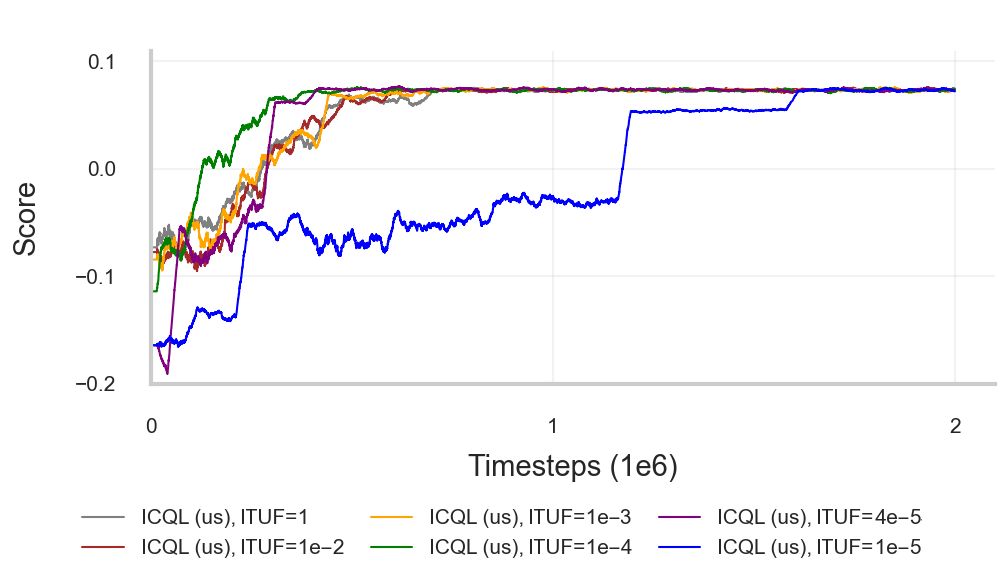}
\caption{Q-learning with target freezing on a GridWorld from Appendix~\ref{app:GW}, with constant TUFs (left) and decreasing TUFs (right) starting from the same initial values. State-action paris are sampled with uniformly lower bounded probabilities, and the theory-guided learning rate $1/(1+k/(2|\mathcal{S}||\mathcal{A}|))$ is restarted in each target-freezing interval.
}\label{fig:Intro}
\end{center}
\end{figure*}

Reinforcement learning (RL) is a powerful framework for sequential decision-making, allowing agents to learn optimal behavior through interaction with their environment \citep{Sutton1998}. Many successful RL algorithms are rooted in dynamic programming (DP), which takes advantage of the recursive structure of value functions to solve Markov decision processes (MDPs) \citep{puterman2014markov}. For instance, value iteration learns an optimal action-value function from which an optimal policy can be inferred by repeatedly applying the Bellman optimality operator $T^*Q(s,a)=\mathbb E_{s,a}[R+\gamma\max_{a'}Q(S',a')]$. However, DP algorithms require explicit knowledge of transition dynamics, motivating approximate dynamic programming (ADP) methods. Among approximate DP approaches, variants of Q-learning \cite{Watkins1992} are particularly influential, offering a model-free method to approximate these Bellman updates using sampled transitions. Its appeal lies in the simplicity: temporal-difference updates bootstrap value estimates without an explicit environment model. Despite convergence guarantees in the tabular case, Q-learning is unstable with function approximation, especially neural networks, due to the deadly triad of approximation, bootstrapping, and off-policy learning. Deep Q-Networks (DQN) mitigate these issues through experience replay and a target network \citep{mnih2015humanlevel}. The target network, a periodically fixed copy of the Q-network, helps to de-correlate targets from current parameters. In tabular form, fixed target Q-learning is defined as
\begin{align*}
Q(s,a) \leftarrow Q(s,a) + \alpha\big(\underbrace{r + \gamma \max_{a'} Q^-(s',a')}_{\mathrm{target}} - Q(s,a)\big),
\end{align*}
where the fixed target matrix $Q^-$ is overwritten with $Q$ every $K$ steps. We will abbreviate the target update frequency $\tfrac{1}{K}$ by TUF. From an ADP perspective, observe that for fixed $Q^-$ the target has conditional expectation $T^*Q^-(s,a)$. Hence, while standard Q-learning can be viewed as taking one stochastic gradient descent (SGD) step with the current estimate held fixed in the target, keeping that target fixed for $K$ updates instead gives $K$ SGD steps for a frozen-target regression problem (see Section~\ref{sec:preliminaries} below). Increasing $K$ thus allows for more accurate approximation of individual Bellman updates at the expense of performing fewer such updates for a given sample budget.
In the schemes analyzed here, the stepsize clock restarts at each target update. We therefore interpret the choice of TUF as a multilevel design problem and ask how fitting effort should be distributed across target cycles.

\emph{Can convergence of Q-learning be improved by systematically \emph{varying} the degree of temporal separation between current estimates and bootstrap targets?}

Our analysis supports a positive answer: geometrically decreasing TUFs improve the accuracy dependence of the derived sample-complexity bound relative to the corresponding fixed-period choice. Before going into the theory, let us consider an illustrative experiment shown in Figure \ref{fig:Intro}. We consider tabular Q-learning with target fixing (standard Q-learning with constant learning rate is TUF=1) on a tabular GridWorld example. More details are given in Appendix~\ref{sec:numerics}. The plots illustrate that high TUFs sometimes fail entirely, medium frequencies learn quickly but plateau, and low frequencies learn slowly but successfully. Related work in deep Q-learning has reported similar sensitivity of performance to the choice of the TUF \cite{9544323,hernandezgarcia2019understandingmultistepdeepreinforcement,sun_adaptive_2023,asadi2023resetting}. From the ADP point of view, the contractive nature of Bellman operators gives a simple intuition that is made rigorous in Section \ref{sec:cycle-design}:

\begin{wrapfigure}{r}{0.4\columnwidth}
\vspace{-2mm}
\includegraphics[scale=0.18]{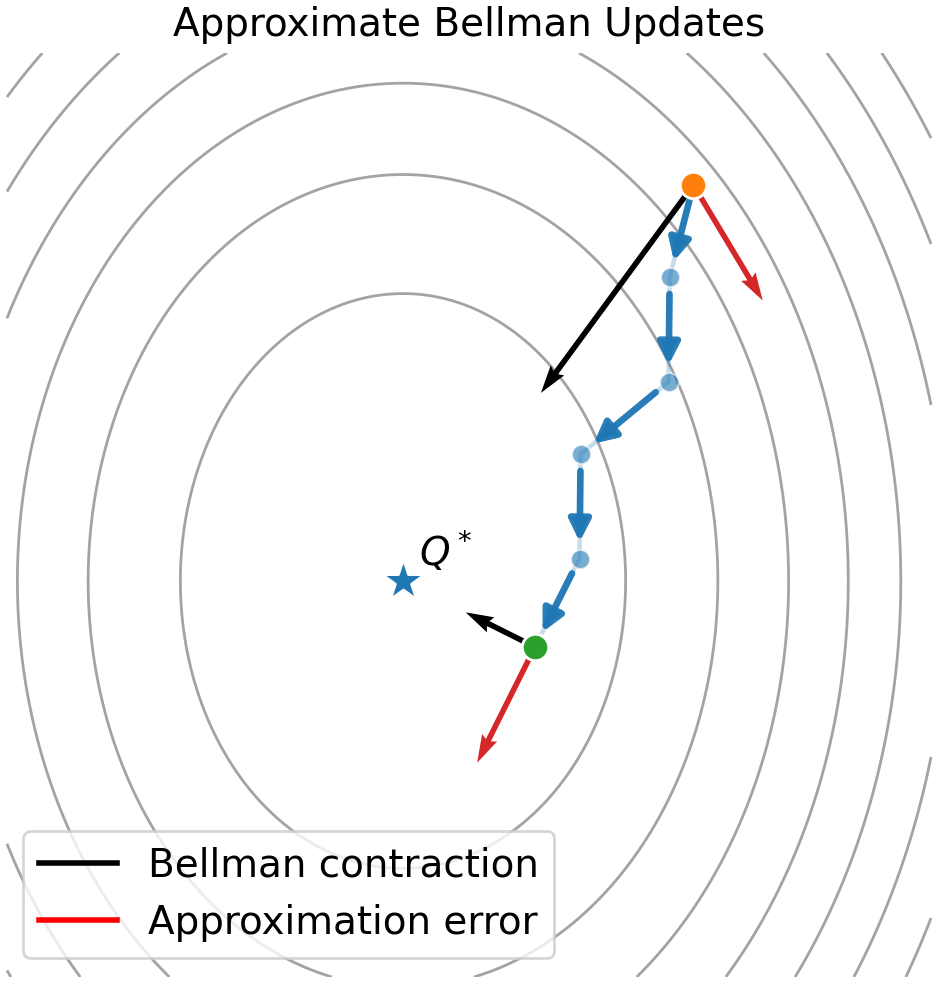}
\vspace{-2mm}
\end{wrapfigure}
(i) In early Bellman iterations, when current value estimates are far from the optimal fixed point $Q^*$, the contractivity of $T^*$ moves estimates in the correct direction, even for large approximation errors of $T^*$. (ii) As learning progresses and the current estimates $Q$ approach the optimal $Q^*$, the margin for approximation error diminishes. Continued convergence requires increasingly accurate  approximations of $T^*$ to avoid domination of approximation errors.

The theoretical analysis of this work shows how this intuition can be transferred to the choice of TUFs. Here is our main (informal) theoretical result, which compares the sample-complexity upper bounds obtained from fixed and decreasing TUFs and yields a provable improvement for the latter. A more detailed version is given in Section~\ref{sec:cycle-design}; see Theorem~\ref{thm:pql-fixed-cl} and Theorem~\ref{thm:pql-growing-cl}. 
Updates occur only when state-action pairs are sampled. To this end, let \(p>0\) denote a common lower bound on the expected fraction of updates to any given state-action pair. Under sampling with uniformly lower bounded probabilities (globally soft), every state-action pair has conditional sampling probability at least \(\xi>0\) at each update, and we set \(p=\xi\). Under sampling from Markov trajectories under uniform reachability (Doeblin ergodic), one-step visitation probabilities may vanish. Instead, conditional on the history at its start, every block of \(M\) updates, where $M-1$ is a uniform upper bound on the shortest path between two state-action pairs, visits any specified pair with probability at least \(\beta=(\varepsilon\rho)^{M-1}\), where \(\varepsilon\) lower bounds action-selection probabilities and \(\rho\) lower bounds positive transition probabilities. Setting \(p=\tfrac\beta M\), this block-based condition enables analyzing Markov trajectories without stationary initialization or a mixing-time burn-in. 
\begin{theorem}
[Informal]\label{Thm:1}
Suppose rewards are bounded 
and either globally soft or Doeblin ergodic sampling is employed. With appropriately calibrated state-action independent stepsizes, in order to achieve accuracy $\E[\|Q_t-Q^*\|_\infty]<\delta$ with $t$ updates, the following number of samples is sufficient:
\begin{enumerate}
\setlength{\itemsep}{0.2em}
    \setlength{\parskip}{0pt}
    \setlength{\parsep}{0pt}
\item With a quasi-optimal constant TUF accuracy $\delta$ can be reached with sample complexity
\[
\mathcal O\Big(\frac{\log((1-\gamma)^{-1}\delta^{-1})}{p^2(1-\gamma)^4\delta^{2}\log(2(1+\gamma)^{-1})}\Big)\,.
\]
\item With quasi-optimal decreasing TUFs accuracy $\delta$ can be reached with sample complexity
\[
\mathcal O\Big(\frac{1}{p^2(1-\gamma)^{5}\delta^{2}} \Big)\,.
\]
\end{enumerate}
With state-action-dependent stepsizes, the bounds hold with \(p^{-2}\) replaced by \(|\mathcal S||\mathcal A|p^{-1}\). The $\mathcal O$ notation is asymptotic in $\delta$, with no other constants in $|\mathcal S|$, $|\mathcal A|$, and $\gamma$.
\end{theorem}

The theorem gives an accuracy-logarithm improvement in the derived sample-complexity bound when cycle lengths increase geometrically. Note that $\log(2(1+\gamma)^{-1})^{-1}\sim2(1-\gamma)^{-1}$ as $\gamma\to1$. Assuming a (theoretical) uniform state–action sampling distribution, \(p= \tfrac{1}{|{\cal S}||{\cal A}|}\), the leading constant in the sample complexity exhibits a quadratic dependence on $|{\cal S}||{\cal A}|$. State-action independent stepsizes must be calibrated to the lower visitation probability bound $p$, requiring privileged information on the MDP under Markovian rollout sampling. State-action dependent stepsizes naturally account for visitation through local counters and do not need this calibration.

The presented schedules are quasi-optimal within the derived inner-outer error bound for SGD with cyclewise restarted learning-rate clocks. Separately, lower-bound examples establish unavoidable stochastic error and visitation dependencies in the inner-loop regression. While the resulting sample complexity results are worst case and the logarithmic $\delta$-improvement might appear marginal, the practical effect can be substantially larger. In Figure \ref{fig:Intro}, smoothed learning curves are plotted for decreasing TUFs. It turns out that training stabilizes substantially. Decreasing TUF helps for high initial TUF, but does not harm low initial TUF. 
\begin{remark}
    This article is an extension of \cite{icmlpaper}. The approximate dynamic programming framework and the allocation principle for target-freezing periods form the foundation of the conference publication. The journal version adds the following contributions:
    \begin{enumerate}
        \item The analysis of Markovian rollout sampling under uniform reachability, without stationary initialization or mixing-time burn-in.
        \item The analysis of state-action dependent stepsizes removing the need for MDP-dependent coefficient calibration under Markovian rollout sampling.
        \item Lower-bound examples establishing unavoidable stochastic-error and visitation dependencies in frozen-target regression.
        \item Additional experiments across sampling mechanisms and stepsize schemes on coefficient sensitivity illustrating the effect of inappropriate state-action independent stepsize calibration.
    \end{enumerate}
\end{remark}
The article is organized as follows. We start with a discussion of related work in Section \ref{sec:relatedwork}. In Section \ref{sec:preliminaries} we collect basic notation and explain the cyclic structure of Q-learning with periodically updated target, sometimes called periodic Q-learning. Periodic Q-learning runs outer value-iterations $Q_{n+1}=T^*Q_n$ with inner SGD approximations of $T^*Q_n$. In Section~\ref{sec:convanalysis}, 
we analyze the errors accumulated in the inner and outer loops, considering uniformly lower bounded sampling and Markov trajectories both with state-action independent and state-action dependent stepsizes. We also establish worst-case inner-loop dependencies and almost sure convergence. Both loop analyses are combined in Section \ref{sec:cycle-design}, where we derive the optimal TUF design. Section~\ref{sec:contribution} summarizes our analysis and provides an outlook for further research. Additional technical details, including the proofs of Sections~\ref{sec:convanalysis} and \ref{sec:cycle-design}, and supplementary experiments are deferred to the appendix. 

\section{Related Work}\label{sec:relatedwork}
The convergence properties of Q-learning and related algorithms have been studied extensively, beginning with early results on convergence under asynchronous stochastic approximation \citep{Watkins1992,jaakkola1993convergence,tsitsklikis}. Subsequent finite-time analyses made explicit how learning rates, sampling, and exploration determine the number of observations needed for accurate value estimation \citep{phased,even2003learning}. More recent results sharpen the sample complexity of ordinary $Q$-learning \citep{li2024q}, while generative-model lower bounds provide benchmarks for the statistical difficulty of learning optimal values \cite{azar2017minimax}. Alongside these questions about convergence and statistical efficiency, the practical development of $Q$-learning has introduced algorithmic choices whose effects require separate analysis.

Target networks were introduced in DQN to stabilize learning with function approximation \citep{mnih2015humanlevel}, and have since been adapted to continuous control and actor-critic \citep{Lillicrap, TD3}. The interpretation of target freezing as a nested optimization scheme is closely related to classical approximate dynamic programming (ADP), where Bellman operators are applied inexactly. Error propagation under approximate Bellman updates has been studied extensively in value and policy iteration \citep{books/lib/BertsekasT96,munos,antos}. Neural fitted-$Q$ analysis likewise separates approximation, statistical, and iteration errors, and includes bounds for finite projected-SGD optimization \cite{pmlr-v120-yang20a}. Prior analyses already establish the nested Bellman-regression
structure and quantify finite SGD fitting errors
\citep{lee2020periodicqlearning,pmlr-v120-yang20a}.
Our focus is the allocation of these finite fitting steps
across target cycles, using bounds that account explicitly
for asynchronous visitation and, in this extension,
trajectory sampling and local stepsizes.

The closest tabular complexity results aside from \cite{icmlpaper}, to which this article is an extension, are those of \cite{lee2020periodicqlearning} who analyze Periodic $Q$-learning with a fixed target update interval and establish finite-time guarantees under asynchronous drawing of state-action pairs, where each has an upper and lower probability of being drawn. \citet{li2022note} sharpen the analysis and further improve the dependence on the size of the state-action space using ordered sweeps with fresh
generative-oracle samples. With function approximation, periodic targets must also address stability issues absent from the tabular problem. Slowly updated targets combined with regularization and projections yield convergence guarantees for linear approximation \cite{zhang2021breaking}. The closest finite-time analyses in this setting are \cite{doi:10.1137/22M1499261} and \cite{yang2026periodic}. The former combine target networks with truncation under Markovian sampling. Their fixed-policy analysis quantifies the effects of stationary coverage and mixing. The latter analyze periodic regularized $Q$-learning, with guarantees that account for regularization bias. Table~\ref{tab:Litrev} summarizes these finite-time guarantees in their respective tabular specializations. To the best of our knowledge, no finite-time analysis of Periodic $Q$-learning strictly improves the bounds obtained for standard $Q$-learning in all problem parameters. However, our increasing-period analysis removes the additional accuracy logarithm in the corresponding fixed-period upper bound, yielding an $\delta^{-2}$
dependence that matches the generative-model lower bound
in this parameter.

\begin{table}[ht!]
\centering
\fontsize{9}{11}\selectfont
\setlength{\tabcolsep}{3pt}
\renewcommand{\arraystretch}{1.08}
\begin{tabularx}{\linewidth}{@{}
  >{\raggedright\arraybackslash}p{0.35\linewidth}
  >{\raggedright\arraybackslash}p{0.18\linewidth}
  >{\centering\arraybackslash}X@{}}
\toprule
Algorithm/reference & Sampling & Sample complexity \\
\midrule

Periodic $Q$-learning, TUF schedule of
\citep{icmlpaper} and us
&
Uniform iid / soft policy trajectories
&
$\displaystyle
\mathcal O\!\left(
  \frac{1}{p^2\delta^2(1-\gamma)^5}
\right)$
\\[2pt]

Periodic $Q$-learning:
\citep{lee2020periodicqlearning},
sharpened by \citep{li2022note}
&
Uniform iid
&
$\displaystyle
\mathcal O\!\left(
  \frac{
        \log\!\frac{4}{\delta(1-\gamma)}}
       {p^2\delta^2(1-\gamma)^5}
\right)$
\\[2pt]

Periodic regularized $Q$-learning; tabular:
\citep{yang2026periodic}
&
Uniform iid
&
$\displaystyle
\mathcal O\!\left(
  \frac{
        \log\!\frac{2}{\delta^2(1-\gamma)^2}
        \log\!\frac{576}{p\delta^2(1-\gamma)^4}}
       {p^2\delta^2(1-\gamma)^5}
\right)$
\\[2pt]

Periodic $Q$-learning with truncation; tabular:
\citep{doi:10.1137/22M1499261}
&
Fixed policy trajectories
&
$\displaystyle
\mathcal O\!\left(
\begin{gathered}
 \frac{(1+t_\mathrm{mix}) \log\!\frac{8}{\delta(1-\gamma)^2\sqrt{\lambda}}\log\!\frac{2}{\delta(1-\gamma)}}
      {\lambda^3\delta^2(1-\gamma)^4}
\end{gathered}
\right)$
\\[2pt]
\midrule

Asynchronous $Q$-learning:
\citep{li2024q}
&
Fixed policy trajectories
&
$\displaystyle
\mathcal O\!\left(
\begin{gathered}
 \frac{\log^3\!\frac{e}{\lambda\delta^2(1-\gamma)^4}\,
  \log^2\!\frac{2e|\mathcal S||\mathcal A|}
               {\lambda\delta^3(1-\gamma)^5}}
      {\lambda\delta^2(1-\gamma)^4}
\end{gathered}
\right)$
\\[2pt]

Generative model lower bound:
\citep{azar2017minimax}
&
generative oracle
&
$\displaystyle
\Omega\!\left(
 \frac{|\mathcal S||\mathcal A|\,
       \log{(e|\mathcal S||\mathcal A|)}}
      {\delta^2(1-\gamma)^3}
\right)$
\\
\bottomrule
\end{tabularx}
\caption{Comparison of sample complexities to reach accuracy $\delta$ for related literature on periodic $Q$-learning algorithms (specified to the tabular setting), $Q$-learning, and a generative model lower bound. $\gamma$ is a discount factor. $p$ represents the uniform lower bound on iid sampling probabilities and the lower bound on the probabilities to hit each state-action pair in $M$ steps under Markov trajectories from arbitrary soft policies. $\lambda$ corresponds to the minimal stationary state-action
probability in the tabular case and $t_\mathrm{mix}$ is a mixing-time term.}
\label{tab:Litrev}
\end{table}

For sampling from trajectories, visitation determines how much fitting can be accomplished within a target cycle. Finite-time asynchronous analyses quantify the effects of coverage and temporal dependence, for example through mixing parameters \citep{qu2020finite,li2024q}. Our approach uses uniform finite-window reachability: from every current state-action pair, each specified pair is visited within a fixed-length block with uniformly positive probability. This gives finite-time guarantees without stationary initialization or mixing-time burn-in and accommodates time-varying Markov behaviour policies. \cite{doi:10.1137/22M1499261} also discuss extending their analysis to behavior policies updated between target cycles under sufficient exploration and \cite{nanda2026minimal} analyze learning within specified classes of $Q$-dependent exploratory policies using sensitivity bounds for Poisson equations. However, to the best of our knowledge, this work is the first that accommodates behavior policies that may change in each sampling step.

Besides target freezing, a natural way to reduce variance in $Q$-learning is to let the learning rate decrease over time; see e.g. \cite{even2003learning}. To the best of our knowledge, existing convergence results for asynchronous $Q$-learning that rely solely on diminishing learning rates as the variance-reduction mechanism are either qualitative, e.g. convergence results based on the Robbins-Monro conditions \cite{Watkins1992, jaakkola1993convergence,  tsitsklikis, lee2020unified}, or yield sample complexities with an additional logarithmic factor in $\delta^{-1}$, see, for instance, \citep{qu2020finite, chen2024lyapunov}. 
As a side-note, \citet{li2023statistical} consider the Ruppert--Polyak average of $Q$-learning with diminishing learning rates and show an upper bound with no additional $\log(\delta^{-1})$-factor under their Lipschitz condition.

Local visit counters are already part of classical Q-learning analysis \citep{Watkins1992, phased}. The additional analysis of state–action dependent stepsizes shows that they permit a fixed admissible stepsize coefficient, including one, without the visitation-based calibration required by a global schedule. Under trajectory sampling, this calibration can require transition and reachability parameters unavailable to a model-free learner. The local rule preserves the stochastic error rate, while coverage still affects constants and sufficient cycle lengths.

Finally, our cyclic view and the decreasing TUFs are related to multi-timescale stochastic approximation \citep{borkar}, where different components evolve at different speeds. The framework of fast-slow systems has recently been applied to the ADAM optimizer in supervised learning \cite{dereich2024convergence, dereich2025ode}.
Classical analyses of two-timescale algorithms are usually conducted in the asymptotic regime with fully separated timescales. In contrast, we derive an explicit and near-optimal growth schedule based on finite-time error bounds.

\section{Preliminaries: From Basics to Target Update Frequencies}
\label{sec:preliminaries}

\paragraph{Basics:} For the theoretical results, we consider an MDP defined by a tuple $(\mathcal{S}, \mathcal{A}, p, r, \gamma)$, where $\mathcal{S}$ is a finite state space, $\mathcal{A}$ a finite action space, $p: \mathcal{S} \times \mathcal{A} \times \mathcal{S} \to [0,1]$ a transition probability function, $r: \mathcal{B}(\mathbb{R}) \times \mathcal{S} \times \mathcal{A} \to [0,1]$ a reward kernel independent of $p$ with bounded support, and $\gamma \in [0,1)$ a discount factor. A policy $\pi: \mathcal{S} \to \Delta(\mathcal{A})$ maps states to probability distributions over all actions, and the goal is to find an optimal policy $\pi^*$ that maximizes the expected discounted reward. The action-value function $Q^\pi: \mathcal{S} \times \mathcal{A} \to \mathbb{R}$ for a policy $\pi$ is defined as the discounted sum of rewards $Q^\pi(s,a) = \mathbb{E}[\sum_{t=0}^\infty \gamma^t R_t \mid S_0=s, A_0=a]$, where ${S_{t+1}\sim p(\,\cdot\,;S_{t},A_{t}), A_{t+1}\sim \pi(S_{t+1}), R_t\sim r(\,\cdot\,;S_{t},A_{t})}$ for $t\geq0$. The optimal action-value function $Q^*(s,a) = \max_\pi Q^\pi(s,a)$ can be characterized as the unique fixed point of the Bellman optimality operator $T^*: \mathbb{R}^{|\mathcal{S}| \times |\mathcal{A}|} \to \mathbb{R}^{|\mathcal{S}| \times |\mathcal{A}|}$ defined by 
\begin{align*}
(T^*Q)(s,a) = \mathbb{E}_{S'\sim p(\,\cdot\,;s,a),R\sim r(\,\cdot\,;s,a)}\big[R + \gamma \max_{a'} Q(S',a')\big].
\end{align*}
The operator $T^*$ is a $\gamma$-contraction in the supremum norm. Thus, iterating $Q_{n+1}=T^*Q_n$ converges to its unique fixed point $Q^*$. $Q^*$ is important because every greedy policy with respect to $Q^*$ is optimal. For background theory, we refer to \cite{puterman2014markov}.
\paragraph{Q-Learning, DQN, and Target Freezing:} 
The problem becomes significantly more challenging in the model-free setting, where only stochastic estimates of $T^*$ are available, and in non-tabular regimes in which $|\mathcal{S}|$ and/or $|\mathcal{A}|$ are large or infinite.
Approximate dynamic programming addresses this challenge by approximating $T^*$ and using parameterized function approximators $Q_\theta: \mathcal{S} \times \mathcal{A} \to \mathbb{R}$, often involving a neural network, the so-called $Q$-network. In that situation, the parameters $\theta \in \mathbb{R}^d$ are the learnable weights and biases of the neural network. The full tabular parameterization $Q_\theta(s,a)=\theta_{s,a}$ with $d=|\mathcal S|\cdot |\mathcal A|$ identifies the tabular situation as a special case. Rather than exactly computing $T^*Q_\theta$, ADP methods approximate the Bellman operator by minimizing a loss function. The general update uses the mean-squared Bellman error (MSBE), defined as
\begin{align*}
\mathcal{L}(\theta)(s,a)
= \frac12\mathbb{E}_{s',r}\big[\big(Q_\theta(s,a) -\tau \big)^2\big]
\end{align*}
with fixed regression target $\tau=r + \gamma \max_{a'} Q_\theta(s',a')$. An optimizer is then employed to iteratively update the parameters in the direction that reduces the MSBE. As an example, standard Q-learning, updating as 
\begin{align*}
Q(s,a) \leftarrow Q(s,a) + \alpha\big(r + \gamma \max_{a'} Q(s',a') - Q(s,a)\big),
\end{align*}
is the special case of MSBE minimization using the tabular parameterization and one SGD minimization step with learning rate $\alpha$ using a semigradient that ignores the target. It is well known that minimizing this loss online with function approximation can be unstable, since updates on the currently visited state-action pairs also change the estimates of other pairs \cite{fittedQ}. To stabilize learning, Deep Q-Network (DQN) of \cite{mnih2015humanlevel} introduces two key modifications: an experience replay, which stores transitions in a buffer $\mathcal D$, and a target network with fixed parameters $\theta^-$. The modified loss function is given by
\begin{align*}
\overline{\mathcal{L}}(\theta) =\frac12 \mathbb{E}_{(s,a,r,s') \sim \mathcal{D}}\big[\left(Q_\theta(s,a) - \tau\right)^2\big],
\end{align*}
where $\tau=r + \gamma \max_{a'} Q_{\theta^-}(s',a')$. The target parameters $\theta^-$ are set to $\theta$ every $K$ steps. For tabular Q-learning the target freezing results in the use of two matrices and updates 
\begin{align*}
Q(s,a) \leftarrow Q(s,a) + \alpha\big(r + \gamma \max_{a'} Q^-(s',a') - Q(s,a)\big),
\end{align*}
with target matrix $Q^-$ overwritten by $Q$ every $K$ steps.
\paragraph{The Cyclic View on Target Freezing:} For our analysis, following \cite{lee2020periodicqlearning}, we see periodic target freezing as a cyclic approach, using an \textit{outer loop} for value iteration (Bellman updates) and an \textit{inner loop} to approximate value iterates $T^*Q_n$ (updates with frozen target). This algorithm is called Periodic Q-Learning; Algorithm \ref{alg:periodicQ} gives pseudo-code for the tabular case with SGD as the inner loop optimizer. We denote by $K_n$ the number of inner optimization steps used for the $n$th step in the outer loop, also called the cycle length, and compare using constant $K_n=K$ steps (DQN/Periodic Q-Learning), and, as proposed in \cite{icmlpaper}, a geometrically  increasing number $K_n$ of optimization steps. Using only one optimization step via SGD in the inner loop, $K_n=1$, corresponds to Q-learning. Since $K_n$ is closely related to the DQN target update frequency, we call $1/K_n$ the \textit{target update frequency} (TUF). Recall the simple fact from statistics that, for $X \in L^2(\Omega,\mathcal F,\mathbb P)$, the scalar $\mathbb E[X]$ is the unique minimizer of the quadratic risk
\begin{equation}
\label{eq:expectation-minimizer}
\mathbb E[X]
\;=\;
\arg\min_{\theta \in \mathbb R}\;
\mathbb E\!\left[(X-\theta)^2\right].
\end{equation}
Thus, the computation of an expectation can be approached via \emph{any} (stochastic) optimization algorithm applied to the loss $f(\theta)\coloneqq \mathbb E[(X-\theta)^2]$. At the start of the $n$th Bellman update approximation the algorithm takes an outer iterate $Q_n$ and fixes it for the regression problem solved in the inner loop. The state-action pairs $(S_{n}^{(k)},A_{n}^{(k)})$ are sampled according to a distribution $p_{n}^{(k)}$ depending only on the immediately preceding state-action pair. For any random state-action pair $(S,A)$ and value function $Q_n$, define the random variable $X_{n}(S,A)
\coloneqq R + \gamma \max_{a'\in\mathcal A} Q_n(S',a')$, where $(R,S')|(S,A) \sim r\otimes p(\,\cdot\,,\,\cdot\,; S,A)$ so that for any fixed state-action pair $(s,a)$ it holds $(T^* Q_n)(s,a)=\mathbb E[X_n(S,A)|(S,A)=(s,a)]$. By Equation~\eqref{eq:expectation-minimizer}, we then obtain the equivalent regression characterization
\begin{align}
\label{eq:bellman-regression}
(T^* Q_n)(s,a)
&=
\arg\min_{\theta\in\mathbb R}\;
\frac12\,\mathbb E\big[
\big(X_n(S,A)-\theta\big)^2 \big|(S,A)=(s,a)\big]\,.
\end{align}
To solve Equation~\eqref{eq:bellman-regression}, a stochastic optimizer is run for $K_n$ steps using samples generated by the simulator. Defining $Q_n^{(0)}:=Q_n$, this optimizer produces a sequence of iterates $(Q_n^{(k)})_{k=0}^{K_n}$ according to
\begin{equation} 
\label{eq:abstractupdate}
Q_{n}^{(k+1)} = \hat T_n^{(k+1)}(Q_n^{(k)};Q_n^{(0)})\,,
\end{equation}
where $\hat T_n^{(k)} : (\mathbb{R}^{|\mathcal S|\times|\mathcal A|})^2 \to \mathbb{R}^{|\mathcal S|\times|\mathcal A|}$ denotes a (random) measurable update operator induced by the stochastic optimizer at inner iteration $k$. The randomness in $\hat T_n^{(k)}$ arises from the simulator samples used at iteration $k$. This level of generality also allows us to model asynchronous update schemes, which will be instantiated concretely in Section~\ref{subsect: Inner loop: analysis of SGD iterates}. We represent the effect of the entire inner loop by a random operator $\hat T_{n,K_n}:\mathbb R^{|\mathcal S|\times |\mathcal A|}\to \mathbb R^{|\mathcal S|\times |\mathcal A|}$ defined implicitly through
\begin{equation}
\hat T_{n,K_n} Q \;\coloneqq\; \Big(\hat T_n^{(K_n)}(\,\cdot\,;Q)\circ\dots\circ\hat T_n^{(1)}(\,\cdot\,;Q)\Big)(Q).
\label{eq:approx-operator-def}
\end{equation}
$\hat T_{n,K_n} Q$ acts as an approximation of $T^* Q$. The outer iteration then progresses through
$Q_{n+1}\coloneqq \hat T_{n,K_n}Q_n.$ For the subsequent analysis, let $(\mathcal F_{n}^{(k)})_{n\ge 0,\,0\le k\le K_n}$ be the filtration generated by all samples and internal randomness up to inner iteration $k$ of the $n$th outer loop.
\begin{algorithm}[ht]
\caption{Periodic Q-Learning (Tabular), Variable TUF}
\label{alg:periodicQ}
\begin{algorithmic}[1]
   \STATE {\bfseries Input:} 
   Cycle lengths $\{K_n\}_{n=0}^{N-1}$
   \STATE Initialize $Q: \mathcal{S} \times \mathcal{A} \to \mathbb{R}$ arbitrarily, $Q^-=Q$
   \FOR{Outer Bellman iteration with $n = 0$ {\bfseries to} $N-1$}
      \FOR{Inner iteration with $k = 0$ {\bfseries to} $K_n-1$}
         \STATE Draw $s,a$ from state-action distribution
         \STATE Draw $r, s'$ from environment dynamics
         \STATE Compute $\delta=r + \gamma \max_{a' \in \mathcal{A}} Q^-(s', a')$ and $\alpha$
         \STATE Update $Q(s,a) \leftarrow (1-\alpha) Q(s,a) + \alpha \,\delta$
      \ENDFOR
      \STATE $Q^- \leftarrow Q$ (update delayed target)
   \ENDFOR
\end{algorithmic}
\end{algorithm}

\section{Abstract Convergence Analysis}\label{sec:convanalysis}

\subsection{Outer Loop Analysis}\label{sec:abstract-setting} 
We start with a general convergence result for the outer loop.
For this, it suffices to quantify how accurately the inner loop approximates the Bellman operator.
We define the (conditional) operator approximation error
\begin{equation}
\eta_n
\;\coloneqq\;
\mathbb E\!\left[
\big\|
\hat T_{n,K_n} Q_n^{(0)} - T^* Q_n^{(0)}
\big\|_\infty
\;\middle|\;
\mathcal F_{n}^{(0)}
\right],
\label{eq:eta-def}
\end{equation}
which will be the main object of our error analysis for the inner loop. 
Given these approximation errors $(\eta_n)$, we derive a recursive estimate for the outer loop error. Importantly, the analysis in this section is based solely on the sequence of operator approximation errors $(\eta_n)$ and makes no assumptions about how the MSBE is minimized in the inner loop. It is a general framework that can be applied to any MSBE optimization method (e.g., SGD, Adam, RMSProp).

\begin{proposition}[Approximate contraction of the outer loop]
\label{thm:approx-contraction}
Let $T^*$ be the Bellman optimality operator on $\mathbb R^{|\mathcal S|\times|\mathcal A|}$ and let $Q^*$ denote its unique fixed point. Let $\{Q_n^{(0)}\}_{n\ge 0}$ be generated by Equations~\eqref{eq:abstractupdate}--\eqref{eq:approx-operator-def}, and define
\begin{equation}\label{eq:outerlooperror}
E_n \;\coloneqq\; \|Q_n^{(0)} - Q^*\|_\infty.
\end{equation}
Then, for all $n\ge 0$,
\begin{equation}
\mathbb E\big[E_{n+1} \,\big|\, \mathcal F_{n}^{(0)}\big]
\;\le\;
\gamma\,E_n + \eta_n,
\label{eq:abstract-recursion}
\end{equation}
where $\eta_n$ is defined in Equation~\eqref{eq:eta-def}. Moreover, if $\sum_{n=0}^\infty \eta_n < \infty$ almost surely, then $E_n \to 0$ almost surely as $n\to\infty$.
\end{proposition}
\begin{proof}
Using the fixed-point identity $T^* Q^* = Q^*$, the triangle inequality, and the contraction property, gives
\begin{align*}
        E_{n+1} &= \| Q_{n+1}^{(0)} - Q^* \|_\infty \\&= \|\hat T_{n,K_n}Q_n^{(0)} - T^{*} Q^* \|_\infty \\
        &\leq \| \hat T_{n,K_n}Q_n^{(0)} - T^{*} Q_n^{(0)} \|_\infty + \| T^{*} Q_n^{(0)} - T^{*} Q^* \|_\infty \\
        &\leq \| \hat T_{n,K_n}Q_n^{(0)} - T^{*} Q_n^{(0)} \|_\infty + \gamma \| Q_n^{(0)} - Q^* \|_\infty\,.
\end{align*}
Taking conditional expectation given $\mathcal F_{n}^{(0)}$ yields Equation~\eqref{eq:abstract-recursion}. Note that $(E_n)$ and  $(\eta_n)$ are both non-negative and $(\mathcal F_{n}^{(0)})$-adapted.
For the almost sure convergence claim, apply an adaptation of the Robbins--Siegmund theorem, provided in Corollary~\ref{cor:RS} below, to the nonnegative adapted process
$\{E_n\}_{n\ge 0}$ using Equation~\eqref{eq:abstract-recursion} and the assumption $\sum_{n=0}^\infty \eta_n < \infty$ almost surely. 
\end{proof}
The above proof relies on the important adaptation of the Robbins–Siegmund theorem~\cite{ROBBINS1971233}, a classical tool in the analysis of stochastic approximation methods; see, for example, Corollary B.7 in \cite{kassing2025controllingflowstabilityconvergence}.
\begin{corollary}\label{cor:RS}
Let $(\Omega,\mathcal A,\mathcal F,\mathbb P)$ be a filtered probability space, $(Z_k)_{k\in\N}$, $(A_k)_{k\in\N}$, $(B_k)_{k\in\N}$ and $(D_k)_{k\in\N}$ be non-negative and $\mathcal F$-adapted stochastic processes such that
\[\sum_{k=0}^\infty A_k<\infty, \quad \sum_{k=0}^\infty B_k<\infty \quad \text{and}\quad \sum_{k=0}^\infty D_k =\infty \]
almost surely. Moreover, suppose
\[\E[Z_{k+1}\mid \mathcal F_k] \le Z_k (1+A_k-D_k) + B_k. \]
Then $Z_k$ converges almost surely to $0$ for $k\to\infty$.
\end{corollary}

With Proposition~\ref{thm:approx-contraction} in hand we can clearly separate the effect of contraction and approximation accuracy:
\begin{enumerate}
\setlength{\itemsep}{0.2em}
    \setlength{\parskip}{0pt}
    \setlength{\parsep}{0pt}
\item[(i)] the \emph{outer loop contraction} is governed solely by $\gamma$,
\item[(ii)] the \emph{inner loop approximation error} $\eta_n$, which depends on the sampling process, cycle length $K_n$, and the chosen optimizer.
\end{enumerate}
\vspace{-0.3cm}

\subsection{Inner Loop: Analysis of SGD Iterates}\label{subsect: Inner loop: analysis of SGD iterates}

In this section, we specialize the abstract framework of
Section~\ref{sec:abstract-setting} to the case where the inner loop optimizer for the MSBE is SGD. We derive non-asymptotic error bounds on the accuracy with which each inner loop approximates a Bellman update under asynchronous sampling. We fix an index $n$ and cycle length $K_n$. As discussed, the Bellman target is fixed at the beginning of the inner loop and obtained through $Q_n^{(0)}$. At inner iteration $k$, a state-action pair $(S_{n}^{(k)},A_{n}^{(k)})\sim p_{n}^{(k)}(\,\cdot\,,\,\cdot\,;S_n^{(k-1)},A_n^{(k-1)})$ with $(S_n^{-1},A_n^{-1}):=(S_{n-1}^{K_{n-1}-1},A_{n-1}^{K_{n-1}-1})$ and $(S_0^{(0)},A_0^{(0)})$ according to an initial distribution is sampled, and the tabular Q-matrix is updated asynchronously as
\begin{align*}
    Q_n^{(k+1)} = \hat{T}_n^{(k+1)}(Q_n^{(k)};Q_n^{(0)}) := Q_n^{(k)} + \alpha_n^{(k+1)}(S_n^{(k)},A_n^{(k)}) \left( T^*_{\text{sample}}Q_n^{(0)} - Q_n^{(k)} \right),
\end{align*}
where the multiplication is pointwise and $\alpha_n^{(k)}:(\mathcal{S}\times\mathcal{A})^2\to[0,1]$ are stepsizes with $\alpha_n^{(k)}(s,a)(s',a')=0$ whenever $(s,a)\neq (s',a')$ that are non-increasing in $k$ and the target is computed via an unbiased estimator of the Bellman optimality operator
\begin{align*}
    T^*_{\text{sample}}Q(s,a) := R + \gamma \max_{a'\in\mathcal{A}} Q(S',a'), \quad (R,S')\sim r\otimes p(\,\cdot\,,\,\cdot\,;s,a),
\end{align*}
where the distribution depends only on the previous state-action pair. After completing $K_n$ inner steps, the next outer iterate is set to $Q_{n+1}^{(0)} \coloneqq Q_n^{(K_n)}$. In our analysis we will use the following assumptions:
\begin{assumption}
\label{ass:analysis}
    \begin{itemize}
        \item Reward variances are bounded by some $\sigma^2>0$
        \item The state-action distributions $p_n^{(k)}$ are either
        \begin{itemize}
            \item Globally soft: $p_n^{(k)}(\,\cdot\,,\,\cdot\,;\,\cdot\,,\,\cdot\,)\equiv p_n^{(k)}(\,\cdot\,,\,\cdot\,)\geq\xi>0$, or
            \item Doeblin ergodic: $p_n^{(k)}=\pi_n^{(k)}p$ for an $\varepsilon$-soft behaviour policy, additionally assuming that $p\in [\rho,1]\cup\{0\}$ for some $\rho>0$ and for all pairs of state-action pairs $(s,a),(s',a')$ there exists a path of length at most $M-1$ for some $M\geq2$ connecting them through state-action transitions with positive probabilities.
        \end{itemize}
        \item The stepsizes $\alpha_n^{(k)}$ are either
        \begin{itemize}
            \item State-action independent: $\alpha_n^{(k)}(s,a)(s,a) \equiv \alpha_n^{(k)}$, or
            \item State-action dependent: $\alpha_n^{(k)}(s,a)(s,a) = \alpha_n(T_n^{(k)}(s,a))$, with the number of visits to state-action pairs defined as $T_n^{(k)}(s,a):=\sum_{i=0}^{k-1}1_{\{(S_n^{(i)},A_n^{(i)})=(s,a)\}}$.
        \end{itemize}
    \end{itemize}
\end{assumption}

\begin{remark}
    To have an example in mind, the reader might think of history-independent uniform exploration over the complete state-action space or $\varepsilon$-greedy exploration using regular MDP dynamics. The first falls into the domain of globally soft state-action distributions, which were analyzed in~\cite{icmlpaper}, while the second is contained in the case of Doeblin ergodic state-action distributions. Indeed, in the second case the $k$-step probabilities of reaching any state-action pair from any given starting state-action pair in the span of $M-1$ steps is guaranteed to be at least $(\varepsilon\rho)^{M-1}$. Similarly, one could also assume that, on average, each state-action pair is visited at least once within a finite time window, as in the analysis of asynchronous stochastic approximation schemes of~\cite{BECK20121203}. All of these conditions are stronger than merely requiring infinitely many updates to each state-action pair, as considered for example in~\cite{YB2013}.
\end{remark}
In order to formulate our results we define the iterating inner loop approximation error
\begin{align*}
e_n^{(k)}
&:= \mathbb E\!\big[
\|Q_n^{(k)} - T^* Q_n^{(0)}\|_2^2
\mid
\mathcal F_{n}^{(0)}
\big]\,,
\end{align*}
so that $\eta_n\leq\sqrt{e_n^{(K_n)}}$ using conditional Jensen. To obtain an explicit convergence rate, we now specialize to a decreasing
learning rate schedule of order $\frac1k$, which is common for SGD on quadratic objectives and gives the fastest rate of convergence, see for instance~\cite{agarwal2009information}~or~\cite{JENTZEN2020101438}.
\begin{theorem}[Inner loop convergence rate]
\label{prop:inner-conv}
Suppose Assumption~\ref{ass:analysis} holds and choose either state-action independent stepsizes
$\alpha_n^{(k)} = \frac{1}{d + ck}$ or state-action dependent stepsizes $\alpha_n(t)=\frac{1}{d+ct}$, where $d,c>0$ such that $d+c \geq 1$ and $c\leq1$ in the state-action dependent case. Then, for any $0\leq k\leq K_n$ and $n\in\mathbb{N}_0$ it holds
\begin{equation*}
e_n^{(k)}
\;\le\; C_1(k)E_n^2+C_2(k),
\end{equation*}
with
\begin{align*}
\begin{array}{|c|c|c|}
    \hline
     & \text{State-action independent} & \text{State-action dependent} \\
    \hline
    C_1(k) & \lvert\mathcal{S}\rvert\lvert\mathcal{A}\rvert c_1(k)(1+\gamma)^2+c_2(k)4\gamma^2 & \lvert\mathcal{S}\rvert\lvert\mathcal{A}\rvert(c_1(k)(1+\gamma)^2+c_2(k)4\gamma^2) \\
    \hline
    C_2(k) & c_2(k)2(\sigma^2+2\gamma^2\|Q^*\|_\infty^2) & \lvert\mathcal{S}\rvert\lvert\mathcal{A}\rvert c_2(k)2(\sigma^2+2\gamma^2\|Q^*\|_\infty^2) \\
    \hline
\end{array}
\end{align*}
and
\begin{align*}
    \begin{array}{|c|c|c|}
        \hline
         &  \text{State-action independent}, c=\frac{\xi}{2} & \text{State-action dependent}\\
         \hline
        c_1(k) & \Big(\frac{d+c}{d+c(k+1)}\Big)^{\frac{\xi}{c}} & \frac{
            2d^2+\frac{8dc}{\mathrm e}+\frac{64c^2}{\mathrm e^2}
        }{
            \left(d+\frac{c\xi k}{2}\right)^2
        }\\
        \hline
        c_2(k) & \Big(\frac{d+2c}{d+c}\Big)^\frac{\xi}{c}\frac{k}{(d+c(k+1))^2} & \frac{
            \frac{5}{4c}+\frac{1}{d\mathrm e}
        }{
            d+\frac{c\xi k}{2}
        }\\
        \hline
    \end{array}
\end{align*}
in the case of globally soft state-action distributions and with $l=\lfloor\frac{k}{M}\rfloor$ and $0\leq q< M$ with $k=Ml+q$ and defining $\beta:=(\varepsilon\rho)^{M-1}$
\begin{align*}
    \begin{array}{|c|c|c|}
        \hline
         &  \text{State-action independent}, c=\frac{\beta}{2M} & \text{State-action dependent}\\
         \hline
        c_1(k) & \left(
            \frac{d+cM}
            {d+cM(l+1)}
        \right)^{\frac{\beta}{cM}} & \frac{c_1(d,c)}{\big(d+\frac{c\beta k}{2M}\big)^2}\\
        \hline
        c_2(k) & \Big(
            \frac{d+cM}{d+c}
        \Big)^2\bigg\lbrack\Big(
            \frac{d+2cM}{d+cM}
        \Big)^{\frac{\beta}{cM}}\frac{Ml}{(d+cM(l+1))^2} + \frac{q}{(d+cM(l+1))^2}\bigg\rbrack & \frac{c_2(d,c)}{d+\frac{c\beta k}{2M}}\\
        \hline
    \end{array}
\end{align*}
in the case of Doeblin ergodic state-action distributions with constants
\begin{align*}
    c_1(d,c)&= \Big(1+\frac{c}{2d}\Big)^2\Bigg\lbrack\left(
                2d^2+\frac{8dc}{\mathrm e}
                +\frac{64c^2}{\mathrm e^2}
            \right)
            \\
        &\hphantom{=\Big(1+\frac{c}{2d}\Big)^2\Bigg\lbrack}+\frac4c
        \Bigg(
            \left(d+\frac c2\right)^2+
            \frac{32c}{\mathrm e}
            \left(d+\frac c2\right)
            +
            \frac{1024c^2}{\mathrm e^2}
        \Bigg)+
        2d^2
        \left(
            2+\frac{5c}{2d}
        \right)^2
        \Bigg],\quad\hspace{-2pt}\text{ and}\\
    c_2(d,c)&= \Big(1+\frac{c}{2d}\Big)\Bigg\lbrack\left(
                \frac{5}{4c}+\frac{1}{d\mathrm e}
            \right)+\frac{
            4\left(d+\frac1c\right)
        }{cd}
        \left(
            d+\frac c2+\frac{16c}{\mathrm e}
        \right)\\
        &\hphantom{= \Big(1+\frac{c}{2d}\Big)\Bigg\lbrack}+
        \frac4d
        \left(
            \frac{8d+4c}{\mathrm e}
            +\hspace{-0.04pt}
            \frac{512c}{\mathrm e^2}
        \right)
        \hspace{-0.04pt}+\hspace{-0.04pt}
        \frac4{cd}
        \left(
            d+\frac c2+\frac{8c}{\mathrm e}
        \right)\hspace{-0.04pt}+\hspace{-0.04pt}
        \frac72
        \left(
            2+\frac{5c}{2d}
        \right)
        \left(
            \frac2c+\frac1d
        \right)
        \Bigg].
\end{align*}
\end{theorem} 
The proof is deferred to Appendix~\ref{app:proofs_inner}. In \cite{icmlpaper}, a recursion to base for the specific learning rate $\alpha_n^{(k)}=\frac{2}{\xi(k+\frac{2}{\xi})}$ was employed for a one-step recursion of the inner loop error of the form
\begin{equation*}\label{eq:innerrecursion1} 
e_{n}^{(k+1)} \le (1-\xi_n \alpha_n^{(k)}) e_n^{(k)}+ (\alpha_n^{(k)})^2 (2\sigma^2 + 4\gamma^2 e_n^{(k)} + 4\gamma^2 \|Q^*\|_\infty^2),
\end{equation*}
to yield the convergence bound. In contrast, we first perform a recursion to base, treating the update dynamics separate before the sampling dynamics. It is possible to relax some of the assumptions, while retaining the same analysis. Comments on assuming monotonicity of stepsizes, including random stepsizes, stepsize schemes that depend on $n$, and randomized, globally soft sampling schemes can be found in Remark~\ref{rem:relax-assumptions}.
\begin{remark}
    Choosing $d=1-c$ and assuming state-action independent stepsizes and globally soft state-action distributions exactly matches the setting of~\cite{icmlpaper}. Comparing bounds then reveals that they only differ in constants, yielding no improvement due to the novel proof technique. However, there are multiple advantages to our new method. On the one hand, it allows us to easily analyze any stepsize scheme, as long as its integrals, respectively sums, (see proof details in Appendix~\ref{app:proofs_inner}) are computable. For instance, it is possible to extend the calculations to stepsizes of the form $(d+ck)^{-p}$ for $p\in(\frac{1}{2},1]$ by careful arithmetic. On the other hand, for state-action independent stepsizes, it allows us to show that for the derived bounds any choice bigger or equal to $c=\xi$ (substitute $\xi$ by $\frac{(\varepsilon\rho)^{M-1}}{M}$ in the Doeblin ergodic case) leads to a loss in rate for $c_2(k)$ and choices of $c\in(0,\xi\rbrack$ other than $c=\frac{\xi}{2}$ lead to a loss in constants (see Remark~\ref{rem:innerloopratesdetstepsizes}). Finally, it allows us to study state-action dependent stepsizes. In contrast to the case of state-action independent stepsizes, where the stepsize parameter $c$ must be carefully chosen (in dependence on model-based parameters in the Doeblin Ergodic case) to avoid a loss in the sample complexity rate giving $c_2(k)$, the rate for state-action dependent stepsizes never changes for any $c\leq1$. Additionally, the presented bounds on $c_2(k)$ for state-action dependent stepsizes have dependency $\lvert\mathcal{S}\rvert\lvert\mathcal{A}\rvert\xi^{-1}$ (substitute $\xi$ by $(\varepsilon\rho)^{M-1}$ in the Doeblin ergodic case) on the state-action visitation parameter instead of $\xi^{-2}$ in the state-action independent case. The former is typically better (see Remarks~\ref{rem:ratesdetvssa}~and~\ref{rem:beta-typically-worse}). While in the globally soft case with state-action independent stepsizes, the dependency can be improved to yield the former, this is not possible in the Doeblin ergodic case (see Remarks~\ref{rem:ratesdetvssa}~and~\ref{rem:ohne-tilman-trick}). Only under stronger assumptions than Doeblin ergodicity only (but much weaker assumptions than globally soft state-action distributions), that nevertheless exclude regular MDP dynamics, can the better dependency on the visitation parameter be recovered (see Remark~\ref{rem:stronger-assumptions}).
\end{remark}

\subsection{Worst-Case Dependencies of the Inner Loop}
\label{sec:inner-loop-worst-case}

Theorem~\ref{prop:inner-conv} provides upper bounds on the accuracy with which the SGD inner loop
approximates a Bellman update. We now investigate to which extent the principal
dependencies appearing in these estimates can be improved in the worst case.
For this, we consider simple lower-bound examples which isolate the effects of
stochastic optimization and state-action visitation. The examples and calculations
are deferred to Appendix~\ref{sec:worst-case-examples}.

\begin{theorem}[Worst-case dependencies of the inner loop]
\label{thm:inner-loop-worst-case}
Suppose Assumption~\ref{ass:analysis} holds.
\begin{enumerate}
    \item There exist MDPs for which, for arbitrary state-action independent stepsizes as well as arbitrary state-action dependent stepsizes it holds
    \[
        e_n^{(k)}
        =
        \Omega\!\left(\frac{\sigma^2}{k}\right).
    \]

    \item For every $|\mathcal A|\geq2$, there exist MDPs and globally soft state-action distributions for which, for arbitrary state-action independent stepsizes as well as state-action dependent stepsizes it holds
    \[
        e_n^{(k)}
        =
        \Omega\!\left(
        \frac{|\mathcal S||\mathcal A|\sigma^2}{\xi k}
        \right).
    \]

    \item There exist MDPs and Doeblin ergodic state-action distributions for which, for arbitrary state-action independent stepsizes as well as state-action dependent stepsizes it holds
    \[
        e_n^{(k)}
        =
        \Omega\!\left(
        \frac{\sigma^2}{k}
        \frac{
        1+\varepsilon\rho+\cdots+(\varepsilon\rho)^{M-1}
        }{
        (\varepsilon\rho)^{M-1}
        }
        \right).
    \]
\end{enumerate}
\end{theorem}

The proof is deferred to Appendix~\ref{sec:worst-case-examples}.

\begin{remark}
First, the lower bound in Theorem~\ref{thm:inner-loop-worst-case} recovers
stochastic rate of $k^{-1}$
already motivating the stepsize choice preceding Theorem~\ref{prop:inner-conv}. This means that the chosen stepsizes in the theorem already attain the optimal rate. Moreover,
Proposition~\ref{prop:asynchronous-regression-lower-bound} in
Appendix~\ref{sec:worst-case-examples} gives an exact rate for the error in the case of state-action independent stepsizes in dependence on the parameter $c$. The bounds used in the proof of the Theorem are optimized at $c=\tfrac{\xi}{2}$ due to estimating $2\alpha-\alpha^2$ by its lower bound $\alpha$, while here it is revealed to be optimized at $c=\xi$ and the thresholds for $c$ over which worse rates arise similarly differ by a factor of 2. Nevertheless, in the Theorem this distinction was omitted, as the focus lay on obtaining the exact constants without incurring overly burdensome terms.

Second, the globally soft example illustrates that increasing the
greediness of the behavior policy cannot in general improve the inner-loop
convergence rate. Greedier sampling may of course be beneficial for the
control objective of reaching and exploiting an optimal path. The objective
considered here is different: $e_n^{(k)}$ measures the approximation of
$T^* Q_n^{(0)}$ over the complete state-action space. Sampling greedy
actions more frequently therefore necessarily leaves fewer observations for
the remaining state-action pairs. In particular, the dependence
$\tfrac{|\mathcal S||\mathcal A|}{\xi}$ obtained for state-action dependent stepsizes cannot in general be improved.

Third, the Doeblin ergodic bounds of Theorem~\ref{prop:inner-conv} use the block length $M$ and
the block-hitting probability $(\varepsilon\rho)^{M-1}$ simultaneously.
The lower-bound examples show that these quantities correspond to different
extreme cases. If reaching a particular state-action pair requires $M-1$
consecutive unlikely transitions, the dependence is of order
$(\varepsilon\rho)^{-(M-1)}$. At the deterministic endpoint with $\rho=1$, a particular
state-action pair may instead only be reached once every $M$ iterations. The reset-chain example interpolates between both extremes, while the proof of Theorem~\ref{prop:inner-conv} has to lower bound the probability of a hit within a
block by $(\varepsilon\rho)^{M-1}$ while simultaneously using blocks of
length $M$, and therefore combines both worst-case estimates before iterating
the recursion. The resulting simultaneous dependence should therefore not be
interpreted as a matching lower bound in both parameters.
\end{remark}

\subsection{Almost Sure Convergence}

Theorem~\ref{prop:inner-conv} shows that the conditional Bellman operator approximation error behaves as
\[\eta_n \le \sqrt{C_1(K_n)} E_n + \sqrt{C_2(K_n)}\,,\]
with $C_1(K_n),C_2(K_n)= \mathcal{O}(K_n^{-1})$. In combination with Proposition~\ref{thm:approx-contraction}
we deduce that
\begin{equation}
\mathbb E\big[E_{n+1} \mid \mathcal F_{n}^{(0)}\big]
\le
\gamma E_n+\sqrt{C_1(K_n)}E_n + \sqrt{C_2(K_n)}\,.
\label{eq:outer-recursion}
\end{equation}
If the inner loop errors are summable, the outer loop contraction dominates, and we get convergence. The proof of the next result is deferred to Appendix~\ref{app:proofs_conv}. 
\begin{corollary}
    \label{thm:conv-result}
    Suppose that $K_n$ 
    satisfies $\sum_{n=0}^\infty \frac{1}{\sqrt{K_n}}<\infty$.
    Then, under the setting of Theorem~\ref{prop:inner-conv}, we have
    \( E_n=
    \|Q_n^{(0)}-Q^*\|_\infty \to 0\) almost surely as $n\to\infty$.
\end{corollary}

\section{Optimal TUF design}\label{sec:cycle-design}

In this section, we explore how to choose the TUF $(1/K_n)$ with the aim of minimizing the total computational cost required to achieve a certain target accuracy. This task can be interpreted as a multilevel optimization problem, inspired by multilevel Monte--Carlo methods \cite{giles2008multilevel} and more recently applied to inverse problems in \citet{weissmann2022multileveloptimizationinverseproblems}, whose proof techniques are closely related to our analysis. The core proof is the same as in~\cite{icmlpaper} with a different condition on the necessary maximal TUF due to the now quadratic nature of $c_1(k)$ as opposed to the previously linear one. In the following, we assume that the computational cost of obtaining the iterate $Q_n^{(0)}$ is proportional to the number of sampled state–action pairs. Specifically, we measure the cost
$${\mathrm{cost}}(Q_n^{(0)})= {\mathrm{cost}}(Q_{n-1}^{(K_{n-1})}) := \sum_{j=0}^{n-1} K_j,$$
which we refer to as the sample complexity of $Q_n^{(0)}$. Given an accuracy of $\delta>0$, our overall goal is to select $N$ and $(K_n)_{n=0}^{N-1}$ solving the constrained optimization problem 
\begin{equation} \label{eq:constrprobl} \min_{N,(K_n)_{n=0}^{N-1}}\ {\mathrm{cost}}(Q_{N}^{(0)}) \quad \text{s.t.}\quad e_N:=\E[E_N]\le \delta\,. 
\end{equation}
To this end, we introduce an effective contraction factor \(\mu\in(\gamma,1)\) and enforce the TUF to be sufficiently low (and hence the cycle length $K_n$ sufficiently large) such that for all $n\in\N_0$,
\begin{equation}\label{eq:mincycle}
    0 <\gamma + \sqrt{C_1(K_n)} \le \mu <1\,.
\end{equation}
Thus, setting $e_n:=\E[E_n]$ for $n=0, \dots, N$, taking expectation on both sides in Equation~\eqref{eq:outer-recursion}, and iterating over $n\in\N$ yields
\begin{equation}
    \label{eq:pql-unroll}
    e_n \le \mu^n e_0 + \sum_{j=0}^{n-1}\mu^{n-1-j}\sqrt{C_2(K_j)}, \quad n \in \N.
\end{equation}
In the subsequent analysis, we will enforce $e_N\le \delta$ by decomposing via Equation~\eqref{eq:pql-unroll} and requiring that
\begin{equation*}
\mu^N e_0 \le \frac{\delta}2\quad \text{and}\quad \sum_{j=0}^{N-1}\mu^{N-1-j}\sqrt{C_2(K_j)}\le \frac\delta2,
\end{equation*}
which fixes the number of outer loops to $N(\delta)\ge\Big\lceil \frac{\log(\delta/(2e_0))}{\log(\mu)} \Big\rceil$ and reduces the design problem to selecting $K_j(\delta),\ j=0,\dots,N(\delta)-1$. Therefore, we will optimize over the upper bound from Equation~\eqref{eq:pql-unroll} and consider so-called quasi-optimal (fixed/variable) TUF schedules (see Definition~\ref{def:quasi-optimal}) which cannot be improved asymptotically as $\delta\to0$ (e.g.~by splitting the error terms in Equation~\eqref{eq:pql-unroll} asymmetrically). For simplicity, we will allow the cycle lengths $(K_j)$ to be real-valued. 
\paragraph{Fixed TUF} We begin by considering the simplest design in which the number of inner SGD steps is held constant across the inner loops. In this case, we end up with minimizing  ${\mathrm{cost}}(Q_{N}^{(0)}) = N K$ under the constraint that the upper bound from Equation~\eqref{eq:pql-unroll} is less than $\delta$. The following theorem quantifies the resulting trade-off between the number of outer iterations and the cost per inner loop. The full proof is given in Appendix~\ref{app:proofs-sample-complexity}.
\begin{theorem}[Fixed TUF]
    \label{thm:pql-fixed-cl}
    Set $\mu=\mu(\gamma)= \frac{1+\gamma}{2}$ and assume the setting of Theorem~\ref{prop:inner-conv}. Then, for $\delta$ sufficiently small the choice 
    $$N(\delta) = 
    \Big\lceil \frac{\log(\frac{\delta}{2e_0})}{\log(\mu)} \Big\rceil,\quad K(\delta)=\frac{4c_2}{\delta^2}\bigg(\frac{1-\mu^{N(\delta)}}{1-\mu}\bigg)^2$$ 
    defines a quasi-optimal fixed TUF with
    \begin{align*}
    \begin{array}{|c|c|c|}
        \hline
         c_2 &  \text{State-action independent} & \text{State-action dependent}\\
         \hline
        \text{Globally soft} & \frac{
2(\sigma^2+2\gamma^2\|Q^*\|_\infty^2)
}{c^2}
\left(
    \frac{d+2c}{d+c}
\right)^2 & \frac{
4|\mathcal S||\mathcal A|
(\sigma^2+2\gamma^2\|Q^*\|_\infty^2)
}{
c\xi
}
\left(
    \frac{5}{4c}+\frac{1}{d\mathrm e}
\right)\\
        \hline
        \text{Doeblin ergodic} & \frac{
2(\sigma^2+2\gamma^2\|Q^*\|_\infty^2)
}{c^2}
\left(
    \frac{d+2cM}{d+c}
\right)^2 & \frac{
4M|\mathcal S||\mathcal A|
(\sigma^2+2\gamma^2\|Q^*\|_\infty^2)c_2(d,c)
}{
c(\varepsilon\rho)^{M-1}
}\\
        \hline
    \end{array}
\end{align*}
and the constant $c_2(d,c)$ defined in Theorem~\ref{prop:inner-conv}, where for state-action independent stepsizes, $c=\tfrac{\xi}{2}$ for globally soft state-action distributions and $c=\frac{(\varepsilon\rho)^{M-1}}{2M}$ for Doeblin ergodic state-action distributions. If the rewards are bounded and $\|Q_0^{(0)}\|_\infty\le \frac C{(1-\gamma)}$ it holds that
\begin{align*}
    \begin{array}{|c|c|c|}
        \hline
         \textnormal{cost}(Q_{N(\delta)}^{(0)}) &  \text{State-action independent} & \text{State-action dependent}\\
         \hline
        \text{Globally soft} & \mathcal O\!\Big(
    \frac{\log((1-\gamma)^{-1}\delta^{-1})}{\xi^2(1-\gamma)^4\log(2(1+\gamma)^{-1})\delta^{2}}
    \Big) & \mathcal O\!\Big(
    \frac{\lvert\mathcal{S}\rvert\lvert\mathcal{A}\rvert\log((1-\gamma)^{-1}\delta^{-1})}{\xi(1-\gamma)^4\log(2(1+\gamma)^{-1})\delta^{2}}
    \Big)\\
        \hline
        \text{Doeblin ergodic} & \mathcal O\!\Big(
    \frac{M^2\log((1-\gamma)^{-1}\delta^{-1})}{(\varepsilon\rho)^{2(M-1)}(1-\gamma)^4\log(2(1+\gamma)^{-1})\delta^{2}}
    \Big) & \mathcal O\!\Big(
    \frac{M\lvert\mathcal{S}\rvert\lvert\mathcal{A}\rvert\log((1-\gamma)^{-1}\delta^{-1})}{(\varepsilon\rho)^{M-1}(1-\gamma)^4\log(2(1+\gamma)^{-1})\delta^{2}}\Big)\\
        \hline
    \end{array}
\end{align*}
as $\delta\to0$ with the order in $\xi,\varepsilon,\rho,M,\gamma$, and the size of the state-action space respectively not depending on any other terms.
\end{theorem}
The sample complexity for the fixed TUF exhibits a logarithmic dependence on $\delta$ arising from the contraction of the Bellman operator, and a quadratic dependence on $\delta$ induced by the approximation of the Bellman operator in the inner loop.
\begin{remark} 
Note that the leading constant of the sample complexity under fixed TUF 
scales by
\[ \frac{1}{(1-\gamma)^4 \log(2(1+\gamma)^{-1})} \sim \frac{1}{(1-\gamma)^{5}}\]
asymptotically as $\gamma\to1$. Moreover, the above result shows that the choice $N(\delta)$, $K(\delta)$ defines a quasi-optimal fixed TUF for the upper bound of Equation~\eqref{eq:pql-unroll}. This is verified in the proof by showing that any pair $\hat N$, $\hat K$ satisfying 
\[ \mu^{\hat N} e_0 + \sqrt{C_2(\hat K)}\sum_{j=0}^{\hat N} \mu^{N-1-j}\le \delta\]
must obey
\[N(2\delta)K(2\delta) \le \hat N \hat K\,.\]
Consequently, under the error bound~\eqref{eq:pql-unroll}, the fixed TUF complexity cannot be improved in terms of its dependence on $1-\gamma$, $\xi$ and $\delta$ under the inner-loop error bound of Theorem~\ref{prop:inner-conv}.
\end{remark}
\paragraph{Optimal TUF Design.}
The fixed TUF treats all outer iterations equally, despite the fact
that their roles differ significantly.
Early in training, when $e_n$ is large, the contraction
term $\gamma e_n$ dominates the dynamics, and only a coarse approximation of the
Bellman operator is required.
Conversely, in later stages of learning, the iterates approach the fixed point,
and progress is limited by the accuracy with which the Bellman operator is
approximated. This observation suggests that computational effort should be distributed
\emph{non-uniformly} across inner loops: short inner loops are sufficient early on, while increasingly accurate (and hence
longer) inner loops are required to reach high accuracy. We now formalize the intuition by optimizing the sequence of cycle lengths $(K_n)$ under a fixed target accuracy $\delta$.

Our final theorem provides an explicit constructs a quasi-optimal schedule for the upper bound of Equation~\eqref{eq:pql-unroll}. We provide a detailed proof in Appendix~\ref{app:proofs-sample-complexity}.
\begin{theorem}
    \label{thm:pql-growing-cl}
    Set \(\mu=\mu(\gamma) = \frac{1+\gamma}{2}\) and assume the setting of Theorem~\ref{prop:inner-conv}. Then, for $\delta$ sufficiently small the choice
    \begin{equation*}
    N(\delta)
    = \Big\lceil \tfrac{\log(\frac{\delta}{2e_0})}{\log(\mu)} \Big\rceil,\quad 
    K_j(\delta) = C_{\delta}\mu^{\frac{2}{3}(N(\delta)-1-j)}\,,\quad\text{with}\quad
    C_{\delta}
    = \frac{4c_2}{\delta^2}
    \left(\frac{1-\mu^{\frac{2}{3}N(\delta)}}{1-\mu^{\frac{2}{3}}}\right)^2
    \end{equation*}
     for $j=0,\dots,N(\delta)-1$ defines a quasi-optimal TUF schedule with $c_2$ chosen as in Theorem~\ref{thm:pql-fixed-cl}. If the rewards are bounded and $\|Q_0^{(0)}\|_\infty\le \frac C{(1-\gamma)}$ it holds
    \begin{align*}
    \begin{array}{|c|c|c|}
        \hline
         \textnormal{cost}(Q_{N(\delta)}^{(0)}) &  \text{State-action independent} & \text{State-action dependent}\\
         \hline
        \text{Globally soft} & \mathcal O\!\Big(
    \frac{1}{\xi^2(1-\gamma)^5\delta^{2}}
    \Big) & \mathcal O\!\Big(
    \frac{\lvert\mathcal{S}\rvert\lvert\mathcal{A}\rvert}{\xi(1-\gamma)^5\delta^{2}}
    \Big)\\
        \hline
        \text{Doeblin ergodic} & \mathcal O\!\Big(
    \frac{M^2}{(\varepsilon\rho)^{2(M-1)}(1-\gamma)^5\delta^{2}}
    \Big) & \mathcal O\!\Big(
    \frac{M\lvert\mathcal{S}\rvert\lvert\mathcal{A}\rvert}{(\varepsilon\rho)^{M-1}(1-\gamma)^5\delta^{2}}\Big)\\
        \hline
    \end{array}
\end{align*}
as $\delta\to0$ with the order in $\xi,\varepsilon,\rho,M,\gamma$, and the size of the state-action space respectively not depending on any other terms.
\end{theorem}
The theorem also shows that choosing the cycle length to increase geometrically at rate $\mu^{-\frac{2}3 n}$ improves the sample complexity by removing the logarithmic factor $|\log(\frac1{(1-\gamma)\delta})|$. The geometrically increasing cycle lengths arise naturally from the structure of the error recursion. Recall that, after $N$ outer iterations, the error satisfies
\[
e_N \le \mu^N e_0 + \sum_{j=0}^{N-1}\mu^{N-1-j}\sqrt{C_2(K_j)},
\]
showing that the approximation error generated in cycle \(j\) is discounted by the factor $\mu^{N-1-j}$. Consequently, inaccuracies produced in early cycles have substantially less influence on the final error than inaccuracies produced in later cycles. Using a fixed TUF, therefore, allocates computational effort inefficiently, solving early inner problems too accurately and introducing an additional logarithmic overhead. In contrast, the optimal variable schedule balances the discounted approximation errors across cycles by increasing $K_j$ geometrically.

\begin{figure}[ht!]
\begin{center}
\includegraphics[width=0.9\textwidth]{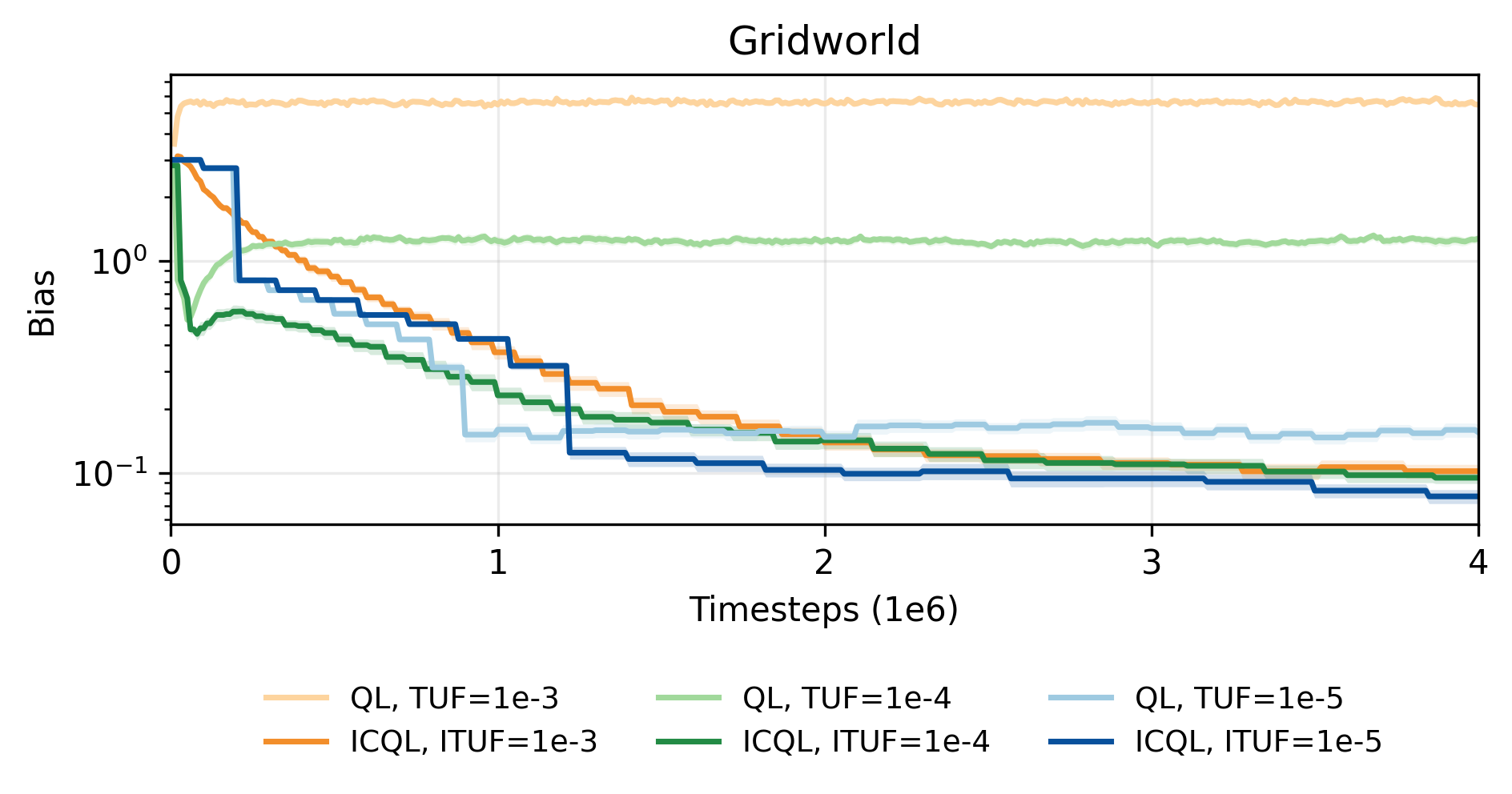}
\caption{Q-learning on the GridWorld of Appendix~\ref{app:GW} with \(\gamma=0.9\), globally soft state-action sampling, and state-action independent stepsizes with $c=\frac{1}{104}$. Fixed-cycle Q-learning with \(K\in\{10^3,10^4,10^5\}\) is compared with increasing cycle Q-learning (ICQL), which uses geometrically decreasing TUFs with rate $\gamma^{-\frac23n}$ initialized at the same cycle lengths. ITUF denotes the initial TUF. Shaded regions are 95\% confidence intervals over 50 random seeds.}
\label{fig:bias}
\end{center}
\vspace{-4mm}
\end{figure}

Although this constitutes only a logarithmic improvement over fixed target update schedules from a worst-case theoretical perspective, the numerical experiments in Appendix~\ref{app:adv-ic} demonstrate that the resulting gains can be substantial in practice. As an illustration of the theorem, Figure~\ref{fig:bias} compares different constant TUFs with the optimal decreasing TUF. The plot shows the bias $\|Q_n-Q^*\|_\infty$, which converges rapidly to zero under the optimal schedule. We observe that constant TUF can decrease the bias fast, but ultimately saturates. In contrast, decreasing TUF can decrease equally fast without saturation (caused by the increasingly precise Bellman approximation).

\begin{remark}
Similarly as in the fixed TUF case, to prove that the choice $N(\delta)$, $K_j(\delta)$, $j=1,\dots,N(\delta)-1$ is quasi-optimal for the upper bound of Equation~\eqref{eq:pql-unroll} we derive that any choice $\hat N$, $\hat K_j$, $j=0,\dots,\hat N-1$ satisfying
\[
    \mu^{\hat N} e_0 + \sum_{j=0}^{\hat N-1}\mu^{\hat N-1-j}\sqrt{C_2({\hat K_j})}\le \delta
\]
must obey
\[ \sum_{j=0}^{N(2\delta)-1} K_j(2\delta)\le \sum_{j=0}^{\hat N-1} \hat K_j\,.\]
Consequently, under the error bound \eqref{eq:pql-unroll} the variable TUF complexity cannot be improved in terms of its dependence on $1-\gamma$, $\xi$ and $\delta$ under the inner-loop error bound of Theorem~\ref{prop:inner-conv}.
\end{remark}
For convenience of the reader we added a detailed formulation of the resulting algorithm in Appendix~\ref{sec:algorithm}. We call the algorithm  \emph{Increasing-Cycle Q-Learning} (ICQL) as it uses the principled geometrically increasing cycle lengths and hence decreasing TUFs. The decreasing TUF principle can be integrated readily into standard DQN implementations, as illustrated in \cite{icmlpaper}.

The Doeblin ergodic bounds follow the same qualitative behavior as in the globally soft
case, with the one-step visitation parameter $\xi$ replaced by the effective visitation
parameter $(\varepsilon\rho)^{M-1}/M$. Moreover, denoting the respective visitation parameter as $p$, state-action dependent stepsizes improve
the dependence on state-action visitation from order $p^{-2}$ to
$|\mathcal S||\mathcal A|p^{-1}$, which is typically preferable (see Remark~\ref{rem:beta-typically-worse}).
While the latter dependence can also be recovered for state-action independent stepsizes
under globally soft sampling, this is generally not possible under Doeblin ergodicity
without stronger assumptions (see Remarks~\ref{rem:ratesdetvssa},\ref{rem:stronger-assumptions} and~\ref{rem:ohne-tilman-trick}). State-action dependent
stepsizes also attain this rate without tuning the stepsize parameter to the visitation properties
of the model, which in the case of Doeblin ergodic sampling includes the model-based, possibly unknown quantities $\rho$ and $M$. We investigate this advantage empirically in Appendix~\ref{app:adv-sa-dep}. As a preview, Figure~\ref{fig:main-stepsize-sensitivity} compares ICQL with state-action-independent and state-action-dependent stepsizes. With state-action independent stepsizes, only the choice of \(c=1/104\) reaches the low-bias regime, while with state-action dependent stepsizes, both \(c=1\) and \(c=1/10\) reach small bias, while the much smaller choice \(c=1/104\) converges markedly more slowly. State-action dependent stepsizes do not make performance invariant to every arbitrary value of \(c\), but it removes the need to scale the coefficient to the global state-action visitation probability. Appendix~\ref{app:adv-sa-dep} shows that this distinction persists for a larger discount factor and under Doeblin ergodic sampling.

\begin{figure}[ht!]
\begin{center}
\includegraphics[width=0.9\textwidth]{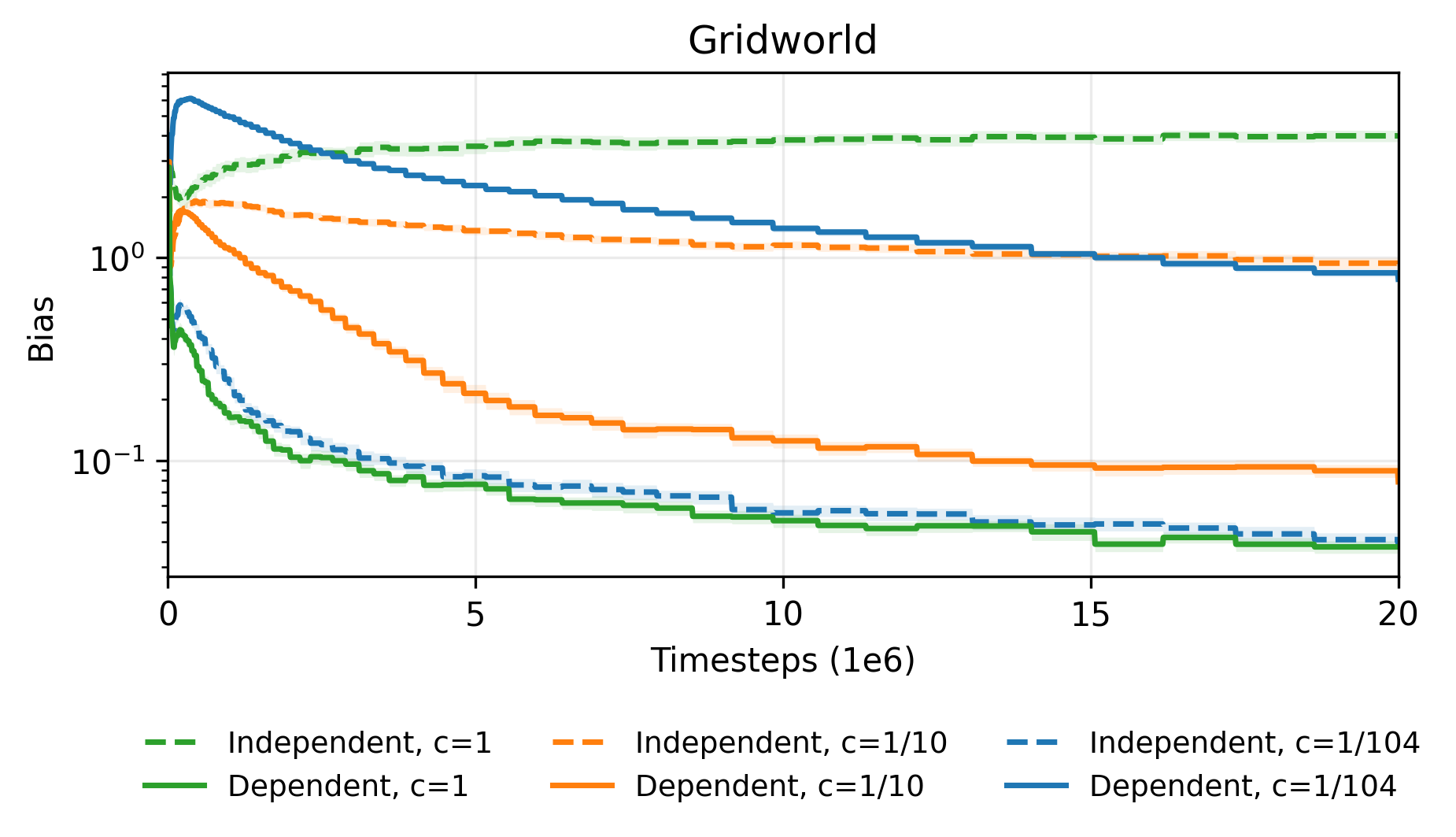}
\caption{ICQL on the GridWorld of Appendix~\ref{app:GW} with \(\gamma=0.9\), globally soft state-action sampling, and initial cycle length \(K_0=10^4\), corresponding to an initial target update frequency of \(10^{-4}\). State-action-independent and state-action-dependent stepsizes are compared for \(c\in\{1/104,1/10,1\}\) over \(2\times10^7\) updates. Shaded regions are 95\% confidence intervals over 50 random seeds.}
\label{fig:main-stepsize-sensitivity}
\end{center}
\vspace{-4mm}
\end{figure}

\section{Contributions and Future Work}\label{sec:contribution}
This article builds on the principled approximate dynamic programming view of target networks, interpreting periodic target fixing as a nested Bellman approximation scheme. We show that the TUF controls the bias-variance trade-off in Bellman operator approximation and governs convergence behavior. For tabular Q-learning with fixed targets, we derive refined non-asymptotic convergence bounds under asynchronous sampling and SGD updates of the inner loop (the mean squared Bellman error minimization), covering globally soft sampling and Markov trajectory sampling under uniform reachability, without stationary initialization or mixing-time burn-in. Optimizing the derived inner-outer error bound yields a quasi-optimal schedule with geometrically increasing cycle lengths. Compared with the quasi-optimal fixed schedule for the same bound, this allocation removes the additional logarithmic $\varepsilon$-dependence from the sample-complexity upper bound.
In particular, with state-action independent stepsizes using calibrated coefficients we obtain an $\mathcal{O}((1-\gamma)^{-5}p^{-2}\varepsilon^{-2})$ sample complexity bound for tabular Q-learning with optimally decreasing TUFs, where $p$ is the effective visitation parameter defined in Theorem~\ref{Thm:1}. State-action dependent stepsizes remove the need for such visitation-based coefficient calibration. Complementary lower-bound examples show that the stochastic inner-loop error rate and key visitation dependencies cannot generally be improved. As an illustration of the results we consider a GridWorld. Our experiments illustrate the stabilizing effect of decreasing TUFs and the effects of trajectory sampling and stepsize calibration.

This theory article was motivated by a concrete practical problem: the choice of target network update frequencies in Q-learning and DQN, and the lack of theoretical guidance for this design decision. Our work opens several directions for future research. (i) To further bridge the gap to modern deep reinforcement learning practice, it is necessary to move beyond SGD and analyze inner-loop optimization with adaptive methods such as ADAM. In this work, the inner loop was modeled as SGD applied to a quadratic objective arising from Bellman regression. Extending the analysis to ADAM therefore requires a theoretical understanding of its behavior on (stochastic) quadratic objectives, which remains an active area of research.
(ii) In the absence of a theoretical analysis, it is of practical interest to investigate whether the proposed approach remains effective when combined with adaptive optimization methods such as ADAM as well. Furthermore, our approach may be applicable beyond Q-learning and DQN to other ADP algorithms that employ target network freezing. Allocating fewer inner-loop iterations to earlier updates where the contraction dominates the approximation errors should still be advantageous. Preliminary experimental results in these directions are provided in \cite{icmlpaper}. 
(iii) Given the practical success of DQN and target networks' crucial role it begs the question if via a stricter analysis its sample complexity can improve upon the sample complexity of $Q$-learning. Obtaining optimal dependency according to the generative model lower bound on the size of the state-action space might be achieved by analyzing the inner loop directly in the $l^\infty$-norm and using high probability bounds relying on the variance. Likewise, improvements on the dependency in $\gamma$ could be achieved by estimating the variances of the $Q$-estimators only once at the end instead of in each inner loop.
(iv) The approximate Bellman contraction perspective considered in this paper naturally suggests extensions beyond predetermined TUF schedules. The outer-loop recursion in Proposition~\ref{thm:approx-contraction} shows that progress depends not directly on the number of inner iterations, but on the resulting Bellman approximation accuracy $\eta_n$. This observation motivates \emph{accuracy-triggered target updates}, in which the target network is updated as soon as the inner loop achieves a prescribed approximation accuracy, rather than after a fixed number of steps. Concretely, instead of fixing the cycle lengths $K_n$ in advance, one specifies a sequence of accuracy thresholds for $\eta_n$ and terminates the inner loop once the desired accuracy is reached. A heuristic tabular mechanism for estimating $\eta_n$ from online TD-error statistics, together with a first illustrative GridWorld experiment, was outlined in \cite{icmlpaper}. Establishing guarantees for these accuracy estimates and the resulting stopping rules remains a direction for future work.
(v) State-action-dependent stepsizes adapt the pace of learning to local visitation, which can improve stability when the information available differs across state-action pairs. A similar principle could guide target updates: individual target values could be refreshed according to their local approximation quality rather than updating the entire target at once. Since the accuracy of each inner-loop fit depends on the variance of its stochastic Bellman target, distributional estimates of these targets, together with local visit counts, could guide these refresh decisions. Such variance-sensitive rules could be combined with the accuracy-triggered stopping approach above. Analyzing partially refreshed targets would require extending the current inner–outer error decomposition.
(vi) Our inner-loop analysis uses uniform conditional
reachability bounds across the permitted time-varying
Markov kernels, allowing the sampling distribution to
change within that model. This flexibility is an important prerequisite for studying evolving replay buffers without assuming near-stationarity of their data: changes in the behaviour policy alter the transitions entering the buffer, while buffer refresh and replay determine which stored transitions are reused. Extending the analysis to this setting would require controlling the dependencies and possible fitting bias introduced by repeatedly using stored transitions over multiple outer loop updates.

\section*{Code}
The code for the experiments is on GitHub: \url{https://github.com/BommeHD/ICQL.git}. For long-term archival stability, the codebase has additionally been permanently deposited on Zenodo under DOI~\href{https://doi.org/10.5281/zenodo.20287291}{10.5281/zenodo.20287291}\cite{codebase}. This is the same codebase used in \cite{icmlpaper}, although only part of it was used in this paper.


\acks{The authors acknowledge support by the state of Baden-Württemberg through bwHPC and the German Research Foundation (DFG) through grant INST 35/1597-1 FUGG as well as project CRC/TRR 388 ``Rough Analysis, Stochastic Dynamics and Related Fields'' – Project ID 516748464. The authors declare that they have no competing interests.}

\newpage

\appendix
\section{Algorithmic Details} \label{sec:numerics}

\subsection{Increasing-Cycle Q-Learning}\label{sec:algorithm}
In this section, we present the concrete algorithmic instantiation using SGD in the inner loop. This setting corresponds to classical periodic Q-learning in the tabular case.

Motivated by the refined convergence analysis of
Sections~\ref{sec:convanalysis} and~\ref{sec:cycle-design}, we propose to increase the number of SGD updates performed between target synchronizations over time. Early inner loops use short target-freezing periods to exploit the contraction of the Bellman operator efficiently, while later inner loops gradually decrease the TUF to reduce approximation error and avoid convergence saturation.

The resulting algorithm, termed \emph{Increasing-Cycle Q-Learning} (ICQL), differs from standard periodic Q-learning in the choice of the cycle lengths $(K_n)$, which are grown geometrically. Algorithm~\ref{alg:icql} presents the practical variant used in our experiments, with $K_n=\lceil K_0\gamma^{-\frac23n}\rceil$ for $0<\gamma<1$. Theorem~\ref{thm:pql-growing-cl} establishes its stated guarantees for the
$\mu$-based schedule specified there, where
$\mu=\frac{(1+\gamma)}2$; the experimental variant follows the
same geometric allocation principle.

\begin{algorithm}[!htb]
\caption{Increasing-Cycle Q-Learning (ICQL)}
\label{alg:icql}
\begin{algorithmic}[1]
\STATE {\bfseries Input:} Initial cycle length $K_0$
\STATE Initialize $Q: \mathcal{S} \times \mathcal{A} \to \mathbb{R}$ arbitrarily, $Q^-=Q$
\FOR{Outer Bellman iteration with $n = 0$ {\bfseries to} $N-1$}
    \STATE Set cycle length $K_n = \Big\lceil K_0\,\gamma^{-\tfrac23 n} \Big\rceil$
    \FOR{Inner iteration with $k = 0$ {\bfseries to} $K_n-1$}
         \STATE Draw $s,a$ from state-action distribution
         \STATE Draw $r, s'$ from environment dynamics
         \STATE Compute $\delta=r + \gamma \max_{a' \in \mathcal{A}} Q^-(s', a')$ and $\alpha$
         \STATE Update $Q(s,a) \leftarrow (1-\alpha) Q(s,a) + \alpha \,\delta$
      \ENDFOR
      \STATE $Q^- \leftarrow Q$ (update delayed target)
   \ENDFOR
\end{algorithmic}
\end{algorithm}

\subsection{GridWorld and experimental protocol}
\label{app:GW}

\begin{figure*}[ht!] 
    \begin{center}
    \begin{tikzpicture}[
        square/.style={
            minimum size=1cm,
            draw=black,
            thick,
            font=\large,
            align=center,
            inner sep=0pt
        },
        arrow/.style={
            -{Stealth[length=4pt,width=4pt]},
            thick
            },
        baseline=(current bounding box.center)
    ]
    \matrix (m) [matrix of nodes,
            nodes={square},
            row sep=-\pgflinewidth,
            column sep=-\pgflinewidth]{
        |[fill=gray!20]|S&1&|[fill=red!20]|B&3 \\
        4&5&6&7\\
        |[fill=orange!20]|8&|[fill=orange!20]|9&|[fill=red!20]|B&11\\
        |[fill=orange!20]|12&|[fill=orange!20]|13&|[fill=red!20]|B&|[fill=green!20]|G\\
    };

    \draw[arrow, gray] ([xshift=0.375cm]m-1-1.center) -- ([xshift=0.375cm]m-1-2.west);
    \draw[arrow, gray] ([yshift=-0.375cm]m-1-1.center) -- ([yshift=0.375cm]m-2-1.center);
    \draw[arrow, gray] ([xshift=0.375cm]m-2-1.center) -- ([xshift=0.375cm]m-2-2.west);
    \draw[arrow, gray] ([yshift=-0.375cm]m-1-2.center) -- ([yshift=0.375cm]m-2-2.center);
    \draw[arrow, gray] ([xshift=0.375cm]m-1-1.center) -- ([xshift=0.375cm]m-1-2.west);
    \draw[arrow, gray] ([xshift=0.375cm]m-2-2.center) -- ([xshift=0.375cm]m-2-3.west);
    \draw[arrow, gray] ([xshift=0.375cm]m-2-3.center) -- ([xshift=0.375cm]m-2-4.west);
    \draw[arrow, gray] ([yshift=-0.375cm]m-2-4.center) -- ([yshift=0.375cm]m-3-4.center);
    \draw[arrow, gray] ([yshift=-0.375cm]m-3-4.center) -- ([yshift=0.375cm]m-4-4.center);
    \end{tikzpicture}
    \hspace{1cm}
    \begin{tabular}{c|c|c|c}
        \textbf{State Type} & \textbf{Reward Distribution} & \textbf{Mean} & \textbf{Variance} \\ \hline
        Start \& Default & $\{-0.08, 0.05\}$, $p=0.5$ & $-0.015$ & $0.004225$ \\ 
        Goal & $\{0.5, 1.5\}$, $p=0.5$ & $1.0$ & $0.25$ \\ 
        Stochastic Region & $\{-2.1, 2.0\}$, $p=0.5$ & $-0.05$ & $4.2025$ \\ 
        Bomb & deterministic: $-3$ & $-3$ & $0$ \\ 
    \end{tabular}
    \caption{Grid World environment used for numerical experiments. The agent starts at state S (gray) and aims to reach the goal state G (green) while avoiding the bomb states B (red). The orange states represent the high variance region. The two optimal paths are indicated by the gray arrows.}
    \label{fig:gw-env}
    \end{center}
\end{figure*}

We evaluate the proposed ICQL in a stochastic $4\times 4$ GridWorld (Figure~\ref{fig:gw-env}). The GridWorld environment consists of 52 state-action pairs, since taking an action, which would lead to the agent leaving the grid, leads to hovering in place. Rewards are received upon leaving each state. Each step in the grid incurs a small negative expected reward, encouraging the agent to find the shortest path to the goal. The difficulties lie in the high variance of the rewards in this region, which can mislead the learning algorithm into overestimating the value of actions leading into it. The optimal paths avoid the high variance region because the expected reward there is lower than that of the default states, despite the potential for high positive rewards. The optimal Q-value at the start state with action $a \in \{\mathrm{down},\mathrm{right}\}$ is $0.4615$ for discount factor set to $\gamma=0.9$ and $0.6551$ for $\gamma=0.95$.

All reported curves average 50 independent runs. The Q-functions are initialized at zero and trained for \(4\times10^6\) and \(20\times10^6\) updates respectively. Evaluations are performed every \(10^4\) updates using a greedy policy. Each evaluation starts in the upper-left state and lasts seven environment steps, which is sufficient to reach and leave the goal state. The score panels display a centered moving average over 21 evaluation points. The bias panels report
$\|Q_n^{(0)}-Q^*\|_\infty$, evaluated using the target
matrix fixed at the beginning of each outer cycle.
Shaded regions are 95\% confidence intervals across
the 50 runs.

We consider two state-action sampling mechanisms. In the globally soft setting, a state-action pair is sampled independently and uniformly at each update, so that the visitation probability is \(\xi=1/52\). In the Markovian setting, the agent follows an uninterrupted environment trajectory and selects actions uniformly at random. We also consider two stepsize counters. With a state-action-independent counter, the inner-loop stepsize is set to
\(
\alpha_k=\tfrac{1}{1+ck},
\)
where \(k\) counts all updates in the current target-freezing cycle. With state-action-dependent counters, the stepsize used for \((s,a)\) is
\(
\alpha_k(s,a)=\tfrac{1}{1+cN_k(s,a)},
\)
where \(N_k(s,a)\) is the number of updates of that pair in the current cycle. Because the two counters operate on different scales, the baseline comparison in Appendix~\ref{app:adv-ic} uses \(c=1/104\) for the global counter and \(c=1\) for the local counters. Appendix~\ref{app:adv-sa-dep} varies \(c\) explicitly.

\subsection{Advantage of ICQL over QL}
\label{app:adv-ic}

We compare fixed-cycle Q-learning with cycle lengths \(K\in\{10^3,10^4,10^5\}\) against ICQL initialized with the same respective cycle lengths. Equivalently, the fixed target update frequencies are \(10^{-3}\), \(10^{-4}\), and \(10^{-5}\), while the corresponding ICQL initial target update frequencies have the same values. The ICQL cycle lengths subsequently grow according to \(K_n=\lceil K_0\gamma^{-2n/3}\rceil\).

\begin{figure*}[ht!]
\begin{center}
\includegraphics[width=0.9\textwidth]{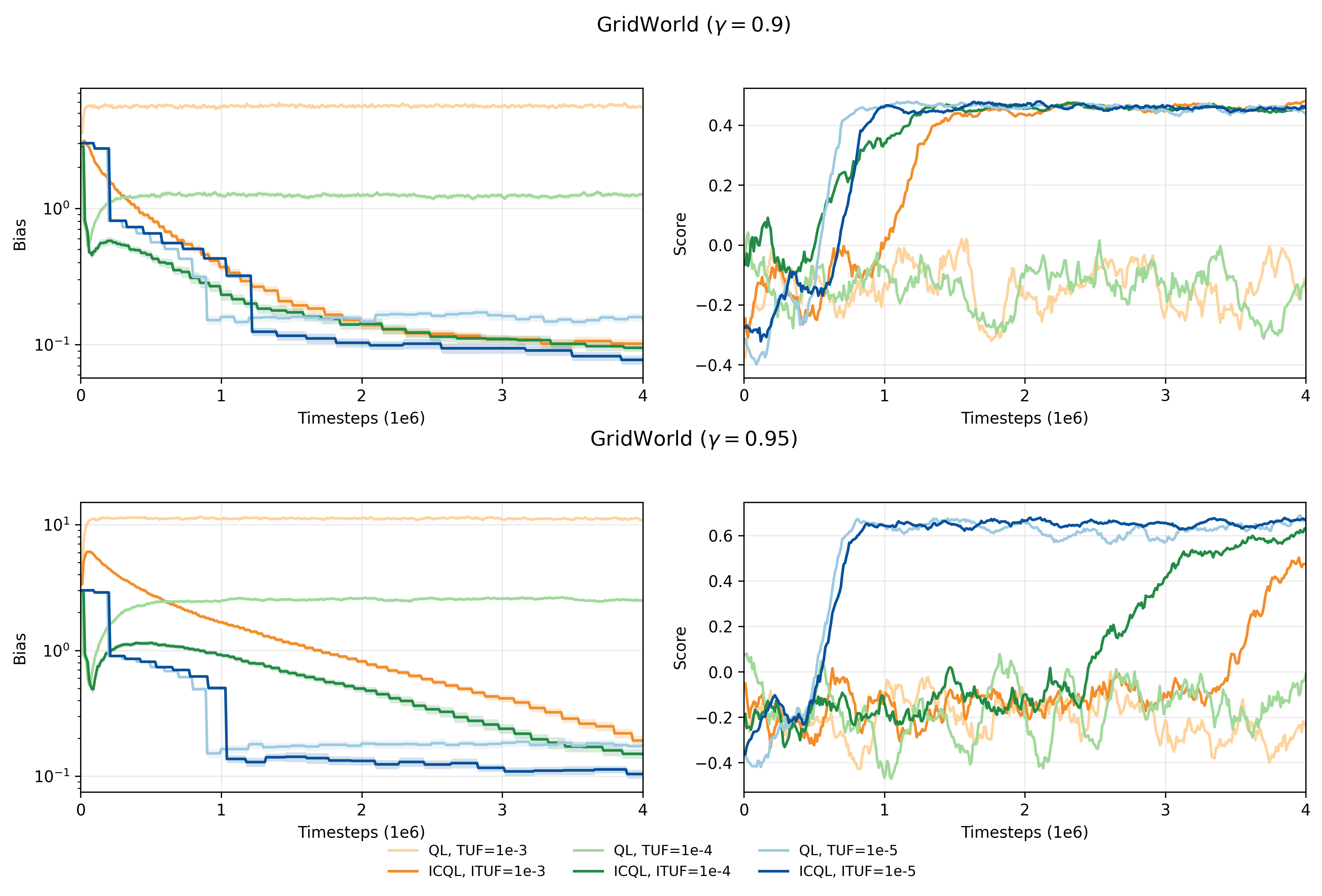}
\caption{Fixed-cycle Q-learning and ICQL on the GridWorld of Appendix~\ref{app:GW} for \(\gamma=0.9\) (top) and \(\gamma=0.95\) (bottom). Bias is shown on the left and the greedy-policy evaluation score on the right. The setting uses uniform state-action sampling and the state-action-independent stepsize \(\alpha_k=\frac1{(1+k/104)}\).}
\label{fig:a3-gamma}
\end{center}
\end{figure*}

Figure~\ref{fig:a3-gamma} shows the globally soft, state-action-independent setting for \(\gamma\in\{0.9,0.95\}\). For both discount factors, fixed-cycle Q-learning displays the characteristic speed-accuracy trade-off. Short cycles initially move rapidly but settle at large bias, whereas the longest fixed cycle reaches a substantially smaller error but makes slower early progress. ICQL retains the favorable early behavior associated with its initialization while continuing to reduce the bias as its cycles grow. At \(\gamma=0.9\), all three ICQL initializations finish with bias close to \(10^{-1}\), while the fixed schedules with \(K=10^3\) and \(K=10^4\) remain at much larger error. The same ordering is visible at \(\gamma=0.95\), where the weaker Bellman contraction makes the plateaus of the short fixed cycles even more pronounced. The score curves are consistent with the bias results: configurations that reach the low-bias regime learn the high-return policy, while configurations with persistent bias remain unstable or in a low-score regime. For the larger initial cycles, the score improvement occurs later, as expected from their slower initial target-update schedule.

\begin{figure*}[ht!]
\begin{center}
\includegraphics[width=0.9\textwidth]{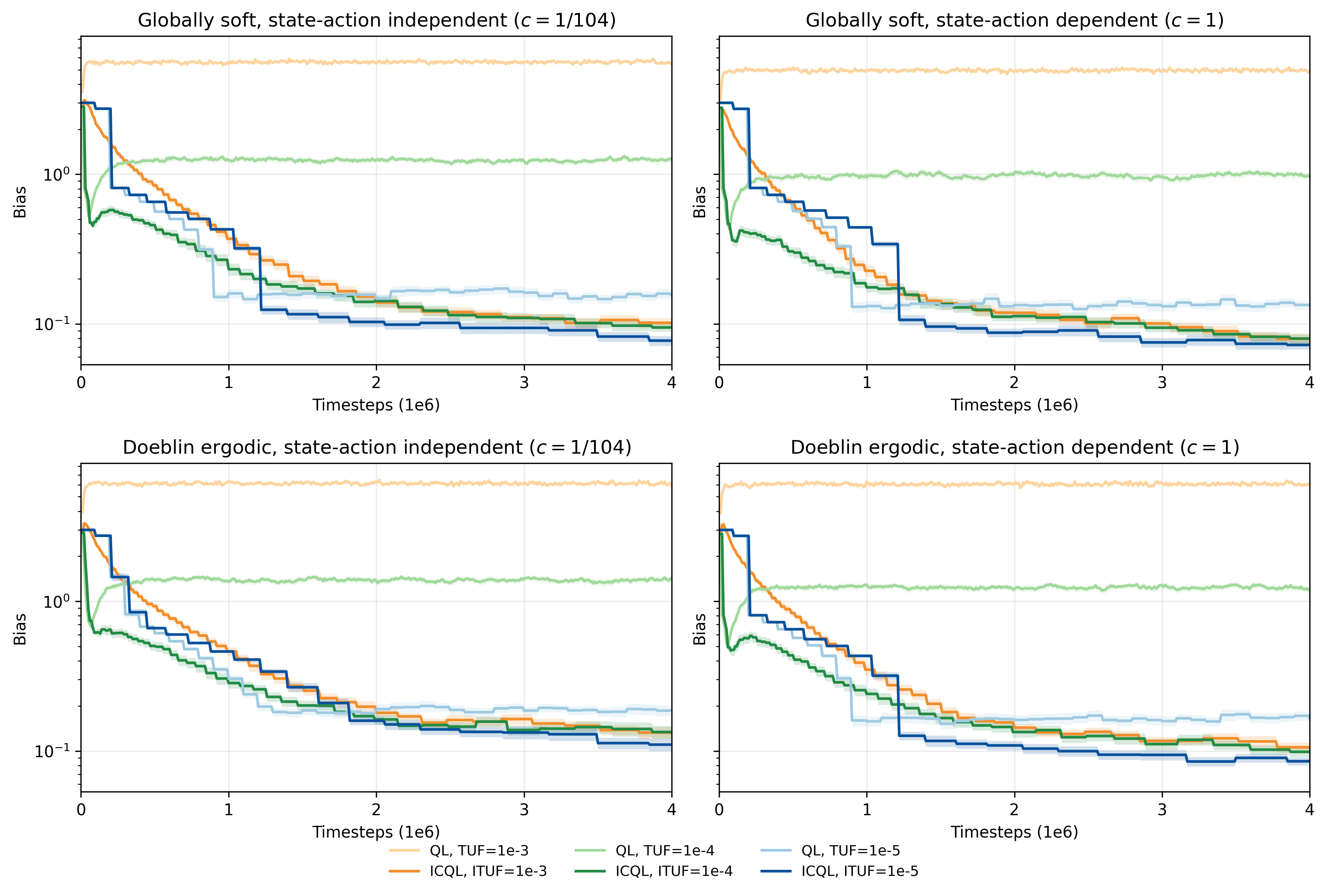}
\caption{Bias of fixed-cycle Q-learning and ICQL at \(\gamma=0.9\) across globally soft state-action sampling and Markovian rollouts (rows), with state-action-independent and state-action-dependent stepsizes (columns). In all four settings, fixed cycles approach cycle-length-dependent plateaus, whereas ICQL continues to reduce the bias.}
\label{fig:a3-regimes}
\end{center}
\end{figure*}

Figure~\ref{fig:a3-regimes} tests whether this qualitative conclusion depends on the sampling process or on the choice of stepsize counter. We use \(\gamma=0.9\) and compare globally soft sampling with Doeblin ergodic sampling, in each case with state-action-independent (using $c=\tfrac{1}{104}$) and state-action-dependent (using $c=1$) stepsizes. In every panel, the fixed schedules approach cycle-length-dependent error floors: \(K=10^3\) gives the largest residual bias, \(K=10^4\) gives an intermediate plateau, and \(K=10^5\) reaches the smallest fixed-schedule bias. By contrast, all ICQL variants continue to improve and finish near or below the best fixed-cycle result.

\subsection{Advantage of state-action dependent stepsizes over state-action independent stepsizes}
\label{app:adv-sa-dep}

The finite-time bounds require the coefficient of a state-action-independent stepsize to be calibrated to the visitation probability, whereas state-action-dependent stepsizes use the visit count of the updated pair and admit the canonical choice \(c=1\). We investigate this distinction using ICQL with initial cycle length \(K_0=10^4\), corresponding to an initial target update frequency of \(10^{-4}\). For both stepsize types we compare \(c\in\{1/104,1/10,1\}\).

\begin{figure*}[ht!]
\begin{center}
\includegraphics[width=0.9\textwidth]{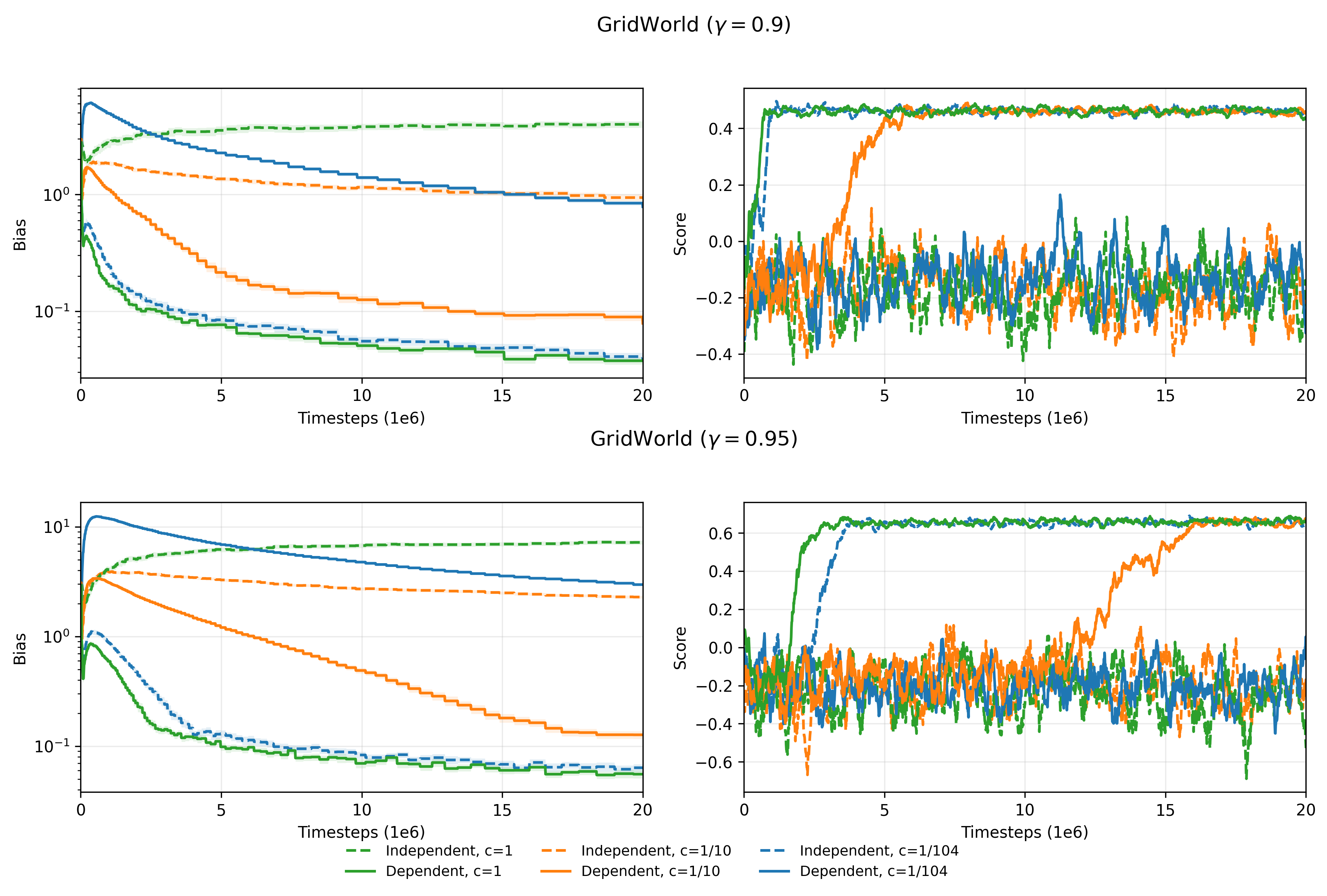}
\caption{Stepsize sensitivity of ICQL with initial cycle length \(K_0=10^4\) under uniform state-action sampling for \(\gamma=0.9\) (top) and \(\gamma=0.95\) (bottom). Bias is shown on the left and evaluation score on the right. Dashed curves use state-action independent stepsizes and solid curves use state-action dependent stepsizes. The appropriate choices are \(c=\frac1{104}\) for the global counter and \(c=1\) for the local counters.}
\label{fig:a4-gamma}
\end{center}
\end{figure*}

Figure~\ref{fig:a4-gamma} reports bias and score under globally soft sampling for \(\gamma\in\{0.9,0.95\}\). For state-action-independent stepsizes, the visitation-calibrated value \(c=1/104\) is the only tested choice that reaches the small-bias regime, while the larger values \(c=1/10\) and \(c=1\) plateau at substantially larger error. For state-action-dependent stepsizes, the ordering is reversed. The canonical choice \(c=1\) achieves the smallest final bias, \(c=1/10\) improves more slowly, and \(c=1/104\) produces a larger residual error. The distinction becomes sharper at \(\gamma=0.95\). The score panels show the same practical consequence: the two theoretically appropriate combinations, state-action independent stepsizes with \(c=1/104\) and state-action dependent stepsizes with \(c=1\), are the configurations that reliably enter the high-score regime within the displayed horizon.

\begin{figure*}[ht!]
\begin{center}
\includegraphics[width=0.9\textwidth]{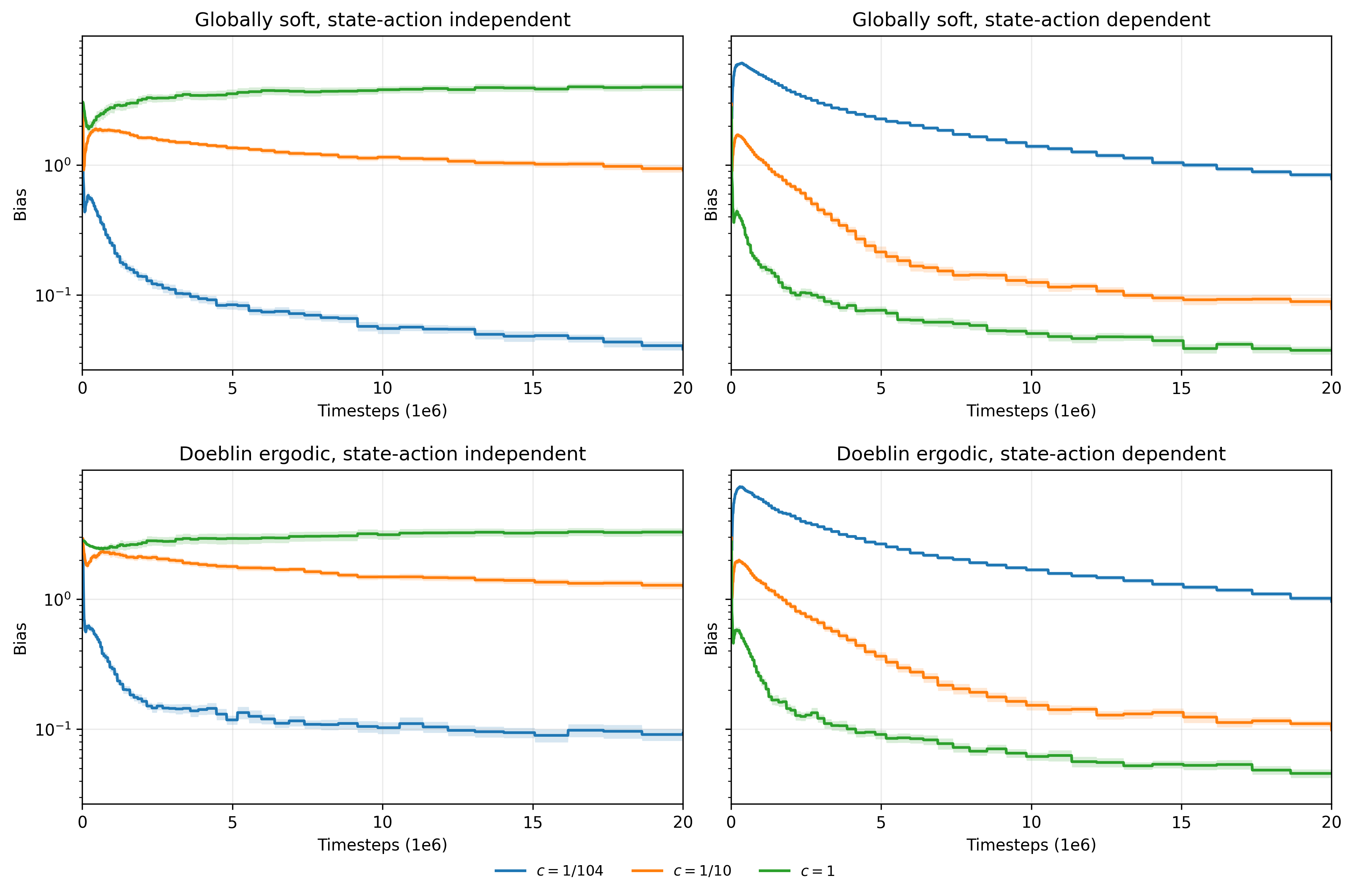}
\caption{Bias sensitivity to \(c\) for ICQL with \(K_0=10^4\) and \(\gamma=0.9\). Rows compare globally soft sampling with Doeblin ergodic sampling, and columns compare state-action independent with state-action dependent stepsizes.}
\label{fig:a4-regimes}
\end{center}
\end{figure*}

Figure~\ref{fig:a4-regimes} repeats the bias comparison at \(\gamma=0.9\) under globally soft and Doeblin ergodic sampling. The preferred value for state-action independent stepsizes remains \(c=\frac1{104}\), whereas the preferred value for state-action dependent remains \(c=1\). Under globally soft sampling, these choices finish with biases of approximately \(0.10\) and \(0.09\), respectively, while under Markovian rollouts, both finish close to \(0.10\). Thus, the experiment should not be interpreted as saying that state-action dependent stepsizes are insensitive to every arbitrary numerical value of \(c\). Rather, the observations are consistent with the theoretical
distinction: the guaranteed stochastic-error rate can
deteriorate under inappropriate global coefficient choices,
whereas local visit-count stepsizes retain that rate for
every fixed admissible $0<c\le1$.
The canonical local choice $c=1$ performs well across the
discount factors and sampling mechanisms considered here,
while global schedules require visitation-based calibration.

\section{Refined SGD Analysis: Proofs of Section~\ref{sec:convanalysis}}

For the subsequent analysis let for iteration $j\in\mathbb{N}_0$ of inner cycle $n\in\mathbb{N}_0$ denote $(S_n^{(j)},A_n^{(j)})$ the sampled state-action pair and $\big(R_n^{(j)},(S')_n^{(j)}\big)$ the sampled pair of reward and next state sampled for the calculation of the target, whose distribution only depends on the immediately preceding state-action pair, where we extend the sampling dynamics of each inner cycle beyond the actual termination iteration $K_n$ for purposes of well-definedness of stopping times used in the proofs. In the case of Doeblin ergodic state-action distributions, regular MDP trajectories may be modeled by setting $S_n^{(j+1)}=(S')_n^{(j)}$. We denote the history up to the $k$-th inner step of cycle $n$ for $k\in\mathbb N_0$ as
\begin{align*}
\{Q\}_n^{(k)}
&:= \{Q_i^{(j)} : i<n,\; 0\le j< K_i\}\cup
\{Q_n^{(j)} : 0\le j\le k\},\\
\{(s,a,r,s')\}_n^{(k)}
&:= \{(S_{i}^{(j)},A_{i}^{(j)},R_i^{(j)},(S')_i^{(j)}) : i<n,\; 0\le j< K_i\}\\
&\hphantom{:=\{}\cup
\{(S_{n}^{(j)},A_{n}^{(j)},R_n^{(j)},(S')_n^{(j)}) : 0\le j\le k\}
\end{align*}
and define the filtrations
\begin{align*}
\mathcal F_{n}^{(k)}
&:= \sigma\big(\{Q\}_n^{(k)},\; \{(s,a,r,s')\}_n^{(k-1)}\big),\quad\mathcal{F}_n^{(k)+}:=\sigma\big(\mathcal{F}_n^{(k)},(S_n^{(k)},A_n^{(k)})\big),\quad\text{and}\\
\quad\mathcal{F}_n^{(k)++}&:=\sigma\big(\mathcal{F}_n^{(k)+},(R_n^{(k)},(S')_n^{(k)})\big).
\end{align*}
Note that $\mathcal{F}_n^{(k)}$ contains the history available before the current state-action pair is sampled and therefore it holds $\mathcal{F}_n^{(k)}\subseteq\mathcal{F}_n^{(k)+}\subseteq\mathcal{F}_n^{(k)++}\subseteq\mathcal{F}_n^{(k+1)}$. Moreover, $Q_n^{(k)}$ is $\mathcal{F}_n^{(k)}$-measurable, the sampled state-action pair at time $k$ and its corresponding number of visits and visitation indicators are $\mathcal{F}_n^{(k)+}$-measurable, and the reward and next-state sample used in the target calculation, as well as $Q_n^{(k+1)}$, are $\mathcal{F}_n^{(k)++}$-measurable. For any $Q:\mathcal{S}\times\mathcal{A}\to\mathbb R$, define the sample Bellman operator used at iteration $k$ as
\begin{equation*}
T^{(k)*}_\text{sample}Q\big(S_n^{(k)},A_n^{(k)}\big):=R_n^{(k)}+\gamma\max_{a'\in\mathcal{A}}Q\big((S')_n^{(k)},a'\big).
\end{equation*}
Accordingly, for any $(s,a)\in\mathcal{S}\times\mathcal{A}$, on the event $\big\{(S_n^{(k)},A_n^{(k)})=(s,a)\big\}$ it holds
\begin{equation*}
\mathbb E\!\left[
 T^{(k)*}_{\text{sample}} Q_n^{(0)}(s,a)
\;\middle|\;
\mathcal F_{n}^{(k)+}
\right]
=
(T^* Q_n^{(0)})(s,a),
\end{equation*}
and its conditional variance depends only on $(s,a)$ and $Q_n^{(0)}$. Furthermore, define the state-action visit indicators \(I_{n}^{(k),s,a} \coloneqq \mathds{1}_{\{(S_{n}^{(k)},A_{n}^{(k)}) = (s,a)\}}\) so that $T_n^{(k)}(s,a)=\sum_{j=0}^{k-1}I_n^{(j),s,a}$. In the globally soft
case,
\[
    \mathbb E\left[
        I_n^{(k),s,a}
        \,\middle|\,
        \mathcal F_n^{(k)}
    \right]
    =
    \mathbb P\left(
        (S_n^{(k)},A_n^{(k)})=(s,a)
        \,\middle|\,
        \mathcal F_n^{(k)}
    \right)
    =
    p_n^{(k)}(s,a)
    \geq\xi.
\]
For the Doeblin analysis, divide the trajectory into blocks of length
$M$ and define for the $l$-th block with $l\in\mathbb{N}_0$
\[
    \tau_n^{(l)}(s,a)
    :=
    \inf\left\{
        r\in\{0,\ldots,M-1\}:
        I_n^{(lM+r),s,a}=1
    \right\},
    \quad\text{and}\quad
    B_n^{(l),s,a}
    :=
    \mathds{1}_{\{\tau_n^{(l)}(s,a)<\infty\}}.
\]
Thus $\tau_n^{(l)}(s,a)$ denotes the first hitting time of $(s,a)$ in the $l$-th block and $B_n^{(l),s,a}$ indicates whether $(s,a)$ is visited at least
once in the $l$-th block. $\mathcal{F}_n^{(lM)}$ may already reveal information about $S_n^{(lM)}$, since it contains $(S')_n^{(lM-1)}$, but reaching any state from any given start state in the span of $M-1$ steps is guaranteed to have probability at least $(\varepsilon\rho)^{M-1}$. Thus,
\[
    \mathbb E\left[
        B_n^{(l),s,a}
        \,\middle|\,
        \mathcal F_n^{(lM)}
    \right]
    =\mathbb P\Big(\exists r\in\{0,\dots,M-1\}:I_n^{(lM+r),s,a}=1\Big|\mathcal{F}_n^{(lM)}\Big)
    \geq(\varepsilon\rho)^{M-1}.
\]
Moreover, for $l=\lfloor k/M\rfloor$,
\[
    \sum_{j=0}^{l-1}B_n^{(j),s,a}
    \leq
    T_n^{(lM)}(s,a)
    \leq
    T_n^{(k)}(s,a).
\]

\subsection{Inner Loop Convergence}
\label{app:proofs_inner}

We now analyze how well the inner SGD loop approximates a single Bellman update. The following proposition establishes an estimate on the distance between the iterates and one step of the Bellman optimality operator on a single state-action pair depending on when and how often it was drawn.

\begin{proposition}
\label{prop: Inner Loop, Explicit backwards iteration}
Under Assumption~\ref{ass:analysis}, define for all $(s,a)\in\mathcal{S}\times\mathcal{A}$ and $n\in\mathbb N_0$
$$C_n(s,a):=\mathbb V\big(T_\text{sample}^{*}Q_n^{(0)}(s,a)\big|\mathcal{F}_n^{(0)}\big)$$
and use the convention that empty products correspond to one and empty sums to zero. For any $(s,a)\in\mathcal{S}\times\mathcal{A},0\leq k\leq K_n$, and $n\in\mathbb N_0$ under globally soft state-action distributions
\begin{enumerate}
    \item with state-action independent stepsizes it holds
    \begin{align*}
        &\mathbb{E}\Big\lbrack\big( Q_n^{(k)}(s,a) - T^*Q_n^{(0)}(s,a)\big)^2|\mathcal{F}_{n}^{(0)}\Big\rbrack\\
        =\,&\mathbb{E}\Bigg\lbrack\prod_{j=0}^{k-1}\Big(1 - I_n^{(j),s,a}\alpha_n^{(j+1)}\Big)^2\Bigg|\mathcal{F}_n^{(0)}\Bigg\rbrack\big(Q_n^{(0)}(s,a)-T^*Q_n^{(0)}(s,a)\big)^2 \\
        &+\mathbb{E}\Bigg\lbrack\sum_{j=0}^{k-1}\big(\alpha_n^{(j+1)}\big)^2I_n^{(j),s,a}\prod_{i=j+1}^{k-1} \Big(1 - I_n^{(i),s,a}\alpha_n^{(i+1)}\Big)^2\Bigg|\mathcal{F}_n^{(0)}\Bigg\rbrack C_n(s,a)\text{ , and}
    \end{align*}
    \item with state-action dependent stepsizes it holds
    \begin{align*}
        &\mathbb{E}\Big\lbrack\big( Q_n^{(k)}(s,a) - T^*Q_n^{(0)}(s,a)\big)^2|\mathcal{F}_{n}^{(0)}\Big\rbrack\\
        =\,&\mathbb E\Bigg\lbrack\prod_{j=1}^{T_n^{(k)}(s,a)}\big(1-\alpha_n(j)\big)^2\Bigg|\mathcal{F}_n^{(0)}\Bigg\rbrack\big(Q_n^{(0)}(s,a)-T^*Q_n^{(0)}(s,a)\big)^2 \\
        &+ \mathbb{E}\Bigg\lbrack\sum_{j=1}^{T_n^{(k)}(s,a)}\big(\alpha_n(j)\big)^2\prod_{i=j+1}^{T_n^{(k)}(s,a)} \big(1-\alpha_n(i)\big)^2\Bigg|\mathcal{F}_n^{(0)}\Bigg\rbrack C_n(s,a).
    \end{align*}
\end{enumerate}
For $l=\lfloor\frac{k}{M}\rfloor$ and $0\leq q < M$ with $k=Ml+q$ under Doeblin ergodic state-action distributions
\begin{enumerate}
    \item with state-action independent stepsizes it holds
    \begin{align*}
        &\mathbb{E}\Big\lbrack\big( Q_n^{(k)}(s,a) - T^*Q_n^{(0)}(s,a)\big)^2|\mathcal{F}_{n}^{(0)}\Big\rbrack\\
        \leq\,&\Bigg(\prod_{j=0}^{l-1}\Big(1 - (\varepsilon\rho)^{M-1}\big(2\alpha_n^{((j+1)M)}-(\alpha_n^{((j+1)M)})^2\big)\Big)\Bigg)\big(Q_n^{(0)}(s,a)-T^*Q_n^{(0)}(s,a)\big)^2 \\
        &+\Bigg(\sum_{j=0}^{l-1}\sum_{t=jM}^{(j+1)M-1}\big(\alpha_n^{(t+1)}\big)^2\mathbb{E}\Big\lbrack I_n^{(t),s,a}\Big|\mathcal{F}_n^{(0)}\Big\rbrack\\
    &\hphantom{+\Bigg(\sum_{j=0}^{l-1}}\times\prod_{i=j+1}^{l-1}\Big(1-(\varepsilon\rho)^{M-1}\big(2\alpha_n^{((i+1)M)}-(\alpha_n^{((i+1)M)})^2\big)\Big)\Bigg)C_n(s,a)\\
        &+ \sum_{t=lM}^{k-1}\big(\alpha_n^{(t+1)}\big)^2\mathbb{E}\Big\lbrack I_n^{(t),s,a}\Big|\mathcal{F}_n^{(0)}\Big\rbrack C_n(s,a)\text{, and}
    \end{align*}
    \item for any non-decreasing $w_n:\mathbb{N}_0\to (0,\infty)$ satisfying $w_n(j)\big(1-\alpha_n(j)\big)^2\leq w_n(j-1)$ for all $j\in\mathbb{N}$ with state-action dependent stepsizes it holds
    \begin{align*}
        &\mathbb{E}\Big\lbrack\big( Q_n^{(k)}(s,a) - T^*Q_n^{(0)}(s,a)\big)^2|\mathcal{F}_{n}^{(0)}\Big\rbrack\\
        \leq\,&\mathbb{E}\Bigg\lbrack\frac{w_n(0)}{w_n\big(T_n^{(k)}(s,a)\big)}\Bigg|\mathcal{F}_n^{(0)}\Bigg\rbrack\big(Q_n^{(0)}(s,a)-T^*Q_n^{(0)}(s,a)\big)^2 \\
        &+ \mathbb{E}\Bigg\lbrack \sum_{j=1}^{T_n^{(k)}(s,a)}\big(\alpha_n(j)\big)^2\frac{w_n(j)}{w_n\big(T_n^{(k)}(s,a)\big)}\Bigg|\mathcal{F}_n^{(0)}\Bigg\rbrack C_n(s,a)+ R_{n,w}^{s,a}(k),
    \end{align*}
    where
    \begin{align*}
        R_{n,w}^{s,a}(k) =\,& \sum_{r=1}^{k}\bigg(\frac{1}{w_n(r-1)}-\frac{1}{w_n(r)} \bigg) \\
        &\times\mathbb{E}\Bigg\lbrack\mathds{1}_{\{T_n^{(k)}(s,a)<r\}}\\
        &\hphantom{\times\mathbb{E}\Bigg\lbrack}\times\sum_{u=1}^{r-1}\bigg(2w_n(u)\alpha_n(u)
        \big(1-\alpha_n(u)\big)\\
        &\hphantom{\times\mathbb{E}\Bigg\lbrack\times\sum_{u=1}^{r-1}\bigg(}\times\Big(Q_n^{(\nu_n^{(u),s,a})}(s,a)-T^*Q_n^{(0)}(s,a)\Big)\\
        &\hphantom{\times\mathbb{E}\Bigg\lbrack\times\sum_{u=1}^{r-1}\bigg(}\times\Big(T_\text{sample}^{(\nu_n^{(u),s,a})*}Q_n^{(0)}(s,a)-T^*Q_n^{(0)}(s,a)\Big)\\
        &\hphantom{\times\mathbb{E}\Bigg\lbrack\times\sum_{u=1}^{r-1}\bigg(}+ w_n(u)\big(\alpha_n(u)\big)^2\\
        &\hphantom{\times\mathbb{E}\Bigg\lbrack\times\sum_{u=1}^{r-1}\bigg(}\times
        \Big(\big(T_\text{sample}^{(\nu_n^{(u),s,a})*}Q_n^{(0)}(s,a)-T^*Q_n^{(0)}(s,a)\big)^2-C_n(s,a)\Big)
        \bigg)
        \Bigg|\mathcal{F}_n^{(0)}
        \Bigg\rbrack
    \end{align*}
    and $\nu_n^{(j),s,a}=\inf\Big\{i\in\mathbb N_0:T_n^{(i+1)}(s,a)=j\Big\}$ for all $j\in\mathbb N$.
\end{enumerate}
\end{proposition}

\begin{proof}
Fix \(n\in\mathbb N_0\) and \((s,a)\in\mathcal S\times\mathcal A\). First, for $k=0$, in all cases, due to $Q_n^{(0)}$ being $\mathcal{F}_n^{(0)}$-measurable 
\begin{align*}
    \mathbb{E}\Big\lbrack\big( Q_n^{(k)}(s,a) - T^*Q_n^{(0)}(s,a)\big)^2|\mathcal{F}_{n}^{(0)}\Big\rbrack = \big(Q_n^{(0)}(s,a) - T^*Q_n^{(0)}(s,a)\big)^2,
\end{align*}
proving the assertions using the convention on empty products and sums. Now, fix any $1\leq k\leq K_n$. Then, for any $0\leq j<k$ assuming state-action independent stepsizes, we can calculate
\begin{align*}
    &\mathbb{E}\Big\lbrack\big( Q_n^{(j+1)}(s,a) - T^*Q_n^{(0)}(s,a)\big)^2| \mathcal{F}_n^{(j)+}\Big\rbrack \\
    =\, &\mathbb{E}\Big\lbrack\big( Q_n^{(j)}(s,a) - T^*Q_n^{(0)}(s,a) + \alpha_n^{(j+1)}I_n^{(j),s,a}\big(T^{(j)*}_{\text{sample}}Q_n^{(0)}(s,a) - Q_n^{(j)}(s,a) \big) \big)^2|\mathcal{F}_n^{(j)+}\Big\rbrack \\
    =\, &\big( Q_n^{(j)}(s,a) - T^*Q_n^{(0)}(s,a)\big)^2 \\&+ 2\alpha_n^{(j+1)}I_n^{(j),s,a}\big( Q_n^{(j)}(s,a) - T^*Q_n^{(0)}(s,a)\big)\big( \mathbb{E}\lbrack T^{(j)*}_{\text{sample}}Q_n^{(0)}(s,a)|\mathcal{F}_n^{(j)+} \rbrack - Q_n^{(j)}(s,a) \big) \\
    & + \big(\alpha_n^{(j+1)}\big)^2 I_n^{(j),s,a} \mathbb{E}\Big\lbrack\big( T^{(j)*}_{\text{sample}}Q_n^{(0)}(s,a) - Q_n^{(j)}(s,a)\big)^2|\mathcal{F}_n^{(j)+}\Big\rbrack \\
    =\, &\big( Q_n^{(j)}(s,a) - T^*Q_n^{(0)}(s,a)\big)^2 \\
    &+ 2\alpha_n^{(j+1)}I_n^{(j),s,a}\big( Q_n^{(j)}(s,a) - T^*Q_n^{(0)}(s,a)\big)\big( T^*Q_n^{(0)}(s,a) - Q_n^{(j)}(s,a) \big) \\
    & + \big(\alpha_n^{(j+1)}\big)^2I_n^{(j),s,a} \Big( \mathbb{E}\Big\lbrack\big( T^{(j)*}_{\text{sample}}Q_n^{(0)}(s,a) - T^*Q_n^{(0)}(s,a)\big)^2|\mathcal{F}_n^{(j)+}\Big\rbrack \\
    & \hphantom{+ \big(\alpha_n^{(j+1)}\big)^2I_n^{(j),s,a} \Big(}+ \hspace{-2pt}2\big(\mathbb{E}\lbrack T^{(j)*}_{\text{sample}}Q_n^{(0)}(s,a)|\mathcal{F}_n^{(j)+} \rbrack \hspace{-1.5pt}- \hspace{-1.5pt}T^*Q_n^{(0)}(s,a)\big)\hspace{-0.8pt}\big( T^*Q_n^{(0)}(s,a)\hspace{-1.5pt} - \hspace{-1.5pt} Q_n^{(j)}(s,a)\big)\\
    &\hphantom{+ \big(\alpha_n^{(j+1)}\big)^2I_n^{(j),s,a} \Big(}+ \hspace{-2pt}  \big( T^*Q_n^{(0)}(s,a) - Q_n^{(j)}(s,a)\big)^2 \Big)\\
    =\,&\Big(1 - I_n^{(j),s,a}\big(2\alpha_n^{(j+1)}-(\alpha_n^{(j+1)})^2\big)\Big)\big( Q_n^{(j)}(s,a) - T^*Q_n^{(0)}(s,a)\big)^2 \\
    &+ \big(\alpha_n^{(j+1)}\big)^2I_n^{(j),s,a}\mathbb{V}\big(T^{(j)*}_{\text{sample}}Q_n^{(0)}(s,a)|\mathcal{F}_n^{(j)+}\big).
\end{align*}
Here we used that $Q_n^{(j)}$ and $Q_n^{(0)}$ are $\mathcal{F}_n^{(j)}$-measurable, $I_n^{(j),s,a}$ is $\mathcal{F}_n^{(j)+}$-measurable, $\alpha_n^{(j+1)}$ is deterministic, and, on the event $\{I_n^{(j),s,a}=1\}$ the expectation of $T^{(j)*}_{\text{sample}}Q_n^{(0)}(s,a)$ conditional on $\mathcal{F}_n^{(j)+}$ reduces to $T^*Q_n^{(0)}(s,a)$, whereas on the counterevent all corresponding terms vanish due to multiplication by $I_n^{(j),s,a}=0$. Assuming state-action dependent stepsizes and using that $T_n^{(j+1)}(s,a)$ is $\mathcal{F}_n^{(j)+}$-measurable analogously yields
\begin{align*}
    &\mathbb{E}\Big\lbrack\big( Q_n^{(j+1)}(s,a) - T^*Q_n^{(0)}(s,a)\big)^2| \mathcal{F}_n^{(j)+}\Big\rbrack \\
    =\,&\bigg(1 - I_n^{(j),s,a}\Big(2\alpha_n\big(T_n^{(j+1)}(s,a)\big)-\big(\alpha_n\big(T_n^{(j+1)}(s,a)\big)\big)^2\Big)\bigg)\big( Q_n^{(j)}(s,a) - T^*Q_n^{(0)}(s,a)\big)^2 \\
    &+\Big(\alpha_n\big(T_n^{(j+1)}(s,a)\big)\Big)^2I_n^{(j),s,a}\mathbb{V}\big(T^{(j)*}_{\text{sample}}Q_n^{(0)}(s,a)|\mathcal{F}_n^{(j)+}\big).
\end{align*}
First, assume globally soft state-action distributions. Then the reward and next-state sample entering $T^{(j)*}_\text{sample}Q_n^{(0)}$ are independent of the other drawn state-action pairs given $(S_n^{(j)},A_n^{(j)})$. Thus, after conditioning additionally on the state-action pairs up to iteration $k-1$, on $\{I_n^{(j),s,a}=1\}$ the conditional variance in both equalities equals $C_n(s,a)$, whereas on the counterevent the second term vanishes due to multiplication by $I_n^{(j),s,a}=0$. Moreover, the same one-step identities remain valid under this additional conditioning. Repeated application, followed by the tower property with respect to $\mathcal{F}_n^{(0)}$ yields the assertion in the case of state-action independent stepsizes. Additionally collecting the updates according to their local visit count yields the assertion in the case of state-action dependent stepsizes.

Now assume Doeblin ergodic state-action distributions and write $k=Ml+q$, where $l=\lfloor\frac{k}{M}\rfloor$ and $0\leq q < M$. First, consider state-action independent stepsizes and fix $0\leq j< l$. On the event $\{\tau_n^{(j)}(s,a)=\infty\}$, the coordinate $Q_n(s,a)$ remains unchanged throughout the block. On $\{\tau_n^{(j)}(s,a)=r\}$ with $0\leq r< M$, it remains unchanged before iteration $jM+r$, and this event is measurable before the reward and transition sample at iteration $jM+r$ are drawn. Hence, analogously to before,
\begin{align*}
    &\mathbb{E}\Big\lbrack\big( Q_n^{(jM+r+1)}(s,a) - T^*Q_n^{(0)}(s,a)\big)^2| \mathcal{F}_n^{(jM+r)+},\tau_n^{(j)}(s,a)=r\Big\rbrack \\
    =\,&\Big(1 - \big(2\alpha_n^{(jM+r+1)}-(\alpha_n^{(jM+r+1)})^2\big)\Big)\big( Q_n^{(jM)}(s,a) - T^*Q_n^{(0)}(s,a)\big)^2 \\
    &+ \big(\alpha_n^{(jM+r+1)}\big)^2C_n(s,a).
\end{align*}
For every subsequent iteration $jM+r<t<(j+1)M$, dropping the negative contributions depending on the stepsizes from the first term gives
\begin{align*}
    &\mathbb{E}\Big\lbrack\big( Q_n^{(t+1)}(s,a) - T^*Q_n^{(0)}(s,a)\big)^2| \mathcal{F}_n^{(t)+}\Big\rbrack \\
    \leq\,& \big( Q_n^{(t)}(s,a) - T^*Q_n^{(0)}(s,a)\big)^2 + \big(\alpha_n^{(t+1)}\big)^2I_n^{(t),s,a}C_n(s,a).
\end{align*}
Summing over all finite values of $\tau_n^{(j)}(s,a)$ and using tower property consequently yields
\begin{align*}
    &\mathbb{E}\Big\lbrack\big( Q_n^{((j+1)M)}(s,a) - T^*Q_n^{(0)}(s,a)\big)^2| \mathcal{F}_n^{(jM)}\Big\rbrack \\
    \leq\,&\bigg(1-\sum_{r=0}^{M-1}\mathbb P\big(\tau_n^{(j)}(s,a)=r\big|\mathcal{F}_n^{(jM)}\big)\Big(\big(2\alpha_n^{(jM+r+1)}-(\alpha_n^{(jM+r+1)})^2\big)\Big)\bigg)\\
    &\hphantom{\bigg(}\times\big( Q_n^{(jM)}(s,a) - T^*Q_n^{(0)}(s,a)\big)^2 \\
    &+\Bigg(\sum_{r=0}^{M-1}\mathbb{E}\bigg\lbrack\mathds{1}_{\big\{\tau_n^{(j)}(s,a)=r\}}\sum_{t=jM+r}^{(j+1)M-1}\big(\alpha_n^{(t+1)}\big)^2I_n^{(t),s,a}\bigg|\mathcal{F}_n^{(jM)}\bigg\rbrack \Bigg)C_n(s,a).
\end{align*}
Using monotonicity of the stepsizes and Doeblin ergodicity assumptions to derive
\begin{align*}
    \sum_{r=0}^{M-1}\mathbb{P}\Big(\tau_n^{(j)}(s,a)=r\Big|\mathcal{F}_n^{(jM)}\Big)=\mathbb{E}\Big\lbrack B_n^{(j),s,a}\Big|\mathcal{F}_n^{(jM)}\Big\rbrack\geq(\varepsilon\rho)^{M-1},
\end{align*}
where the latter inequality is obtained by averaging over $A_n^{(jM)}$, and conditional linearity of the integral and tower property consequently yield
\begin{align*}
    &\mathbb{E}\Big\lbrack\big(Q_n^{((j+1)M)}(s,a)-T^*Q_n^{(0)}(s,a)\big)^2\Big|\mathcal{F}_n^{(jM)}\Big\rbrack\\
    \leq\,&\Big(1-(\varepsilon\rho)^{M-1}\big(2\alpha_n^{((j+1)M)}-(\alpha_n^{((j+1)M)})^2\big)\Big)\big(Q_n^{(jM)}(s,a)-T^*Q_n^{(0)}(s,a)\big)^2\\
    &+\sum_{t=jM}^{(j+1)M-1}\big(\alpha_n^{(t+1)}\big)^2\mathbb{E}\Big\lbrack I_n^{(t),s,a}\Big|\mathcal{F}_n^{(jM)}\Big\rbrack C_n(s,a).
\end{align*}
Taking conditional expectation with respect to $\mathcal{F}_n^{(0)}$, using tower property, and iterating over $j=0,\ldots,l-1$ gives
\begin{align*}
    &\mathbb{E}\Big\lbrack\big(Q_n^{(lM)}(s,a)-T^*Q_n^{(0)}(s,a)\big)^2\Big|\mathcal{F}_n^{(0)}\Big\rbrack\\
    \leq\,&\Bigg(\prod_{j=0}^{l-1}\Big(1-(\varepsilon\rho)^{M-1}\big(2\alpha_n^{((j+1)M)}-(\alpha_n^{((j+1)M)})^2\big)\Big)\Bigg)\big(Q_n^{(0)}(s,a)-T^*Q_n^{(0)}(s,a)\big)^2\\
    &+\Bigg(\sum_{j=0}^{l-1}\sum_{t=jM}^{(j+1)M-1}\big(\alpha_n^{(t+1)}\big)^2\mathbb{E}\Big\lbrack I_n^{(t),s,a}\Big|\mathcal{F}_n^{(0)}\Big\rbrack\\
    &\hphantom{+\Bigg(\sum_{j=0}^{l-1}\sum_{t=jM}^{(j+1)M-1}}\times\prod_{i=j+1}^{l-1}\Big(1-(\varepsilon\rho)^{M-1}\big(2\alpha_n^{((i+1)M)}-(\alpha_n^{((i+1)M)})^2\big)\Big)\Bigg)C_n(s,a).
\end{align*}
Applying the preceding one-step inequality to the remaining $q$ iterations and using monotonicity of the stepsizes gives the assertion in the case of state-action independent stepsizes. Now consider state-action dependent stepsizes. Define for the following calculations for all $u\in\mathbb{N}$
\begin{align*}
    Z_0&:=Q_n^{(0)}(s,a)-T^*Q_n^{(0)}(s,a), &Z_u&:=Q_n^{(\nu_n^{(u),s,a}+1)}(s,a)-T^*Q_n^{(0)}(s,a)\\
    \eta_u&:=T_{\mathrm{sample}}^{(\nu_n^{(u),s,a})*}Q_n^{(0)}(s,a)-T^*Q_n^{(0)}(s,a),\\ \mathcal{H}_u&:=\mathcal{F}_n^{(\nu_n^{(u),s,a})+},\,\mathcal{G}_u:=\mathcal{F}_n^{(\nu_n^{(u),s,a})++},\qquad\text{and} &\mathcal{H}_0&=\mathcal{G}_0:=\mathcal{F}_n^{(0)}
\end{align*}
with the usual definition of sigma algebra of $\nu_n^{(u),s,a}$-past for discrete stopping times. Since the coordinate remains unchanged between two consecutive visits to $(s,a)$,
\begin{align*}
    Z_u=\big(1-\alpha_n(u)\big)Z_{u-1}+\alpha_n(u)\eta_u
\end{align*}
for all $u\in\mathbb N$. Squaring this, multiplication by $w_n(u)$, as well as adding and subtracting $w_n(u-1)Z_{u-1}^2$ and $w_n(u)\alpha_n(u)^2C_n(s,a)$ yields
\begin{align*}
    w_n(u)Z_u^2=\,&w_n(u-1)Z_{u-1}^2+w_n(u)\big(\alpha_n(u)\big)^2C_n(s,a)
    \\
    &-\Big(w_n(u-1)-w_n(u)\big(1-\alpha_n(u)\big)^2\Big)Z_{u-1}^2\\
    &+2w_n(u)\alpha_n(u)\big(1-\alpha_n(u)\big)Z_{u-1}\eta_u+w_n(u)\big(\alpha_n(u)\big)^2\big(\eta_u^2-C_n(s,a)\big).
\end{align*}
Thus, for every $m\in\mathbb{N}$,
\begin{align*}
    w_n(m)Z_m^2=\,&w_n(0)Z_0^2+C_n(s,a)\sum_{u=1}^{m}w_n(u)\big(\alpha_n(u)\big)^2\\
    &-\sum_{u=1}^{m}\Big(w_n(u-1)-w_n(u)\big(1-\alpha_n(u)\big)^2\Big)Z_{u-1}^2+U_m,
\end{align*}
where
\begin{align*}
    U_m:=\,&\sum_{u=1}^{m}\Bigg(2w_n(u)\alpha_n(u)\big(1-\alpha_n(u)\big)Z_{u-1}\eta_u+w_n(u)\big(\alpha_n(u)\big)^2\big(\eta_u^2-C_n(s,a)\big)\Bigg),\quad U_0=0.
\end{align*}
By assumption it holds $w_n(u)\big(1-\alpha_n(u)\big)^2\leq w_n(u-1)$, so the third term on the right hand side of the preceding equality is non-positive. Since $Q_n^{(k)}(s,a)$ is the value of the coordinate after $T_n^{(k)}(s,a)$ updates, dropping the non-positive term in the preceding equality gives
\begin{align*}
    \big(Q_n^{(k)}(s,a)-T^*Q_n^{(0)}(s,a)\big)^2\leq\,&\frac{w_n(0)}{w_n(T_n^{(k)}(s,a))}\big(Q_n^{(0)}(s,a)-T^*Q_n^{(0)}(s,a)\big)^2\\
    &+C_n(s,a)\sum_{u=1}^{T_n^{(k)}(s,a)}\frac{w_n(u)}{w_n(T_n^{(k)}(s,a))}\big(\alpha_n(u)\big)^2+\frac{U_{T_n^{(k)}(s,a)}}{w_n(T_n^{(k)}(s,a))}.
\end{align*}
Conditioning on $\mathcal{F}_n^{(0)}$ gives the assertion in the case of state-action dependent stepsizes, where it remains to identify the conditional expectation of the last term as the claimed remainder $R_{n,w}^{s,a}(k)$. Discrete summation by parts gives
\begin{align*}
    \frac{U_{T_n^{(k)}(s,a)}}{w_n\big(T_n^{(k)}(s,a)\big)}=\,&\sum_{r=1}^{T_n^{(k)}(s,a)}
    \frac{\big(U_r-U_{r-1}\big)}{w_n(r)}+
    \sum_{r=1}^{T_n^{(k)}(s,a)}\big(\frac{1}{w_n(r)}-\frac{1}{w_n(r-1)}\big)
    U_{r-1}.
\end{align*}
Since $Z_{j-1}$ is $\mathcal{H}_j$-measurable, $\eta_j$ is $\mathcal{G}_j$-measurable, and $\mathcal{H}_j\subseteq\mathcal{G}_j$ for all $j\in\mathbb{N}$,  we know that $U_r$ is $\mathcal{G}_r$-measurable for all $r\in\mathbb{N}_0$. The reward and next state drawn in $T^{(\nu_n^{(r),s,a})*}_\text{sample}$ are independent of the history given the state-action pair at time ${\nu_n^{(r),s,a}}$. Thus, conditional on $\mathcal{H}_r$, the expectation of $\eta_r$ is zero and its second moment is $C_n(s,a)$. Tower property with $\mathcal{G}_{r-1}\subseteq\mathcal{H}_r$ and $\mathcal{G}_{r-1}$-measurability of the remaining summands then reveal $(U_r)_{r\in\mathbb{N}_0}$ to be a $(\mathcal{G}_r)_{r\in\mathbb N_0}$-martingale with $U_0=0$. For every $r\in\mathbb{N}$ the event $\{T_n^{(k)}(s,a)\geq r\}$ is $\mathcal{H}_r$-measurable. Hence, by the martingale difference property and $U_r$ having expected value zero conditional on $\mathcal{F}_n^{(0)}$ we have by summation over values of $T_n^{(k)}(s,a)$ that
\begin{align*}
    \mathbb{E}\Bigg\lbrack
    \frac{U_{T_n^{(k)}(s,a)}}{w_n\big(T_n^{(k)}(s,a)\big)}\Bigg|\mathcal{F}_n^{(0)}\Bigg\rbrack=\,&\sum_{r=1}^{k}\left(\frac{1}{w_n(r-1)}-\frac{1}{w_n(r)}\right)\mathbb{E}\Big\lbrack\mathds{1}_{\{T_n^{(k)}(s,a)<r\}}U_{r-1}\Big|\mathcal{F}_n^{(0)}\Big\rbrack,
\end{align*}
where the right hand side is precisely the claimed remainder $R_{n,w}^{s,a}(k)$.
\end{proof}

We next convert the coordinatewise estimates into a bound on the conditional $L^2$-error to prove the general shape of the inequality of Theorem~\ref{prop:inner-conv} up to the calculations with specific stepsizes, which the following propositions will tackle.

\begin{proposition}
\label{prop: Inner Loop, convergence rates, constants as expected values}
    Suppose Assumption~\ref{ass:analysis} holds. For any $0\leq k\leq K_n$ and $n\in\mathbb{N}_0$ it holds
\begin{equation*}
e_n^{(k)}
\;\le\; C_{1,n}(k)E_n^2+C_{2,n}(k)
\end{equation*}
with
\begin{align*}
\begin{array}{|c|c|c|}
    \hline
     & \hspace{-1pt}\text{State-action independent stepsizes} & \text{State-action dependent stepsizes} \\
    \hline
    C_{1,n}(k)\hspace{-2.5pt} & \hspace{-1pt}\lvert\mathcal{S}\rvert\lvert\mathcal{A}\rvert c_{1,n}(k)(1\hspace{-1pt}+\hspace{-1pt}\gamma)^2\hspace{-1pt}+\hspace{-1pt}c_{2,n}(k)4\gamma^2 & \hspace{-1pt}\lvert\mathcal{S}\rvert\lvert\mathcal{A}\rvert\big(c_{1,n}(k)(1\hspace{-1pt}+\hspace{-1pt}\gamma)^2\hspace{-1pt}+\hspace{-1pt}c_{2,n}(k)4\gamma^2\hspace{-1pt}+\hspace{-1pt}r_{1,n}(k)\big) \\
    \hline
    C_{2,n}(k)\hspace{-2.5pt} & c_{2,n}(k)2(\sigma^2+2\gamma^2\|Q^*\|_\infty^2) & 2\lvert\mathcal{S}\rvert\lvert\mathcal{A}\rvert(\sigma^2+2\gamma^2\|Q^*\|_\infty^2) \big(c_{2,n}(k)+r_{2,n}(k)\big) \\
    \hline
\end{array}
\end{align*}
and with $l=\lfloor\frac{k}{M}\rfloor$ and $0\leq q<M$ with $k=Ml+q$ and any non-decreasing $w_n:\mathbb N_0\to(0,\infty)$ satisfying $w_n(j)\big(1-\alpha_n(j)\big)^2\leq w_n(j-1)$ for state-action dependent stepsizes
\begin{enumerate}
    \item under globally soft state-action distributions with state-action independent stepsizes 
    \begin{align*}
        c_{1,n}(k)=\,&\prod_{j=0}^{k-1}\Big(1 - \xi\big(2\alpha_n^{(j+1)}-(\alpha_n^{(j+1)})^2\big)\Big),\\
        c_{2,n}(k)=\,&\sum_{j=0}^{k-1}\big(\alpha_n^{(j+1)}\big)^2\prod_{i=j+1}^{k-1} \Big(1 - \xi\big(2\alpha_n^{(i+1)}-(\alpha_n^{(i+1)})^2\big)\Big),
    \end{align*}
    \item under globally soft state-action distributions with state-action dependent stepsizes 
    \begin{align*}
        c_{1,n}(k)&= \max_{(s,a)\in\mathcal{S}\times\mathcal{A}}\mathbb E\Bigg\lbrack\prod_{j=1}^{T_n^{(k)}(s,a)}\big(1-\alpha_n(j)\big)^2\Bigg|\mathcal{F}_n^{(0)}\Bigg\rbrack,\\
        c_{2,n}(k)&= \max_{(s,a)\in\mathcal{S}\times\mathcal{A}}\mathbb{E}\Bigg\lbrack\sum_{j=1}^{T_n^{(k)}(s,a)}\big(\alpha_n(j)\big)^2\prod_{i=j+1}^{T_n^{(k)}(s,a)} \big(1-\alpha_n(i)\big)^2\Bigg|\mathcal{F}_n^{(0)}\Bigg\rbrack,\\
        r_{1,n}(k)&=0=r_{2,n}(k),
    \end{align*}
    \item under Doeblin ergodic state-action distributions with state-action independent stepsizes 
    \begin{align*}
        c_{1,n}(k)=\,&\prod_{j=0}^{l-1}\Big(1 - (\varepsilon\rho)^{M-1}\big(2\alpha_n^{((j+1)M)}-(\alpha_n^{((j+1)M)})^2\big)\Big),\\
        c_{2,n}(k)=\,&\sum_{j=0}^{l-1}\sum_{t=jM}^{(j+1)M-1}\big(\alpha_n^{(t+1)}\big)^2\prod_{i= j+1}^{l-1} \Big(1 - (\varepsilon\rho)^{M-1}\big(2\alpha_n^{((i+1)M)}-(\alpha_n^{((i+1)M)})^2\big)\Big)\\
        &+ \sum_{j=lM}^{k-1}\big(\alpha_n^{(j+1)}\big)^2,\text{ and}
    \end{align*}
    \item under Doeblin ergodic state-action distributions with state-action dependent stepsizes 
    \begin{align*}
        c_{1,n}(k)&= \max_{(s,a)\in\mathcal{S}\times\mathcal{A}}\mathbb{E}\Bigg\lbrack\frac{w_n(0)}{w_n\big(T_n^{(k)}(s,a)\big)}\Bigg|\mathcal{F}_n^{(0)}\Bigg\rbrack,\\
        c_{2,n}(k)&= \max_{(s,a)\in\mathcal{S}\times\mathcal{A}}\mathbb{E}\Bigg\lbrack \sum_{j=1}^{T_n^{(k)}(s,a)}\big(\alpha_n(j)\big)^2\frac{w_n(j)}{w_n\big(T_n^{(k)}(s,a)\big)}\Bigg|\mathcal{F}_n^{(0)}\Bigg\rbrack,\\
        r_{1,n}(k)&= \sum_{r=1}^{m}W_n(r)\sum_{u=1}^{r-1}\Big(W_{1,n}(u)\big(\sqrt{P_{1,n}(u)}\hspace{-1.6pt}+\hspace{-1.6pt}P_{2,n}\big)\big(V_{1,n}(u)(1\hspace{-1.6pt}+\hspace{-1.6pt}\gamma)^2\hspace{-1.6pt}+\hspace{-1.6pt}\big(1\hspace{-1.6pt}+\hspace{-1.6pt}V_{2,n}(u)\big)4\gamma^2\big)\\
        &\hphantom{= \sum_{r=1}^{m}W_n(r)\sum_{u=1}^{r-1}\Big(}+W_{2,n}(u)\Big(P_{1,n}(u)+P_{2,n}\big)4\gamma^2\Big)\\
        &\hphantom{=}+\sum_{r=m+1}^k W_n(r)\bigg(\frac{1}{2r}\sum_{u=1}^{r-1}W_{1,n}(u)^2\big(V_{1,n}(u)(1+\gamma)^2+V_{2,n}(u)4\gamma^2\big)\\
        &\hphantom{=+\sum_{r=m+1}^k W_n(r)\bigg(}+\Big(\frac{r}{2}+\sum_{u=1}^{r-1}W_{2,n}(u)\Big)4\gamma^2\bigg),\\
        r_{2,n}(k)&=\sum_{r=1}^{m}W_n(r)\sum_{u=1}^{r-1}\Big(W_{1,n}(u)\big(\sqrt{P_{1,n}(u)}+P_{2,n}\big)\big(1+V_{2,n}(u)\big)\\
        &\hphantom{=\sum_{r=1}^{m}W_n(r)\sum_{u=1}^{r-1}\Big(}+W_{2,n}(u)\Big(P_{1,n}(u)+P_{2,n}\big)\Big)\\
        &\hphantom{=}+\sum_{r=m+1}^k W_n(r)\bigg(\frac{1}{2r}\sum_{u=1}^{r-1}W_{1,n}(u)^2V_{2,n}(u)+\frac{r}{2}+\sum_{u=1}^{r-1}W_{2,n}(u)\bigg).
    \end{align*}
    with
    \begin{align*}
        m&:=\bigg\lfloor\frac{(\varepsilon\rho)^{M-1}}{2}\Big\lfloor\frac{l}{2}\Big\rfloor\bigg\rfloor,\\
        W_n(u)&:= \bigg(\frac{1}{w_n(u-1)}-\frac{1}{w_n(u)}\bigg),\\
        W_{1,n}(u)&:=2w_n(u)\alpha_n(u)\big(1-\alpha_n(u)\big),\\
        W_{2,n}(u)&:=2w_n(u)\big(\alpha_n(u)\big)^2,\\
        P_{1,n}(u)&:=\max_{(s,a)\in\mathcal{S}\times\mathcal{A}}\mathbb P\bigg(\nu_n^{(u),s,a}\geq M\bigg\lfloor\frac{l}{2}\bigg\rfloor\bigg|\mathcal{F}_n^{(0)}\bigg),\\
        P_{2,n}&:= \max_{(s,a)\in\mathcal{S}\times\mathcal{A}}\Bigg\|\mathbb{P}\Bigg(\sum_{j=\lfloor\frac{l}{2}\rfloor}^{2\lfloor\frac{l}{2}\rfloor-1}B_{n}^{(j),s,a}<\frac{(\varepsilon\rho)^{M-1}}{2}\bigg\lfloor\frac{l}{2}\bigg\rfloor\Bigg|\mathcal{F}_n^{\big(M\lfloor\frac{l}{2}\rfloor\big)}\Bigg)\Bigg\|_\infty,\\
        V_{1,n}(u)&:= \prod_{j=1}^{u-1}
    \big(1-\alpha_n(j)\big)^2\text{, and}\\
        V_{2,n}(u)&:= \sum_{j=1}^{u-1}
    \big(\alpha_n(j)\big)^2
    \prod_{i=j+1}^{u-1}
    \big(1-\alpha_n(i)\big)^2.
    \end{align*}
\end{enumerate}
\end{proposition}

\begin{remark}
\label{rem:ratesdetvssa}
In the state-action independent stepsize cases, the coefficient \(c_{2,n}(k)\) is obtained after summing the coordinatewise variance contributions over the state-action space, rather than by first taking their maximum and subsequently multiplying by \(\lvert\mathcal S\rvert\lvert\mathcal A\rvert\). The key observation is that, at every inner iteration \(t\), exactly one state-action pair is sampled, and hence the sum over the indicators $I_n^{(t),s,a}$ is one pathwise. Consequently, the corresponding conditional visitation probabilities also sum to one. The resulting coefficient \(c_{2,n}(k)\) therefore absorbs the sum over the state-action space and avoids an additional factor of \(\lvert\mathcal S\rvert\lvert\mathcal A\rvert\) in the contributions of $c_{2,n}(k)$ both to \(C_{1,n}(k)\) and \(C_{2,n}(k)\). This argument is analogous to the method used in~\cite{icmlpaper} to improve the state-action-space dependence of the sample complexity relative to previous work, as detailed in their Section~2.

Although the displayed bounds for state-action dependent stepsizes initially appear weaker due to the additional factor \(\lvert\mathcal S\rvert\lvert\mathcal A\rvert\), the subsequent explicit estimates exhibit one fewer inverse power of the relevant visitation parameter. More precisely, up to the remaining problem parameters, the corresponding variance coefficient is of order $\frac{\lvert\mathcal S\rvert\lvert\mathcal A\rvert}{p}$ for state-action dependent stepsizes, compared with order \(p^{-2}\) for state-action independent stepsizes, where $p=\xi$ under globally soft sampling and $p=(\varepsilon\rho)^{M-1}$ under Doeblin ergodic sampling. Under globally soft sampling, \(\lvert\mathcal S\rvert\lvert\mathcal A\rvert\xi\leq1\), so the former dependence is no worse than the latter and becomes strictly preferable when \(\xi\) is small relative to the reciprocal of the state-action-space size. In the Doeblin case, the same comparison holds whenever $\lvert \mathcal{S}\rvert\lvert \mathcal{A}\rvert(\varepsilon\rho)^{M-1}\leq1$, whose qualitative implications are detailed in Remark~\ref{rem:beta-typically-worse}.

For globally soft sampling, one could alternatively retain the exact visitation probabilities in both the contraction and variance terms and telescope the latter against the decrements of the contraction products, which is detailed in Remark~\ref{rem:ohne-tilman-trick}. After summing over the state-action space, this would likewise yield an order of \(\lvert\mathcal S\rvert\lvert\mathcal A\rvert\xi^{-1}\). Under the present coupled Doeblin ergodicity assumptions, however, the conditional block-hitting probabilities depend on the preceding trajectory and cannot generally be propagated through the blockwise iteration as a factorized contraction product. The analogous telescoping argument is therefore unavailable without additional assumptions on the block-hitting variables. To keep the two state-action independent-stepsize analyses parallel, we consequently use the indicator-summation argument in both sampling regimes.
\end{remark}

\begin{proof}
    We start by bounding the factors depending on $Q_n^{(0)}$ appearing in the Proposition~\ref{prop: Inner Loop, Explicit backwards iteration}, $\big(Q_n^{(0)}(s,a)-T^*Q_n^{(0)}(s,a)\big)^2$ and $C_n(s,a)$, by factors depending only on $E_n$, $Q^*$, and constants. First, by triangle inequality and contraction property of the Bellman operator
    \begin{align*}
        (Q_n^{(0)}(s,a)-T^*Q_n^{(0)}(s,a))^2&\leq\|Q_n^{(0)}-Q^*+T^*Q^*-T^*Q_n^{(0)}\|_\infty^2\\
        &\leq(\|Q_n^{(0)}-Q^*\|_\infty+\gamma\|Q_n^{(0)}-Q^*\|_\infty)^2=(1+\gamma)^2E_n^2.
    \end{align*}
    By rules for variance and triangle inequality with $S'\sim p(\,\cdot\,;s,a),R\sim r(\,\cdot\,;s,a)$ and using the assumption on bounded reward variances we further calculate
    \begin{align*}
        C_n(s,a)&=\mathbb{V}(R + \gamma \max_{a'\in\mathcal{A}} Q_n^{(0)}(S',a')|\mathcal{F}_n^{(0)})\\
        &\leq 2\mathbb{V}(R)+2\gamma^2\mathbb{V}(\max_{a'\in\mathcal{A}} Q_n^{(0)}(S',a')|\mathcal{F}_n^{(0)})\\
        &\leq 2\sigma^2+2\gamma^2\|Q_n^{(0)}\|_\infty^2\leq2(\sigma^2+2\gamma^2\|Q^*\|_\infty^2)+4\gamma^2E_n^2.
    \end{align*}
    First, for state-action independent stepsizes and globally soft state-action distributions an application of Proposition~\ref{prop: Inner Loop, Explicit backwards iteration} reveals
    \begin{align*}
        &\mathbb{E}\Big\lbrack\big\| Q_n^{(k)} - T^*Q_n^{(0)}\big\|_2^2|\mathcal{F}_{n}^{(0)}\Big\rbrack\\
        \leq\,&\sum_{(s,a)\in\mathcal{S}\times\mathcal{A}}\prod_{j=0}^{k-1}\Big(1 - \mathbb{E}\big\lbrack I_n^{(j),s,a}\big|\mathcal{F}_n^{(0)}\big\rbrack\big(2\alpha_n^{(j+1)}-(\alpha_n^{(j+1)})^2\big)\Big)\big(Q_n^{(0)}(s,a)-T^*Q_n^{(0)}(s,a)\big)^2 \\
        &+\Bigg(\sum_{j=0}^{k-1}\big(\alpha_n^{(j+1)}\big)^2\sum_{(s,a)\in\mathcal{S}\times\mathcal{A}}\mathbb{E}\big\lbrack I_n^{(j),s,a}\big|\mathcal{F}_n^{(0)}\big\rbrack\\
        &\hphantom{+\sum_{j=0}^{k-1}}\times\prod_{i=j+1}^{k-1} \Big(1 - \mathbb{E}\big\lbrack I_n^{(i),s,a}\big|\mathcal{F}_n^{(0)}\big\rbrack\big(2\alpha_n^{(i+1)}-(\alpha_n^{(i+1)})^2\big)\Big)\Bigg)\max_{(s,a)\in\mathcal{S}\times\mathcal{A}}C_n(s,a),
    \end{align*}
    where we have used that the indicators $I_n^{(j),s,a}$ are conditionally independent across inner iterations given $\mathcal{F}_n^{(0)}$. Similarly, for state-action independent stepsizes and Doeblin ergodic state-action distributions by monotonicity of the stepsizes an application of Proposition~\ref{prop: Inner Loop, Explicit backwards iteration} reveals
    \begin{align*}
        &\mathbb{E}\Big\lbrack\big\| Q_n^{(k)} - T^*Q_n^{(0)}\big\|_2^2|\mathcal{F}_{n}^{(0)}\Big\rbrack\\
        \leq\,&\sum_{(s,a)\in\mathcal{S}\times\mathcal{A}}\Bigg(\prod_{j=0}^{l-1}\Big(1 - (\varepsilon\rho)^{M-1}\big(2\alpha_n^{((j+1)M)}-(\alpha_n^{((j+1)M)})^2\big)\Big)\Bigg)\big(Q_n^{(0)}(s,a)-T^*Q_n^{(0)}(s,a)\big)^2 \\
        &+\Bigg(\sum_{j=0}^{l-1}\sum_{t=jM}^{(j+1)M-1}\big(\alpha_n^{(t+1)}\big)^2\sum_{(s,a)\in\mathcal{S}\times\mathcal{A}}\mathbb{E}\Big\lbrack I_n^{(t),s,a}\Big|\mathcal{F}_n^{(0)}\Big\rbrack\\
    &\hphantom{+\Bigg(\sum_{j=0}^{l-1}}\times\prod_{i=j+1}^{l-1}\Big(1-(\varepsilon\rho)^{M-1}\big(2\alpha_n^{((i+1)M)}-(\alpha_n^{((i+1)M)})^2\big)\Big)\Bigg)\max_{(s,a)\in\mathcal{S}\times\mathcal{A}}C_n(s,a)\\
        &+ \sum_{t=lM}^{k-1}\big(\alpha_n^{(t+1)}\big)^2\sum_{(s,a)\in\mathcal{S}\times\mathcal{A}}\mathbb{E}\Big\lbrack I_n^{(t),s,a}\Big|\mathcal{F}_n^{(0)}\Big\rbrack \max_{(s,a)\in\mathcal{S}\times\mathcal{A}}C_n(s,a).
    \end{align*}
    In both cases, the sums of the indicators $I_n^{(t),s,a}$ over the state-action space equal $1$. After estimating $\mathbb{E}\lbrack I_n^{(j),s,a}|\mathcal{F}_n^{(0)}\rbrack\geq\xi$ in the case of globally soft state-action distributions, a simple application of the derived bounds on $\big(Q_n^{(0)}(s,a)-T^*Q_n^{(0)}(s,a)\big)^2$ and $C_n(s,a)$ followed by reducing the first sum to $\lvert\mathcal{S}\rvert\lvert\mathcal{A}\rvert$ yields the respective assertions.

    Applying Proposition~\ref{prop: Inner Loop, Explicit backwards iteration} followed by the derived bounds on $\big(Q_n^{(0)}(s,a)-T^*Q_n^{(0)}(s,a)\big)^2$ and $C_n(s,a)$ and reducing the sum over the state-action space to $\lvert\mathcal{S}\rvert\lvert\mathcal{A}\rvert$ after taking the maximum of the respective expectations yields the assertions in the case of state-action dependent stepsizes, except for the claimed uniform treatment of the remainder under Doeblin ergodic state-action distributions. Fix therefore $(s,a)\in\mathcal S\times\mathcal A$ and use the notation $Z_u,\eta_u,U_u,\mathcal H_u,$ and $\mathcal G_u$ introduced in the proof of Proposition~\ref{prop: Inner Loop, Explicit backwards iteration}. For every deterministic $u\in\mathbb N$, iteration of
\[
    \mathbb E\left[
        Z_u^2
        \,\middle|\,
        \mathcal H_u
    \right]
    =
    \big(1-\alpha_n(u)\big)^2Z_{u-1}^2
    +
    \big(\alpha_n(u)\big)^2C_n(s,a),
\]
derived analogously as in Proposition~\ref{prop: Inner Loop, Explicit backwards iteration}, gives
\begin{align*}
    \mathbb E\left[
        Z_u^2
        \,\middle|\,
        \mathcal F_n^{(0)}
    \right]
    =
    V_{1,n}(u+1)Z_0^2+
    V_{2,n}(u+1)C_n(s,a)
    .
\end{align*}
First, assume $1\leq r\leq \big\lfloor\frac{(\varepsilon\rho)^{M-1}}{2}\lfloor\frac{l}{2}\rfloor\big\rfloor$ and fix $1\leq u < r$. We calculate
\begin{align*}
    &\bigg|\mathbb{E}\Big\lbrack\mathds{1}_{\{T_n^{(k)}(s,a)<r\}}(U_{u}-U_{u-1})\Big|\mathcal{F}_n^{(0)}\Big\rbrack\bigg|\\\leq\,&\mathbb E\Bigg\lbrack\Bigg(\mathds{1}_{\{\nu_n^{(u),s,a}\geq M\lfloor\frac{l}{2}\rfloor\}} + \mathds{1}_{\{\nu_n^{(u),s,a}< M\lfloor\frac{l}{2}\rfloor\}}\mathds{1}_{\big\{\sum_{j=\lfloor\frac{l}{2}\rfloor}^{2\lfloor\frac{l}{2}\rfloor-1}B_{n}^{(j),s,a}<\frac{(\varepsilon\rho)^{M-1}}{2}\lfloor\frac{l}{2}\rfloor\big\}}\Bigg)|U_u-U_{u-1}|\Bigg|\mathcal{F}_n^{(0)}\Bigg\rbrack
\end{align*}
due to estimating $\mathds{1}_{\{T_n^{(k)}(s,a)<r\}}\mathds{1}_{\{\nu_n^{(u),s,a}\geq M\lfloor\frac{l}{2}\rfloor\}}\leq\mathds{1}_{\{\nu_n^{(u),s,a}\geq M\lfloor\frac{l}{2}\rfloor\}}$ and ascertaining
\begin{align*}
    &{\{T_n^{(k)}(s,a)<r\}}\cap{\Bigg\{\nu_n^{(u),s,a}< M\bigg\lfloor\frac{l}{2}\bigg\rfloor\Bigg\}}\\
    \subseteq\,&{\Bigg\{\sum_{j=\lfloor\frac{l}{2}\rfloor}^{2\lfloor\frac{l}{2}\rfloor-1}B_{n}^{(j),s,a}<\frac{(\varepsilon\rho)^{M-1}}{2}\bigg\lfloor\frac{l}{2}\bigg\rfloor\Bigg\}}\cap{\Bigg\{\nu_n^{(u),s,a}< M\bigg\lfloor\frac{l}{2}\bigg\rfloor\Bigg\}}
\end{align*}
because on both events at least $u$ visits have occurred before the midpoint and it holds due to our assumption that $r\leq \big\lfloor\frac{(\varepsilon\rho)^{M-1}}{2}\lfloor\frac{l}{2}\rfloor\big\rfloor$, so all the remaining hits in the next $\lfloor\frac{l}{2}\rfloor$ blocks can be at most $r-u<\frac{(\varepsilon\rho)^{M-1}}{2}\lfloor\frac{l}{2}\rfloor$. Using conditional Cauchy-Schwartz, $2\sqrt{xy}\leq x+y$, the $\mathcal{H}_u$-measurability of $\{\nu_n^{(u),s,a}\geq M\lfloor\frac{l}{2}\rfloor\}$ and $Z_{u-1}^2$, and tower property applied to $\mathcal{H}_u$ yields 
\begin{align*}
    \mathbb{E}\Big\lbrack\mathds{1}_{\{\nu_n^{(u),s,a}\geq M\lfloor\frac{l}{2}\rfloor\}}|U_{u}-U_{u-1}|\Big|\mathcal{F}_n^{(0)}\Big\rbrack\leq&W_{1,n}(u)\sqrt{P_{1,n}(u)}\Big(C_n(s,a)+\mathbb E\big\lbrack Z_{u-1}^2\big|\mathcal{F}_n^{(0)}\big\rbrack\Big)\\&+ W_{2,n}(u)P_{1,n}(u)C_n(s,a)
\end{align*}
and similarly, since the $u$-th visit occurs before the midpoint, $\mathds{1}_{\{\nu_n^{(u),s,a}< M\lfloor\frac{l}{2}\rfloor\}}(U_u-U_{u-1})$ is $\mathcal{F}_n^{\big(M\lfloor\frac{l}{2}\rfloor\big)}$-measurable, implying
\begin{align*}
&\mathbb E\Bigg\lbrack\mathds{1}_{\{\nu_n^{(u),s,a}< M\lfloor\frac{l}{2}\rfloor\}}\mathds{1}_{\big\{\sum_{j=\lfloor\frac{l}{2}\rfloor}^{2\lfloor\frac{l}{2}\rfloor-1}B_{n}^{(j),s,a}<\frac{(\varepsilon\rho)^{M-1}}{2}\lfloor\frac{l}{2}\rfloor\big\}}|U_u-U_{u-1}|\Bigg|\mathcal{F}_n^{(0)}\Bigg\rbrack\\
    \leq\,&P_{2,n}\Big(W_{1,n}(u)(C_n(s,a)+\mathbb E\big\lbrack Z_{u-1}^2\big|\mathcal{F}_n^{(0)}\big\rbrack\Big)+W_{2,n}(u)C_n(s,a)\Big).
\end{align*}
Combining this with the estimate on $\mathbb E\big\lbrack Z_{u-1}^2\big|\mathcal{F}_n^{(0)}\big\rbrack$ and the estimates at the start of the proof, taking a maximum over the state-action space, and summation up to $r=m$ yields the first part of $r_{1,n}(k)$ and $r_{2,n}(k)$ respectively. For any $r>m$ we directly calculate, using the same idea as before but first observing that the middle term in the sum of squares vanishes due to orthogonality of $\eta_u$ with respect to $\mathcal{H}_u$ and $\mathcal{H}_u$-measurability of $Z_{u-1}$ followed by directly invoking conditional Cauchy-Schwartz and using $2\sqrt{xy}\leq rx+\frac{y}{r}$, that
\begin{align*}
    &\bigg|\mathbb{E}\Big\lbrack\mathds{1}_{\{T_n^{(k)}(s,a)<r\}}U_{r-1}\Big|\mathcal{F}_n^{(0)}\Big\rbrack\bigg|\leq\mathbb E\big\lbrack|U_{r-1}|\big|\mathcal{F}_n^{(0)}\big\rbrack\\
    \leq\,&\frac{r}{2}C_n(s,a)+\frac{1}{2r}\sum_{u=1}^{r-1}\big(W_{1,n}(u)\big)^2\mathbb E\big\lbrack Z_{u-1}^2\big|\mathcal{F}_n^{(0)}\big\rbrack+C_n(s,a)\sum_{u=1}^{r-1}W_{2,n}(u).
\end{align*}
Again, combining this with the estimate on $\mathbb E\big\lbrack Z_{u-1}^2\big|\mathcal{F}_n^{(0)}\big\rbrack$ and the estimates at the start of the proof, and taking a maximum over the state-action space yields the second part of $r_{1,n}(k)$ and $r_{2,n}(k)$ respectively, finishing the proof.
\end{proof}

\begin{proposition}
\label{prop: Inner Loop, constants state-action independent stepsizes}
    Suppose Assumption~\ref{ass:analysis} holds and choose state-action independent stepsizes of the form
    $\alpha_n^{(k)} = \frac{1}{d + ck}$ with $d,c>0$ such that $d+c\geq 1$. Then, for the quantities $c_{1,n}(k)$ and $c_{2,n}(k)$ defined in Proposition~\ref{prop: Inner Loop, convergence rates, constants as expected values} for any $0\leq k\leq K_n$ and $n\in\mathbb
     N_0$ it holds
    \begin{enumerate}
        \item under globally soft state-action distributions
        \begin{align*}
            c_{1,n}(k)\,&\leq\Bigg(\frac{d+c}{d+c(k+1)}\Bigg)^{\frac{\xi}{c}},\\
            c_{2,n}(k)
            &\leq
            \left(
                \frac{d+2c}{d+c}
            \right)^{\frac{\xi}{c}}
            \begin{cases}
            \displaystyle
            \frac{1}{\xi-c}
            \left(
                \frac{1}{d+c(k+1)}
                -
                \frac{(d+c)^{\frac{\xi}{c}-1}}
                {(d+c(k+1))^{\frac{\xi}{c}}}
            \right),
            &0<c<\frac{\xi}{2},
            \\[2ex]
            \displaystyle
            \frac{k}{(d+c(k+1))^2},
            &c=\frac{\xi}{2},
            \\[2ex]
            \displaystyle
            \frac{1}{\xi-c}
            \frac{
                (d+ck)^{\frac{\xi}{c}-1}
                -
                d^{\frac{\xi}{c}-1}
            }{
                (d+c(k+1))^{\frac{\xi}{c}}
            },
            &\frac{\xi}{2}<c<\xi,
            \\[2ex]
            \displaystyle
            \frac{1}{c(d+c(k+1))}
            \log\left(
                \frac{d+ck}{d}
            \right),
            &c=\xi,
            \\[2ex]
            \displaystyle
            \frac{1}{c-\xi}
            \frac{
                d^{\frac{\xi}{c}-1}
                -
                (d+ck)^{\frac{\xi}{c}-1}
            }{
                (d+c(k+1))^{\frac{\xi}{c}}
            },
            &c>\xi,
            \end{cases}\text{, and}
        \end{align*}
        \item with $l=\lfloor\frac{k}{M}\rfloor$ and $0\leq q<M$ with $k=Ml+q$ and defining $\beta:=(\varepsilon\rho)^{M-1}$ under Doeblin ergodic state-action distributions
        \begin{align*}
            c_{1,n}(k)&\leq\left(
            \frac{d+cM}
            {d+cM(l+1)}
        \right)^{\frac{\beta}{cM}},\\
            c_{2,n}(k)&\leq
            \Bigg(
            \frac{d+cM}{d+c}
        \Bigg)^2\\
        &\hphantom{\leq}\times
        \Bigg[
        M
        \bigg(
            \frac{d+2cM}{d+cM}
        \bigg)^{\frac{\beta}{cM}}\\
        &\hphantom{\leq\times\Bigg[}\times\begin{cases}
            \displaystyle
            \frac{1}{\beta-cM}
            \left(
                \frac{1}{d+cM(l+1)}
                -
                \frac{(d+cM)^{\frac{\beta}{cM}-1}}
                {(d+cM(l+1))^{\frac{\beta}{cM}}}
            \right),
            &0<c<\frac{\beta}{2M},
            \\[2ex]
            \displaystyle
            \frac{l}{(d+cM(l+1))^2},
            &c=\frac{\beta}{2M},
            \\[2ex]
            \displaystyle
            \frac{1}{\beta-cM}
            \frac{
                (d+cMl)^{\frac{\beta}{cM}-1}
                -
                d^{\frac{\beta}{cM}-1}
            }{
                (d+cM(l+1))^{\frac{\beta}{cM}}
            },
            &\frac{\beta}{2M}<c<\frac{\beta}{M},
            \\[2ex]
            \displaystyle
            \frac{1}{cM(d+cM(l+1))}
            \log\left(
                \frac{d+cMl}{d}
            \right),
            &c=\frac{\beta}{M},
            \\[2ex]
            \displaystyle
            \frac{1}{cM-\beta}
            \frac{
                d^{\frac{\beta}{cM}-1}
                -
                (d+cMl)^{\frac{\beta}{cM}-1}
            }{
                (d+cM(l+1))^{\frac{\beta}{cM}}
            },
            &c>\frac{\beta}{M}.
            \end{cases}\\
        &\hphantom{\leq\times\Bigg[}
        +
        \frac{q}{(d+cM(l+1))^2}
        \Bigg].
        \end{align*}
    \end{enumerate}
\end{proposition}

\begin{remark}
\label{rem:innerloopratesdetstepsizes}
    The stepsize parameter $c$ appears in the exponents of the bounds on $c_{1,n}(k)$ and $c_{2,n}(k)$ as well as in the fractions. The former dependence thus heavily influences their rate. In the case of globally soft state-action distributions, choosing $c=a\xi$, we can see that
    \[
        c_{1,n}(k)=\mathcal{O}\Big(k^{-1/a}\Big),
        \qquad
        c_{2,n}(k)
        = \begin{cases}
            \mathcal{O}\Big(k^{-1}
        \Big),\quad &0<a<1\\
        \mathcal{O}\Big(\log(k)k^{-1}\Big),\quad&a=1\\
        \mathcal{O}\Big(k^{-\frac{1}{a}}
        \Big),\quad &a>1\\
        \end{cases}.
    \]
    Hence, decreasing $a$ always improves the rate of $c_{1,n}(k)$ and the rate of $c_{2,n}$ is optimal for $0<a<1$. We will later see that the rate of the outer loop is determined by the rate of $c_{2,n}(k)$ as long as the rate of $c_{1,n}(k)$ is not worse. Therefore, improving the rate of $c_{1,n}(k)$ beyond $k^{-1}$, which is attained for $0<a<1$, yields no improvement in sample complexity in the outer loop. The leading $a$-dependent factor in the bound of $c_{2,n}(k)$ is given by $\big(a(1-a)\big)^{-1}$, which is optimized for $a=1/2$. In this sense the optimal choice of stepsize is given through $c=\frac{\xi}{2}$ and yields
    \[
        c_{1,n}(k)=\mathcal{O}(k^{-2}),
        \qquad\text{and}\qquad
        c_{2,n}(k)
        =
        \mathcal O\left(
            \frac{1}{\xi^2k}
        \right).
    \]
    Analogously, under Doeblin ergodic sampling, the optimal choice of stepsize in this sense is given through $c=\frac{(\varepsilon\rho)^{M-1}}{2M}$ and yields
    \[
        c_{1,n}(k)=\mathcal O(k^{-2}),
        \qquad\text{and}\qquad
        c_{2,n}(k)
        =
        \mathcal O\left(
            \frac{M^2}
            {(\varepsilon\rho)^{2(M-1)}k}
        \right).
    \]
\end{remark}

\begin{proof}
    Assume first globally soft state-action distributions. We start with $c_{1,n}(k)$ from item 1 of Proposition~\ref{prop: Inner Loop, convergence rates, constants as expected values}, noting that $(1-x)\leq\exp(-x)$, $2\alpha_n^{(j+1)}-(\alpha_n^{(j+1)})^2\geq\alpha_n^{(j+1)}$ due to $\alpha_n^{(j+1)}\in (0,1\rbrack$, and that $x\mapsto(d+cx)^{-1}$ is positive, decreasing and continuous. Thus,
\begin{align*}
    c_{1,n}(k)&=\prod_{j=0}^{k-1}\bigg(1-\xi\Big(2\alpha_n^{(j+1)}-\big(\alpha_n^{(j+1)}\big)^2\Big)\bigg)\leq \exp\Big(-\xi\sum_{j=0}^{k-1}\frac{1}{d+c(j+1)}\Big)\\
    &\leq \exp\Big(-\xi\int_1^{k+1}\frac{1}{d+cx}\text{d}x\Big) =\Bigg(\frac{d+c}{d+c(k+1)}\Bigg)^{\frac{\xi}{c}}.
\end{align*}
For $c_{2,n}(k)$, the same observations give
\begin{align*}
    c_{2,n}(k)&=\sum_{j=0}^{k-1}\big(\alpha_n^{(j+1)}\big)^2\prod_{i=j+1}^{k-1}\bigg(1-\xi\Big(2\alpha_n^{(i+1)}-\big(\alpha_n^{(i+1)}\big)^2\Big)\bigg)\\&\leq\sum_{j=0}^{k-1}\frac{1}{(d+c(j+1))^2}\Bigg(\frac{d+c(j+2)}{d+c(k+1)}\Bigg)^{\frac{\xi}{c}}.
\end{align*}
Since
    \[
        \frac{d+c(j+2)}{d+c(j+1)}
        \leq
        \frac{d+2c}{d+c},
    \]
    for all $j\geq0$ we consequently obtain
    \begin{align*}
        c_{2,n}(k)
        \leq
        \left(
            \frac{d+2c}{d+c}
        \right)^{\frac{\xi}{c}}
        \frac{1}
        {(d+c(k+1))^{\frac{\xi}{c}}}
        \sum_{j=1}^{k}
        (d+cj)^{\frac{\xi}{c}-2}.
    \end{align*}
    If $0<c<\frac{\xi}{2}$, then $\frac{\xi}{c}-2>0$ and the summand
    is increasing. Hence
    \begin{align*}
        \sum_{j=1}^{k}
        (d+cj)^{\frac{\xi}{c}-2}
        &\leq
        \int_1^{k+1}
        (d+cx)^{\frac{\xi}{c}-2}\,\mathrm dx=
        \frac{
            (d+c(k+1))^{\frac{\xi}{c}-1}
            -
            (d+c)^{\frac{\xi}{c}-1}
        }{
            \xi-c
        }.
    \end{align*}
    If $c=\frac{\xi}{2}$, the summand equals one and the sum equals $k$.
    If $c>\frac{\xi}{2}$, the summand is decreasing and therefore
    \begin{align*}
        \sum_{j=1}^{k}
        (d+cj)^{\frac{\xi}{c}-2}
        \leq
        \int_0^k
        (d+cx)^{\frac{\xi}{c}-2}\,\mathrm dx=\begin{cases}
            \frac{
            (d+ck)^{\frac{\xi}{c}-1}
            -
            d^{\frac{\xi}{c}-1}
        }{
            \xi-c
        }\quad&,\frac{\xi}{2}<c<\xi\\
        \frac1c
        \log\left(
            \frac{d+ck}{d}
        \right)\quad &,c=\xi\\
        \frac{
            d^{\frac{\xi}{c}-1}
            -
            (d+ck)^{\frac{\xi}{c}-1}
        }{
            c-\xi
        }\quad&,c>\xi
        \end{cases}.
    \end{align*}
    Substituting these in proves the assertions under globally soft state-action distributions. Now assume Doeblin ergodic state-action distributions. By item 3 of Proposition~\ref{prop: Inner Loop, convergence rates, constants as expected values} and analogous calculations as before
    \begin{align*}
        c_{1,n}(k)
        &=
        \prod_{j=0}^{l-1}
        \left(
            1-(\varepsilon\rho)^{M-1}
            \left(
                2\alpha_n^{((j+1)M)}
                -
                \big(\alpha_n^{((j+1)M)}\big)^2
            \right)
        \right)\leq\Bigg(
            \frac{d+cM}
            {d+cM(l+1)}
        \Bigg)^{\frac{(\varepsilon\rho)^{M-1}}{cM}}.
    \end{align*}
    For $c_{2,n}(k)$, analogous calculations as before, using monotonicity of stepsizes and a block-wise lower bound leaving an empty sum of size $M$ and $q$ respectively, yield
    \begin{align*}
        c_{2,n}(k)
        ={}&
        \sum_{j=0}^{l-1}
        \sum_{t=jM}^{(j+1)M-1}
        \big(\alpha_n^{(t+1)}\big)^2
        \prod_{i=j+1}^{l-1}
        \left(
            1-(\varepsilon\rho)^{M-1}
            \left(
                2\alpha_n^{((i+1)M)}
                -
                \big(\alpha_n^{((i+1)M)}\big)^2
            \right)
        \right)\\&+
        \sum_{j=lM}^{k-1}
        \big(\alpha_n^{(j+1)}\big)^2\\
        \leq&M\sum_{j=0}^{l-1}
        \frac{1}{(d+c(jM+1))^2}
        \left(
            \frac{d+cM(j+2)}
            {d+cM(l+1)}
        \right)^{\frac{(\varepsilon\rho)^{M-1}}{cM}}+
        \frac{q}{(d+c(lM+1))^2}.
    \end{align*}
    Since
    \[
        \frac{1}{d+c(jM+1)}
        \leq
        \frac{d+cM}{d+c}
        \frac{1}{d+cM(j+1)}
    \]
    and
    \[
        \frac{d+cM(j+2)}
        {d+cM(j+1)}
        \leq
        \frac{d+2cM}{d+cM}.
    \]
    for all $j\geq0$ we consequently obtain
    \begin{align*}
        c_{2,n}(k)
        \leq{}&
        \Bigg(
            \frac{d+cM}{d+c}
        \Bigg)^2
        \Bigg[
        M
        \bigg(
            \frac{d+2cM}{d+cM}
        \bigg)^{\frac{(\varepsilon\rho)^{M-1}}{cM}}\hspace{-5pt}
        \frac{1}
        {(d+cM(l+1))^{\frac{(\varepsilon\rho)^{M-1}}{cM}}}\sum_{j=1}^{l}
        (d+cMj)^{\frac{(\varepsilon\rho)^{M-1}}{cM}-2}\\
        &\hphantom{\Bigg(
            \frac{d+cM}{d+c}
        \Bigg)^2
        \Bigg[}
        +
        \frac{q}{(d+cM(l+1))^2}
        \Bigg].
    \end{align*}
    An analogous case-study over the cases $0<c<\frac{(\varepsilon\rho)^{M-1}}{2M}$ (increasing sum-integral comparison), $c=\frac{(\varepsilon\rho)^{M-1}}{2M}$ (constant sum), and $c>\frac{(\varepsilon\rho)^{M-1}}{2M}$ (decreasing sum-integral comparison with its subcases) then yields the assertion.
\end{proof}

\begin{proposition}
\label{prop: Inner Loop, constants state-action dependent stepsizes}
    Suppose Assumption~\ref{ass:analysis} holds and choose state-action
    dependent stepsizes of the form $\alpha_n(j)=\frac{1}{d+cj}$ with $d,c>0$ such that $d+c\geq1$ and $c\leq1$. Then, for the quantities $c_{1,n}(k),c_{2,n}(k),r_{1,n}(k)$, and $r_{2,n}(k)$ defined in Proposition~\ref{prop: Inner Loop, convergence rates, constants as expected values}
    for any $0\leq k\leq K_n$ and $n\in\mathbb N_0$ it holds 
    \begin{enumerate}
        \item under globally soft state-action distributions
        \begin{align*}
        c_{1,n}(k)
        &\leq
        \frac{
            2d^2+\frac{8dc}{\mathrm e}+\frac{64c^2}{\mathrm e^2}
        }{
            \left(d+\frac{c\xi k}{2}\right)^2
        },\\
        c_{2,n}(k)
        &\leq
        \frac{
            \frac{5}{4c}+\frac{1}{d\mathrm e}
        }{
            d+\frac{c\xi k}{2}
        },\\
        r_{1,n}(k)&=0=r_{2,n}(k)\text{, and}
    \end{align*}
    \item under Doeblin ergodic state-action distributions, defining $\beta:=(\varepsilon\rho)^{M-1}$ it holds
    \begin{align*}
        c_{1,n}(k)
        &\leq
        \frac{
            \left(1+\frac{c}{2d}\right)^2
            \left(
                2d^2+\frac{8dc}{\mathrm e}
                +\frac{64c^2}{\mathrm e^2}
            \right)
        }{
            \left(
                d+\frac{c\beta}{2M}k
            \right)^2
        },\\
        c_{2,n}(k)
        &\leq
        \frac{
            \left(1+\frac{c}{2d}\right)
            \left(
                \frac{5}{4c}+\frac{1}{d\mathrm e}
            \right)
        }{
            d+\frac{c\beta}{2M}k
        },\\
        r_{1,n}(k)
        &\leq
        \frac{
            (1+\gamma)^2
        }{
            \left(
                d+\frac{c\beta}{2M}k
            \right)^2
        }\Bigg[
        \frac4c
        \Bigg(
            \left(d+\frac c2\right)^2
            +
            \frac{32c}{\mathrm e}
            \left(d+\frac c2\right)
            +
            \frac{1024c^2}{\mathrm e^2}
        \Bigg)+
        2d^2
        \left(
            2+\frac{5c}{2d}
        \right)^2
        \Bigg]\\
        &\hphantom{\leq}\times \left(1+\frac{c}{2d}\right)^2 +
        4\gamma^2r_{2,n}(k)
        \\
        r_{2,n}(k)&
        \leq
        \frac{1}
        {d+\frac{c\beta}{2M}k}(1+\frac{c}{2d})
        \Bigg[
        \frac{
            4\left(d+\frac1c\right)
        }{cd}
        \left(
            d+\frac c2+\frac{16c}{\mathrm e}
        \right)\\
        &\hphantom{\leq
        \frac{1}
        {d+\frac{c\beta}{2M}k}(1+\frac{c}{2d})
        \Bigg[}+
        \frac4d
        \left(
            \frac{8d+4c}{\mathrm e}
            +
            \frac{512c}{\mathrm e^2}
        \right)
        +
        \frac4{cd}
        \left(
            d+\frac c2+\frac{8c}{\mathrm e}
        \right)\\
        &\hphantom{\leq
        \frac{1}
        {d+\frac{c\beta}{2M}k}(1+\frac{c}{2d})
        \Bigg[}+
        \frac72
        \left(
            2+\frac{5c}{2d}
        \right)
        \left(
            \frac2c+\frac1d
        \right)
        \Bigg].
    \end{align*}
    \end{enumerate}
\end{proposition}

\begin{proof}
    For $k=0$, the bounds follow directly from the definitions.
Hence assume $k\ge1$. First, choose the weight function $w_n(j)=(d+cj)^2$ for $j\in\mathbb N_0$, which fulfills
    $$w_n(j)\big(1-\alpha_n(j)\big)^2=(d+cj)^2\bigg(\frac{d+cj-1}{d+cj}\bigg)^2\leq \big(d+c(j-1)\big)^2=w_n(j-1)$$
    for every $j\in\mathbb{N}$ because of the assumption $c\leq1$ and can thus be used to apply the results of Proposition~\ref{prop: Inner Loop, convergence rates, constants as expected values}. Furthermore,
    \begin{equation*}
        w_n(j)\big(\alpha_n(j)\big)^2=1.
    \end{equation*}
    Furthermore, for every
    $m\in\mathbb N_0$ it holds
    \begin{equation*}
        \prod_{j=1}^{m}
        \big(1-\alpha_n(j)\big)^2
        \leq
        \prod_{j=1}^m
        \bigg(\frac{d+cj-1}{d+cj}\bigg)^2
        \leq
        \prod_{j=1}^m
        \bigg(\frac{d+c(j-1)}{d+cj}\bigg)^2
        =
        \frac{d^2}{(d+cm)^2},
    \end{equation*}
    similarly, for every $1\leq j\leq m$,
    \[
        \big(\alpha_n(j)\big)^2
        \prod_{i=j+1}^{m}
        \big(1-\alpha_n(i)\big)^2
        \leq
        \frac{1}{(d+cj)^2}\frac{(d+c(j+1-1))^2}{(d+cm)^2}
        =
        \frac{1}{(d+cm)^2},
    \]
    and consequently
    \begin{equation*}
        \sum_{j=1}^{m}
        \big(\alpha_n(j)\big)^2
        \prod_{i=j+1}^{m}
        \big(1-\alpha_n(i)\big)^2
        \leq
        \frac{m}{(d+cm)^2}\leq\frac{1}{c(d+cm)}.
    \end{equation*}
    We first establish a conditional lower-tail estimate that we will use to bound visitation-dependent quantities below. Let $(\mathcal C_j)_{j=0}^{m}$ be a filtration and let $Y_j$ be $\mathcal C_j$-measurable, $\{0,1\}$-valued, random variables such that, for some $p\in(0,1]$,
    \[
        \mathbb E\left[
            Y_j
            \,\middle|\,
            \mathcal C_{j-1}
        \right]
        \geq p
        \qquad\text{a.s.}
    \]
    for every $1\leq j\leq m$. Then, for every $t>0$ due to $1-x\leq\exp(-x)$,
    \begin{align*}
        \mathbb E\left[
            e^{-tY_j}
            \,\middle|\,
            \mathcal C_{j-1}
        \right]
        &=
        1-(1-e^{-t})
        \mathbb E\left[
            Y_j
            \,\middle|\,
            \mathcal C_{j-1}
        \right]\leq
        1-p(1-e^{-t})\leq
        \exp\big(-p(1-e^{-t})\big).
    \end{align*}
    Conditional Markov inequality, repeated application of the tower property and choosing $t=\log(2)$ gives the Chernoff bound
    \begin{align*}
    \mathbb P\bigg(
            \sum_{j=1}^{m}Y_j
            <
            \frac{pm}{2}
            \,\bigg|\,
            \mathcal C_0
        \bigg)
        &\leq
        \frac{\mathbb E\Big[
            \exp\big(
                -t\sum_{j=1}^{m}Y_j
            \big)
            \,\Big|\,
            \mathcal C_0
        \Big]}{\exp\big(-\frac{pmt}{2}\big)}
        \leq
        \exp\bigg(
            -pm
            \Big(
                1-e^{-t}-\frac t2
            \Big)
        \bigg)\\
        &\leq\exp\left(
            -\frac{1-\log(2)}{2}pm
        \right)
        \leq
        \exp\left(
            -\frac{pm}{8}
        \right).
    \end{align*}
    Assume first globally soft state-action distributions. Since for every $m\in\mathbb N_0$ and $x\geq0$ it holds
    $$\frac{m}{(d+cm)^2}
        \leq
        \frac1{4dc},\quad xe^{-x/8}\leq\frac8{\mathrm e},
        \quad\text{and}\quad
        x^2e^{-x/8}\leq\frac{256}{\mathrm e^2},$$
    applying the Chernoff bound to the visitation indicators and using the inequalities proven at the start yields
    \begin{align*}
        c_{1,n}(k)&\leq\max_{(x,a)\in\mathcal{S}\times\mathcal{A}}\mathbb E\Bigg\lbrack\frac{d^2}{\big(d+cT_n^{(k)}(x,a)\big)^2}\Big(\mathds{1}_{\big\{T_n^{(k)}(x,a)
            <
            \frac{\xi k}{2}\big\}}+\mathds{1}_{\big\{T_n^{(k)}(x,a)
            \geq
            \frac{\xi k}{2}\big\}}\Big)\Bigg|\mathcal{F}_n^{(0)}\Bigg\rbrack\\
            &\leq \frac{d^2}
        {\left(d+\frac{c\xi k}{2}\right)^2}
        +
        \frac{\left(
            d^2+dc\xi k+\frac{c^2(\xi k)^2}{4}
        \right)}{\left(d+\frac{c\xi k}{2}\right)^2}\exp\left(
            -\frac{\xi k}{8}
        \right)\leq \frac{
            2d^2+\frac{8dc}{\mathrm e}
            +\frac{64c^2}{\mathrm e^2}
        }{
            \left(d+\frac{c\xi k}{2}\right)^2
        }
    \end{align*}
    and similarly
    \begin{align*}
        c_{2,n}(k)&\leq\max_{(x,a)\in\mathcal{S}\times\mathcal{A}}\mathbb E\bigg\lbrack\frac{T_n^{(k)}(x,a)}{c\big(d+cT_n^{(k)}(x,a)\big)}\bigg|\mathcal{F}_n^{(0)}\bigg\rbrack \leq \frac{1}
        {c\left(d+\frac{c\xi k}{2}\right)}
        +
        \frac{1}{4dc}\exp\left(
            -\frac{\xi k}{8}
        \right)\leq \frac{
            \frac{5}{4c}+\frac1{d\mathrm e}
        }{
            d+\frac{c\xi k}{2}
        }.
    \end{align*}
    Realizing that $r_{1,n}(k)=0=r_{2,n}(k)$ by Proposition~\ref{prop: Inner Loop, convergence rates, constants as expected values} then yields the full assertion. Now assume Doeblin ergodic state-action distributions, and define $ l=\left\lfloor\frac{k}{M}\right\rfloor$ and $
    \beta=(\varepsilon\rho)^{M-1}$. Applying the Chernoff bound above to $m_0$ consecutive blocks starting at $j_0$ gives
\[
    \mathbb P\left(
        \sum_{j=j_0}^{j_0+m_0-1}B_n^{(j),s,a}
        <
        \frac{\beta m_0}{2}
        \,\middle|\,
        \mathcal F_n^{(j_0M)}
    \right)
    \leq
    \exp\left(
        -\frac{\beta m_0}{8}
    \right).
\]
In particular, since every successful block contains at least one
visit,
\[
    \mathbb P\left(
        T_n^{(k)}(s,a)
        <
        \frac{\beta l}{2}
        \,\middle|\,
        \mathcal F_n^{(0)}
    \right)
    \leq
    \exp\left(
        -\frac{\beta l}{8}
    \right).
\]
Hence, repeating the globally soft calculations with $\xi k$ replaced
by $\beta l$, plugging the choice of $w_n$ defined at the start into the quantities defined in Proposition~\ref{prop: Inner Loop, convergence rates, constants as expected values}, we obtain
\begin{equation}
\label{eq:SAD-Doeblin-c1c2-l}
    c_{1,n}(k)
    \leq
    \frac{
        2d^2+\frac{8dc}{\mathrm e}+\frac{64c^2}{\mathrm e^2}
    }{
        \left(d+\frac{c\beta l}{2}\right)^2
    },
    \qquad
    c_{2,n}(k)
    \leq
    \frac{
        \frac{5}{4c}+\frac1{d\mathrm e}
    }{
        d+\frac{c\beta l}{2}
    }.
\end{equation}
It remains to bound the remainder terms. For the concrete choice of
weights and stepsizes, by the calculations at the start of the proof, the quantities defined in
Proposition~\ref{prop: Inner Loop, convergence rates, constants as expected values}
satisfy
\begin{align*}
    W_n(r)
    &=
    \frac1{(d+c(r-1))^2}
    -
    \frac1{(d+cr)^2},\\
    W_{1,n}(u)
    &=
    2(d+cu-1)
    \leq
    2(d+c(u-1)), \quad 
    &W_{2,n}(u)&=2,\\
    V_{1,n}(u)
    &\leq
    \frac{d^2}{(d+c(u-1))^2}, &V_{2,n}(u)
    &\leq
    \frac{u-1}{(d+c(u-1))^2}.
\end{align*}
For every $1\leq u<r\leq m$, on the event $\{\nu_n^{(u),s,a}\geq M\lfloor\frac{l}{2}\rfloor\}$, since the $u$-th visit occurs after the midpoint, the sum over the block hitting indicators until the midpoint is smaller than $r\leq m$. Thus, the Chernoff bound applied to the first
and second halves of the complete blocks reveals
\[
    P_{1,n}(u)
    \leq
    \exp\left(
        -\frac{\beta}{8}
        \left\lfloor\frac l2\right\rfloor
    \right),
    \quad\text{and}\quad
    P_{2,n}
    \leq
    \exp\left(
        -\frac{\beta}{8}
        \left\lfloor\frac l2\right\rfloor
    \right)
\]
and consequently,
\begin{equation*}
    \sqrt{P_{1,n}(u)}+P_{2,n}
    \leq
    2\exp\left(
        -\frac{\beta}{16}
        \left\lfloor\frac l2\right\rfloor
    \right),
    \quad\text{and}\quad
    P_{1,n}(u)+P_{2,n}
    \leq
    2\exp\left(
        -\frac{\beta}{8}
        \left\lfloor\frac l2\right\rfloor
    \right).
\end{equation*}
We first consider $r_{2,n}(k)$. Plugging in the calculations of the terms yields
\[
    W_{1,n}(u)\big(1+V_{2,n}(u)\big)
    \leq
    2d+2c(u-1)+\frac2c.
\]
and therefore
\begin{align*}
    r_{2,n}(k)
    \leq{}&
    4\left(d+\frac1c\right)
    \exp\left(
        -\frac{\beta}{16}
        \left\lfloor\frac l2\right\rfloor
    \right)
    \sum_{r=1}^{m}(r-1)W_n(r)
    \notag\\
    &+
    2c
    \exp\left(
        -\frac{\beta}{16}
        \left\lfloor\frac l2\right\rfloor
    \right)
    \sum_{r=1}^{m}(r-1)(r-2)W_n(r)
    \notag\\
    &+
    4
    \exp\left(
        -\frac{\beta}{8}
        \left\lfloor\frac l2\right\rfloor
    \right)
    \sum_{r=1}^{m}(r-1)W_n(r)
    +
    \frac72\sum_{r=m+1}^{k}rW_n(r),
\end{align*}
where for the last term we used
\[
    \frac1{2r}
    \sum_{u=1}^{r-1}W_{1,n}(u)^2V_{2,n}(u)
    +
    \frac r2+
    \sum_{u=1}^{r-1}W_{2,n}(u)
    \leq
    \frac72r.
\]
If $m=0$, the first two sums below vanish, so their stated
upper bounds hold directly. For $m\ge1$, discrete summation
by parts and monotonicity of $j\mapsto(d+cj)^{-2}$ give
\begin{align*}
    \sum_{r=1}^{m}(r-1)W_n(r)
    &=
    \sum_{r=1}^{m-1}\frac1{(d+cr)^2}
    -
    \frac{m-1}{(d+cm)^2}\leq
    \sum_{r=1}^{\infty}\frac1{(d+cr)^2}
    \leq
    \int_0^\infty\frac{\mathrm dx}{(d+cx)^2}
    =
    \frac1{cd},
\end{align*}
and similarly
\begin{align*}
    \sum_{r=1}^{m}(r-1)(r-2)W_n(r)
    &=
    2\sum_{r=1}^{m-1}
    \frac{r-1}{(d+cr)^2}
    -
    \frac{(m-1)(m-2)}{(d+cm)^2}\leq
    2m\sum_{r=1}^{\infty}
    \frac1{(d+cr)^2}
    \leq
    \frac{2m}{cd}.
\end{align*}
For the remaining sum, $m<k$, and 
\begin{align*}
    \sum_{r=m+1}^{k}rW_n(r)
    &=
    \frac{m+1}{(d+cm)^2}
    +
    \sum_{r=m+1}^{k-1}
    \frac1{(d+cr)^2}
    -
    \frac{k}{(d+ck)^2}\leq
    \frac{m+1}{(d+cm)^2}
    +
    \frac1{c(d+cm)}.
\end{align*}
It holds
\begin{align*}
    l\leq2\left\lfloor\frac l2\right\rfloor+1,
    \quad
    m\leq
    \frac{\beta}{2}
    \left\lfloor\frac l2\right\rfloor,\quad\text{and}\quad\frac{\beta l}{2}
    \leq
    2m+\frac52.
\end{align*}
Therefore, writing $k=Ml+q$ with $0\leq q<M$, calculating
$$d+\frac{c\beta l}{2}
    \leq
    \left(
        2+\frac{5c}{2d}
    \right)(d+cm),
    \quad\text{and}\quad
    \frac{m+1}{d+cm}
    \leq
    \frac1c+\frac1d,$$
and since $\beta\leq1$,
\[
    d+\frac{c\beta}{2M}k
    =
    d+\frac{c\beta l}{2}
    +
    \frac{c\beta q}{2M}
    \leq
    \left(
        1+\frac{c}{2d}
    \right)
    \left(
        d+\frac{c\beta l}{2}
    \right),
\]
which yields
\[
    \frac1{d+\frac{c\beta l}{2}}
    \leq
    \frac{
        1+\frac{c}{2d}
    }{
        d+\frac{c\beta}{2M}k
    },\quad\text{and}
    \quad
    \frac1{
        \left(d+\frac{c\beta l}{2}\right)^2
    }
    \leq
    \frac{
        \left(1+\frac{c}{2d}\right)^2
    }{
        \left(d+\frac{c\beta}{2M}k\right)^2
    },
\]
invoking
\begin{align*}
    \left(d+\frac{c\beta l}{2}\right)
    m
    \exp\left(
        -\frac{\beta}{16}
        \left\lfloor\frac l2\right\rfloor
    \right)
    &\leq
    \frac{8d+4c}{\mathrm e}
    +
    \frac{512c}{\mathrm e^2},\\
    \left(d+\frac{c\beta l}{2}\right)
    \exp\left(
        -\frac{\beta}{16}
        \left\lfloor\frac l2\right\rfloor
    \right)
    &\leq
    d+\frac{c}{2}+\frac{16c}{e}\text{, and}\\
    \left(d+\frac{c\beta l}{2}\right)
    \exp\left(
        -\frac{\beta}{8}
        \left\lfloor\frac l2\right\rfloor
    \right)
    &\leq
    d+\frac{c}{2}+\frac{8c}{e},
\end{align*}
yields the bound on $r_{2,n}(k)$ from the assertion through plugging in. 
For $r_{1,n}(k)$, observe directly from its definition that all terms
except those containing $V_{1,n}(u)(1+\gamma)^2$ are exactly
$4\gamma^2$ times the corresponding terms in $r_{2,n}(k)$. Hence
\begin{align*}
    r_{1,n}(k)
    ={}&
    (1+\gamma)^2
    \Bigg[
    \sum_{r=1}^{m}W_n(r)
    \sum_{u=1}^{r-1}
    W_{1,n}(u)
    \big(
        \sqrt{P_{1,n}(u)}+P_{2,n}
    \big)V_{1,n}(u)
    \notag\\
    &\qquad+
    \sum_{r=m+1}^{k}
    W_n(r)\frac1{2r}
    \sum_{u=1}^{r-1}
    W_{1,n}(u)^2V_{1,n}(u)
    \Bigg]
    +
    4\gamma^2r_{2,n}(k).
\end{align*}
It directly holds
\[
    W_{1,n}(u)V_{1,n}(u)\leq2d,
    \quad\text{and}\quad
    W_{1,n}(u)^2V_{1,n}(u)\leq4d^2.
\]
Therefore, by the calculated Chernoff bound on $\sqrt{P_{1,n}(u)}+P_{2,n}$,
the summation by parts inequality, and telescoping, it holds
\[
    \sum_{r=1}^{m}W_n(r)
    \sum_{u=1}^{r-1}
    W_{1,n}(u)
    \big(
        \sqrt{P_{1,n}(u)}+P_{2,n}
    \big)V_{1,n}(u)
    \leq
    \frac4c
    \exp\left(
        -\frac{\beta}{16}
        \left\lfloor\frac l2\right\rfloor
    \right)
\]
and
\[
    \sum_{r=m+1}^{k}
    W_n(r)\frac1{2r}
    \sum_{u=1}^{r-1}
    W_{1,n}(u)^2V_{1,n}(u)
    \leq
    \frac{2d^2}{(d+cm)^2}.
\]
Using the same inequalities as on the terms of $r_{1,n}(k)$, invoking
$$\left(d+\frac{c\beta l}{2}\right)^2
    \exp\left(
        -\frac{\beta}{16}
        \left\lfloor\frac l2\right\rfloor
    \right)
    \leq
    \bigg(d+\frac{c}{2}\bigg)^2+\frac{32c}{e}\bigg(d+\frac{c}{2}\bigg)+\frac{1024c^2}{e^2},$$
and plugging in then yields the bound on $r_{1,n}(k)$ from the assertion.
\end{proof}

Now we have everything we need in order to prove the main inner loop bounds.

\begin{proof}(Theorem~\ref{prop:inner-conv})
    Combining the bounds of Proposition~\ref{prop: Inner Loop, convergence rates, constants as expected values} with the calculations on the values of $c_{1,n}(k),c_{2,n}(k),r_{1,n}(k)$ and $r_{2,n}(k)$ made in Proposition~\ref{prop: Inner Loop, constants state-action independent stepsizes} for state-action independent stepsizes of the form $\alpha_n^{(k)} = \frac{1}{d + ck}$ and in Proposition~\ref{prop: Inner Loop, constants state-action dependent stepsizes} for state-action dependent stepsizes of the form $\alpha_n(t)=\frac{1}{d+ct}$ with $d,c>0$ such that $d+c\geq 1$ and in the case of state-action dependent stepsizes $c\leq1$, and realizing that their upper bounds do not depend on $n$ immediately yields the assertion.
\end{proof}

\subsection{Supplementary remarks}
\label{app:suppl_rem}

The assumptions used in the analysis of the inner loop above can be relaxed in several directions without changing the structure of the analysis. 

\begin{remark}
\label{rem:relax-assumptions}
    Assumptions on the deterministic choice of stepsizes may be relaxed in two straightforward ways. Monotonicity
    of state-action independent stepsizes is mainly used in the Doeblin argument
    to replace the contraction and variance contributions within a
    block by their values at the block start or endpoint. For general stepsizes with
    $\alpha_n^{(k)}\in(0,1]$, the same arguments remain valid
    after replacing these quantities blockwise by
    \[
        \min_{jM<t\leq(j+1)M}
        \left(
            2\alpha_n^{(t)}
            -
            (\alpha_n^{(t)})^2
        \right)
        \qquad\text{and}\qquad
        \max_{jM<t\leq(j+1)M}
        (\alpha_n^{(t)})^2,
    \]
    respectively. Likewise, in the state-action dependent case, the fixed visit-count schedule $\alpha_n(\,\cdot\,)$ may be replaced by iteration dependent schedules $\alpha_n^{(k)}(\,\cdot\,)$. 
    
    Random stepsizes can be incorporated in two qualitatively different ways that can also be combined. If the stepsizes are generated by auxiliary randomness which is independent of the entire sampling and Bellman-target dynamics, one may condition throughout on the sigma algebra generated by this auxiliary randomness. Conditional on it, the stepsizes are fixed and all arguments above apply unchanged. Averaging then merely introduces an additional expectation around the product and sums involving the stepsizes, as long as analogous assumptions on monotonicity or boundedness as in the main text or mentioned before are made. No independence between the random stepsizes at different iterations is required for this argument, although such independence of course simplifies these expectations further. More generally, the stepsizes may be allowed to depend on the observed history and be $\mathcal{F}_n^{(k)+}$-measurable. This would include weighting otherwise deterministic stepsizes by averaging over previous momentum terms. The one-step identities remain valid in this case. However, due to the stepsizes not necessarily being conditionally independent of earlier errors, future contractions cannot in general be pulled through earlier conditional expectations. This necessitates essentially an analogous approach as in the Doeblin ergodic case even in the case of globally soft state-action distributions, whereby we need a deterministic or history-independent lower bound
    $$\mathbb E\Big\lbrack I_n^{(k),s,a}\big(2\alpha_n^{(k+1)}-(\alpha_n^{(k+1)})^2\big)\Big|\mathcal{F}_n^{(k)}\Big\rbrack\geq l_n^{(k)}$$
    that can be block-wise in the case of Doeblin ergodic state-action distributions and that we need to apply before applying the tower property iteratively.
    
    Third, all parameters may depend on the outer
    iteration $n$, including for instance the parameters $s$ and $c$ of the stepsizes and the parameters $\xi$ and $\varepsilon$ of the sampling dynamics. The resulting estimates then simply retain this
    $n$-dependence, while uniform outer-loop rates require
    corresponding uniform bounds on these parameters. 
    
    Finally, for
    the globally soft estimates it is not necessary that the sampling
    probabilities are fixed in advance. To iterate the one-step inequalities by applying tower property it is enough that for every iteration $j$ and state-action pair $(s,a)$ it holds
    \[
        \mathbb P\left(
            (S_n^{(j)},A_n^{(j)})=(s,a)
            \,\middle|\,
            \mathcal F_n^{(j)}
        \right)
        \geq\xi\quad \text{a.s.}
    \]
    \end{remark}

    Furthermore, we can consider assumptions that are slightly tighter than Doeblin-ergodic state-action distributions but more general than globally soft state-action distributions while allowing us to retain largely an analogous analysis as in the globally soft case for deterministic stepsizes. Following Remark~\ref{rem:ohne-tilman-trick} this would then enable us to also derive the rate $\frac{\lvert\mathcal{S}\rvert\lvert\mathcal{A}\rvert}{p}$ instead of $\frac{1}{p^2}$, where $p$ is the effective visit lower bound in these cases. The key is to assume enough such that the iterative application of the tower property works while retaining the same quantities in the contraction and variance term of the one-step reduction.

    \begin{remark}
\label{rem:stronger-assumptions}
    Under assumptions stronger than the Doeblin ergodicity condition
    used above, but (much) weaker than globally soft state-action distributions, the state-action independent-stepsize analysis can in
    several cases be reduced to, or improved in the same way as, the
    globally soft analysis. The most direct example is a one-step
    minorization of the state-action chain: if, for some $\xi>0$,
    \[
        \mathbb P\left(
            (S_n^{(j+1)},A_n^{(j+1)})=(s,a)
            \,\middle|\,
            \mathcal F_n^{(j)++}
        \right)
        \geq\xi
    \]
    almost surely for every $j$ and $(s,a)$, then every iteration
    itself provides the uniform visitation lower bound and the block
    construction is unnecessary. The deterministic-stepsize proof can
    then be carried out as in the globally soft case, with the same
    $\xi$-dependent contraction estimates. Similarly, if we assume that the next visited state is not the state that was used in the calculations of the target, but independent of it, we can retain the block-hitting probabilities.

    A further simplification is obtained if successive $M$-step blocks
    are independent, or regenerative with a common conditional block
    law. The coordinatewise block-hitting
    probabilities can then be retained throughout the backwards
    iteration rather than replaced immediately by their common lower
    bound.

    Independence of the blocks is not necessary if the Doeblin
    assumption is complemented by a corresponding uniform
    majorization. More precisely, it is enough that, for some constant
    $u<\infty$ (sufficiently smaller than $(\varepsilon\rho)^{-(M-1)}$ to yield a rate improvement),
    \[
        (\varepsilon\rho)^{M-1}
        \leq
        \mathbb P\left(
            B_n^{(j),s,a}=1
            \,\middle|\,
            \mathcal F_n^{(jM)}
        \right)
        \leq
        u(\varepsilon\rho)^{M-1}
        \qquad\text{a.s.}
    \]
    for every $j$ and $(s,a)$. Indeed, the blockwise contraction coefficient can then be bounded below by
    a quantity proportional to the same quantity, $(\varepsilon\rho)^{M-1}$, as in the
    variance contribution.

    These stronger assumptions are deliberately not imposed here.
    A one-step minorization of the complete state-action chain excludes
    many MDPs with deterministic or sparse transition dynamics and does not allow for regular MDP dynamics.
    Independent or identically distributed blocks naturally require
    restarting or regenerating the process at block boundaries rather
    than following a single uninterrupted MDP trajectory. Finally, a
    two-sided block condition requires not only that every state-action
    pair can be reached uniformly often, but also that no such pair can
    be reached with probability substantially larger than the common
    lower scale. This is considerably stronger than the
    one-sided Doeblin condition used in the analysis above and specifically excludes deterministic MDPs. The present
    assumptions therefore retain the substantially broader class of
    Markovian sampling dynamics given by Doeblin ergodic state-action distributions.
\end{remark}

After having explained sufficient conditions to be able to retain the same quantities in the contraction and in the variance contribution, we now explain how to derive the rate $\frac{\lvert\mathcal{S}\rvert\lvert\mathcal{A}\rvert}{p}$, where $p$ is the effective visit lower bound.

\begin{remark}
\label{rem:ohne-tilman-trick}
Under globally soft sampling with deterministic stepsizes, the
factor
$\lvert\mathcal S\rvert\lvert\mathcal A\rvert/\xi$
can alternatively be obtained by retaining the exact coordinatewise
visitation probabilities instead of replacing them immediately by
their common lower bound. To see this, write
\begin{align*}
    p_j(s,a)
    &:=
    \mathbb P\left(
        (S_n^{(j)},A_n^{(j)})=(s,a)
        \,\middle|\,
        \mathcal F_n^{(0)}
    \right)\quad
    &d_j
    &:=
    2\alpha_n^{(j+1)}
    -
    \big(\alpha_n^{(j+1)}\big)^2,\\
    P_j(s,a)
    &:=
    \prod_{i=j}^{k-1}
    \big(
        1-p_i(s,a)d_i
    \big)
    &a_j&:=\frac{\big(\alpha_n^{(j+1)}\big)^2}{d_j}
\end{align*}
and $P_k(s,a):=1$. Then,
\[
    p_j(s,a)d_jP_{j+1}(s,a)
    =
    P_{j+1}(s,a)-P_j(s,a),
\]
and for a fixed $(s,a)$ the variance contribution arising from
Proposition~\ref{prop: Inner Loop, Explicit backwards iteration} is
\begin{align*}
    &\sum_{j=0}^{k-1}
    \big(\alpha_n^{(j+1)}\big)^2
    p_j(s,a)
    \prod_{i=j+1}^{k-1}
    \big(
        1-p_i(s,a)d_i
    \big)\\=\,&\sum_{j=0}^{k-1}
    a_j
    \big(
        P_{j+1}(s,a)-P_j(s,a)
    \big)\leq
    a_{k-1}
    +
    \sum_{j=1}^{k-1}
    \big(
        a_{j-1}-a_j
    \big)
    P_j(s,a)\\
    \leq\,
    &\frac{
        \alpha_n^{(k)}
    }{
        2-\alpha_n^{(k)}
    }
    +
    \sum_{j=1}^{k-1}
    \left(
        \frac{
            \alpha_n^{(j)}
        }{
            2-\alpha_n^{(j)}
        }
        -
        \frac{
            \alpha_n^{(j+1)}
        }{
            2-\alpha_n^{(j+1)}
        }
    \right)
    \exp\left(
        -\xi
        \sum_{i=j}^{k-1}
        \alpha_n^{(i+1)}
    \right).
\end{align*}
due to discrete summation by parts, non-increasing stepsizes, and the calculations from Proposition~\ref{prop: Inner Loop, constants state-action independent stepsizes}. Specializing to $\alpha_n^{(j)}=(d+cj)^{-1}$ and assuming $c=\frac{\xi}{2}$ yields, by the same calculations as in Proposition~\ref{prop: Inner Loop, constants state-action independent stepsizes},
$$\sum_{j=0}^{k-1}
    \big(\alpha_n^{(j+1)}\big)^2
    p_j(s,a)
    \prod_{i=j+1}^{k-1}
    \big(
        1-p_i(s,a)d_i
    \big)\leq\frac1{
        d+\frac{\xi k}{2}
    }
    +
    \frac{
        \xi(k-1)
    }{
        \left(
            d+\frac{\xi(k+1)}2
        \right)^2
    }
    \frac{
        d+\xi
    }{
        d+\frac{\xi}{2}
    }
    =
    \mathcal O\left(
        \frac1{\xi k}
    \right).$$
\end{remark}

Finally, the following Remark quantifies, in which cases it would be advantageous to trade the factor $(\varepsilon\rho)^{-2(M-1)}$ with the factor $\lvert\mathcal{S}\rvert\lvert\mathcal{A}\rvert(\varepsilon\rho)^{-(M-1)}$. Specifically, we show that in all MDPs, once the state-action space is large enough, the latter factor can only be worse by a constant and is often strictly better.

\begin{remark}
\label{rem:beta-typically-worse}
    The factor $(\varepsilon\rho)^{-2(M-1)}$ is not better than the factor $\lvert\mathcal{S}\rvert\lvert\mathcal{A}\rvert(\varepsilon\rho)^{-(M-1)}$ whenever it holds $\lvert\mathcal{S}\rvert\lvert\mathcal{A}\rvert(\varepsilon\rho)^{(M-1)}\leq 1$. The second factor is strictly better if the inequality holds strictly. Therefore, in the following we will focus on describing cases, in which the latter inequality holds.
    
    Consider the number of state-action pairs reachable from $(s,a)$ in at most $r$ steps with positive probability, $B_r(s,a)$, and define $d$ as the maximum number of successor states reachable from any other state-action pair in one step with positive probability. Then, it holds $\lvert B_r(s,a)\lvert\leq\sum_{n=0}^r(\lvert\mathcal{A}\rvert d)^n$ and furthermore, since necessarily $\varepsilon\leq\lvert\mathcal{A}\rvert^{-1}$ and $\rho\leq d^{-1}$, it holds $\lvert\mathcal{A}\rvert d\leq (\varepsilon\rho)^{-1}$. Therefore, the maximum uniform growth rate of $\lvert B_r(s,a)\rvert$ can not exceed an exponential growth rate with base $\lvert\mathcal{A}\rvert d\leq(\varepsilon\rho)^{-1}$. In the following we will compare MDPs with a fixed parameter $d$ based on their uniform growth rate of $\lvert B_r(s,a)\rvert$.

    First, in the degenerate case of $\lvert\mathcal{A}\rvert=1$ and $d=1$, meaning a deterministic MDP with only one action, it holds $\lvert\mathcal{S}\rvert\lvert\mathcal{A}\rvert(\varepsilon\rho)^{M-1}=\lvert\mathcal{S}\rvert$, meaning a worse dependency linear in the size of the state-space. In the following, we assume that either $d>1$ or for an increasing sequence of state-action space size we have $\lvert\mathcal{A}\rvert>1$ in the limit and that it holds $\lvert B_r(s,a)\rvert\leq Cf(r)$ for some increasing function $f$ uniformly. By assumption, every state-action pair must be reachable in the span of $M-1$ steps, implying $B_{M-1}(s,a)=\mathcal{S}\times\mathcal{A}$. The upper bounds on $\varepsilon$ and $\rho$ then imply
    $$\lvert\mathcal{S}\rvert\lvert\mathcal{A}\rvert(\varepsilon\rho)^{M-1}\leq Cf(M-1)(\varepsilon\rho)^{M-1}\leq Cf(M-1)(\lvert\mathcal{A}\rvert d)^{-(M-1)}.$$
    In the limit, it holds $(\lvert\mathcal{A}\rvert d)^{-1}\leq\frac{1}{2}$ for a fixed constant $c$. Thus, if the reachable sets have subexponential growth, $\log f(r)=o(r)$, then necessarily $\lvert\mathcal{S}\rvert\lvert\mathcal{A}\rvert(\varepsilon\rho)^{(M-1)}\to0$. If the exponential growth is of order strictly smaller than its maximum, $\lvert\mathcal{A}\rvert d$, or the exponential rate matches its maximum, but either $\varepsilon<\lvert\mathcal{A}\rvert^{-1}$ is chosen in the limit or $\rho<d^{-1}$, we likewise have $\lvert\mathcal{S}\rvert\lvert\mathcal{A}\rvert(\varepsilon\rho)^{(M-1)}\to0$. Only if the exponential growth matches its maximum rate and we choose $\varepsilon=\lvert\mathcal{A}\rvert^{-1}$ in the limit with $\rho=d^{-1}$ we obtain $\lvert\mathcal{S}\rvert\lvert\mathcal{A}\rvert(\varepsilon\rho)^{(M-1)}=\mathcal{O}(1)$.

    All in all, once the state-action space is large enough, apart from the degenerate case of a deterministic, choice-free MDP, the factor $(\varepsilon\rho)^{-2(M-1)}$ becomes necessarily worse than the factor $\lvert\mathcal{S}\rvert\lvert\mathcal{A}\rvert(\varepsilon\rho)^{-(M-1)}$ unless the number of reachable state-action pairs in at most a given number of steps grows by its maximum possible rate, exploration is uniform, and environment transitions are uniform. Even in the latter case, the dependency can only be worse by a constant. The maximum growth-rate can only be achieved in environments that branch out at an exponential rate without non-negligible merging and cycling of branches, or bottlenecking. In local finite-dimensional environments such as GridWorlds, mazes, and lattice models, forward reachable sets typically grow polynomially. Even in more complex, finite, examples like Atari games or discretized MuJoCo environments the dependency can only be worse if uniform exploration is chosen, which is rarely the case in practice, or under the assumption that in these environments there are not too many possibilities to reach the same state via different trajectories, return to the same state, or narrow bottleneck states, all while the amount of possible reachable states expands exponentially.
\end{remark}

\subsection{Worst-Case Examples}
\label{sec:worst-case-examples}

We now give the examples used in the proof of
Theorem~\ref{thm:inner-loop-worst-case}.

\begin{proposition}
\label{prop:asynchronous-regression-lower-bound}
Let $\theta,Q_0\in\mathbb R$, $(\zeta_j)_{j\geq1}$ be independent centered random variables with variance $\sigma^2>0$, $(I_j)_{j\geq1}$ be an arbitrary $\{0,1\}$-valued visitation process
independent of $(\zeta_j)_{j\geq1}$, and let \( N_k:=\sum_{j=1}^k I_j. \)
Assume that $\alpha_j\in[0,1]$ is measurable with respect to
$\sigma(I_1,\ldots,I_j)$, and consider
\[
    Q_j
    =
    Q_{j-1}
    +
    I_j\alpha_j(\theta+\zeta_j-Q_{j-1}).
\]
Then
\[
    \mathbb E[(Q_k-\theta)^2]
    \geq
    \frac{
        (Q_0-\theta)^2\sigma^2
    }{
        \mathbb E[N_k](Q_0-\theta)^2+\sigma^2
    }.
\]
In particular, if
\(
    \mathbb E[N_k]= ck
\)
and $Q_0\neq\theta$, then
\[
    \mathbb E[(Q_k-\theta)^2]
    =
    \Omega\!\left(\frac{\sigma^2}{k}\right).
\]
If $(I_j)_{j\geq1}$ are independently distributed with
\(
    \mathbb P(I_j=1)=\xi,
\) for
\(
    \alpha_j=\tfrac1{d+cj}
\)
it holds
\[
    \mathbb E[(Q_k-\theta)^2]\begin{cases}
        \sim
    \frac{\xi\sigma^2}{c(2\xi-c)k},
    \quad &0<c<2\xi\\
    =
    \Theta\!\left(\frac{\log k}{k}\right), &c=2\xi\\
    =
    \Theta\!\left(k^{-2\xi/c}\right), &c>2\xi
    \end{cases}
\]
and for $\alpha_j=\tfrac{1}{d+cN_j}$ it holds for $0<c\leq1$,
\[
    \mathbb E[(Q_k-\theta)^2]
    \sim
    \frac{\sigma^2}{c(2-c)\xi k}.
\]
\end{proposition}

\begin{proof}
Condition on $\sigma(I_1,\ldots,I_k)$ and let
\[
    1\leq\tau_1<\cdots<\tau_{N_k}\leq k
\]
denote the stopping times where a non-zero update occurs. Conditional on the visitation process, the stepsizes
at these iterations are deterministic, while the corresponding noises remain
independent, centered, and have variance $\sigma^2$. Recursion to base gives
\[
    Q_k-\theta
    =
    \prod_{i=1}^{N_k}(1-\alpha_{\tau_i})(Q_0-\theta)
    +
    \sum_{j=1}^{N_k}
    \alpha_{\tau_j}
    \prod_{i=j+1}^{N_k}(1-\alpha_{\tau_i})
    \zeta_{\tau_j}.
\]
Moreover,
\[
    \sum_{j=1}^{m}
    \alpha_{\tau_j}
    \prod_{i=j+1}^{m}(1-\alpha_{\tau_i})
    =
    1-
    \prod_{i=1}^{m}(1-\alpha_{\tau_i}).
\]
The cross terms vanish after taking conditional expectation. Therefore, applying Cauchy-Schwarz and subsequently minimizing over
\[
    x=
    \prod_{i=1}^{m}(1-\alpha_{\tau_i})\in[0,1]
\]
for any fixed $N_k=m\in\mathbb{N}_0$ gives
\begin{align*}
\mathbb E\!\left[
    (Q_k-\theta)^2
    \mid I_1,\ldots,I_k
\right]&=
\left(
    \prod_{i=1}^{N_k}(1-\alpha_{\tau_i})
\right)^2
(Q_0-\theta)^2
+
\sigma^2
\sum_{j=1}^{N_k}
\left(
    \alpha_{\tau_j}
    \prod_{i=j+1}^{N_k}(1-\alpha_{\tau_i})
\right)^2\\
&\geq
\left(
    \prod_{i=1}^{N_k}(1-\alpha_{\tau_i})
\right)^2
(Q_0-\theta)^2
+
\frac{\sigma^2}{N_k}
\left(
    1-
    \prod_{i=1}^{N_k}(1-\alpha_{\tau_i})
\right)^2\\
&\geq
\frac{
    (Q_0-\theta)^2\sigma^2
}{
    N_k(Q_0-\theta)^2+\sigma^2
}.
\end{align*}
Note that for $m=0$ the same estimate follows directly from $Q_k=Q_0$. Taking
expectations and applying Jensen's inequality then yields the first assertion. For the additional assertion, write
\(
    v_k:=\mathbb E[(Q_k-\theta)^2].
\)
Under independent Bernoulli visitation and $\alpha_j$ not dependent on $N_k$,
\[
    v_{k+1}
    =
    \left(
        1-\xi(2\alpha_{k+1}-\alpha_{k+1}^2)
    \right)v_k
    +
    \xi\alpha_{k+1}^2\sigma^2.
\]
For $\alpha_k=(d+ck)^{-1}$,
\[
    v_{k+1}
    =
    \left(
        1-\frac{2\xi/c}{k}
        +O(k^{-2})
    \right)v_k
    +
    \frac{\xi\sigma^2/c^2}{k^2}
    +
    O(k^{-3}).
\]
The same technique as the proofs of Appendix~\ref{app:proofs_inner} but keeping the higher-order terms gives the three stated cases. For state-action dependent stepsizes the same recursion is considered at the
local visit count, where the visitation probability equals one. After $m$
visits,
\[
    \mathbb E[(Q-\theta)^2]
    \sim
    \frac{\sigma^2}{c(2-c)m}.
\]
Since $N_k/k\rightarrow\xi$ almost surely and the event $N_k=0$ has
exponentially decreasing probability, the final assertion follows.
\end{proof}

\begin{proposition}
\label{prop:globally-soft-lower-bound}
Assume an MDP satisfying Assumption~\ref{ass:analysis} with the same number of actions and $\lvert\mathcal{A}\rvert\ge2$ at every state and a globally soft state-action distribution that samples uniformly from $\mathcal S$ and, conditional on a state, samples every action with probability $\lvert\mathcal S\rvert\xi$ save for one distinguished action with the remaining probability, where $0<\xi<1$. Furthermore, assume that the rewards are drawn independently and identically distributed from a centered distribution with variance $\sigma^2$ and assume $\gamma=0$. Then, for stepsizes satisfying the visitation-measurability condition of Proposition~\ref{prop:asynchronous-regression-lower-bound}, including deterministic state-action independent stepsizes as well as deterministic state-action dependent stepsizes it holds
\[
    e_n^{(k)}
    =
    \Omega\!\left(
        \frac{
            |\mathcal S||\mathcal A|\sigma^2
        }{
            \xi k
        }
    \right).
\]
\end{proposition}

\begin{proof}
The example fulfills the assumptions of Proposition~\ref{prop:asynchronous-regression-lower-bound} for all non-distinguished coordinates. Applying the Proposition coordinatewise with an arbitrary non-zero initial error gives
\[
    e_n^{(k)}
    =
    \Omega\!\left(
        \frac{
            |\mathcal S|(|\mathcal A|-1)\sigma^2
        }{
            \xi k
        }
    \right)
    =
    \Omega\!\left(
        \frac{
            |\mathcal S||\mathcal A|\sigma^2
        }{
            \xi k
        }
    \right),
\]
where the final equality follows from $|\mathcal A|\geq2$.
\end{proof}

\begin{proposition}
\label{prop:doeblin-reset-chain}
Let $M\geq2$ and $0<\rho\leq \frac12$. Consider a chain MDP with one action and state
space
\(
    \mathcal S=\{0,\ldots,M-1\},
\)
that transitions forward (looping back to $0$ if it reached the end) with probability $\rho$ and back to zero with probability $1-\rho$ and starts with the chain's stationary distribution. Furthermore, assume rewards are drawn independently and identically distributed from a centered distribution with variance $\sigma^2$ and assume $\gamma=0$. Then, the Doeblin ergodic state-action distribution satisfies Assumption~\ref{ass:analysis} and for arbitrary state-action independent stepsizes as well as state-action dependent stepsizes it holds
\[
    e_n^{(k)}
    =
    \Omega\!\left(
        \frac{\sigma^2}{k}
        \frac{
            1+\rho+\cdots+\rho^{M-1}
        }{
            \rho^{M-1}
        }
    \right).
\]
\end{proposition}

\begin{proof}
Every positive transition probability in the stochastic construction is at
least $\rho$. Moreover, from $i$ to $j\geq i$ one can move forward $j-i$
times, whereas for $j<i$ one can first reset to $0$ and subsequently move
forward to $j$. Starting from $M-1$, one first moves to $0$. Thus every pair
of state-action pairs can be connected by a path of length at most $M-1$ and the Doeblin ergodic state-action distribution satisfies Assumption~\ref{ass:analysis}. The example fulfills the assumptions of Proposition~\ref{prop:asynchronous-regression-lower-bound} for state $M-1$. The stationary probabilities satisfy
\(
    \pi(i)=\rho^i\pi(0),
    \,
    0\leq i\leq M-1,
\)
and therefore
\[
    \pi(M-1)
    =
    \frac{
        \rho^{M-1}
    }{
        1+\rho+\cdots+\rho^{M-1}
    }.
\]
Denoting the number of visits to state $M-1$ as $N_k$ it holds
\[
    \mathbb E[N_k]
    =
    k
    \frac{
        \rho^{M-1}
    }{
        1+\rho+\cdots+\rho^{M-1}
    }.
\]
and applying the Proposition with an arbitrary non-zero initial error hence gives
\[
    e_n^{(k)}
    =
    \Omega\!\left(
        \frac{\sigma^2}{k}
        \frac{
            1+\rho+\cdots+\rho^{M-1}
        }{
            \rho^{M-1}
        }
    \right).
\]
Since $\varepsilon=1$ because each state has only one action, the assertion holds.
\end{proof}

\begin{remark}
    It is possible to extend the examples of Propositions~\ref{prop:globally-soft-lower-bound}~and~\ref{prop:doeblin-reset-chain} to non-trivial examples with $\gamma\neq0$ by modifying the centered random variables to martingale differences of a process that may depend on the visitation process. This is omitted for the sake of simplicity and because it is already sufficient to present the given examples in order to show the worst-case dependencies of Theorem~\ref{thm:inner-loop-worst-case}.
\end{remark}

\begin{proof}(Theorem~\ref{thm:inner-loop-worst-case})
The first assertion follows from
Proposition~\ref{prop:asynchronous-regression-lower-bound} by considering one
state-action pair with one update at every iteration. The second follows from the example in
Proposition~\ref{prop:globally-soft-lower-bound}. The third follows from the example in
Proposition~\ref{prop:doeblin-reset-chain}.
\end{proof}

\subsection{Convergence Result}
\label{app:proofs_conv}

    \begin{proof}(Corollary~\ref{thm:conv-result})
        Let $\mathcal{F}\coloneqq(\mathcal{F}_{n}^{(0)})_{n\in\mathbb N_0}$ be the filtration at inner loop starts. Using the bound $\|x\|_\infty\le \|x\|_2$ together with Jensen's inequality, it holds 
    \[
    \mathbb E\!\left[\| Q_n^{(K_n)} - T^{*}Q_n^{(0)} \|_\infty \,\middle|\, \mathcal F_{n}^{(0)}\right]
    \le \left(\mathbb E\!\left[\| Q_n^{(K_n)} - T^{*}Q_n^{(0)} \|_2^2 \,\middle|\, \mathcal F_{n}^{(0)}\right]\right)^{\!1/2}.
    \]
    Plugging in the inner loop bound of Theorem~\ref{prop:inner-conv} at the final iterate $k=K_n$ yields
    \[
    \mathbb E\!\left[\| Q_n^{(K_n)} - T^{*}Q_n^{(0)} \|_2^2 \,\middle|\, \mathcal F_{n}^{(0)}\right]
    \le C_1(K_n)\,\|Q_{n}^{(0)} - Q^* \|_{\infty}^2 + C_2(K_n)
    = C_1(K_n)\,E_n^2 + C_2(K_n)\,.
    \]
    Taking square roots, applying subadditivity and adding the $\gamma E_n$ term, which is $\mathcal F_{n}^{(0)}$-measurable, gives 
    \begin{align}
    \label{eq:outer}
    \mathbb E\!\left[E_{n+1} \,\middle|\, \mathcal{F}_{n}^{(0)} \right]
    \;\le\; \gamma\,E_n
    \;+\;\sqrt{C_1(K_n)}\,E_n + \sqrt{C_2(K_n)}\,.   
    \end{align}

    Hence, from Proposition~\ref{thm:approx-contraction} we have
        \begin{equation*}
            \mathbb E\!\left[\big\| Q_{n+1}^{(0)} - Q^* \big\|_\infty \,\middle|\, \mathcal{F}_{n}^{(0)} \right]
            \;\le\; \gamma\,\big\| Q_{n}^{(0)} - Q^* \big\|_\infty
            \;+\;\sqrt{C_1(K_n)}\,\|Q_{n}^{(0)} - Q^* \|_{\infty} + \sqrt{C_2(K_n)},
        \end{equation*}
       for all $n\ge 0$ and the functions $C_1$, $C_2$ defined in Theorem~\ref{prop:inner-conv}. Set $Z_n:=\|Q_n^{(0)}-Q^*\|_\infty$ and define deterministic, nonnegative sequences
        \[
        A_n:=\sqrt{C_1(K_n)},\qquad
        B_n:=\sqrt{C_2(K_n)},\qquad
        D_n:=1-\gamma\in(0,1\rbrack.
        \]
        Then the one–step inequality rewrites as
        \[
        \mathbb{E}[Z_{n+1}\mid \mathcal{F}_{n}^{(0)}]
        \;\le\; Z_n\,(1+A_n-D_n)\;+\;B_n.
        \]
        Suppose that 
        $\sum_{n=0}^\infty K_n^{-\frac12}<\infty$.
        Since $C_1(K),C_2(K)=\mathcal{O} (K^{-1})$ we have
        \[
        \sum_{n=1}^\infty A_n \;=\; \sum_{n=1}^\infty \sqrt{C_1(K_n)}
        \;<\;\infty,
        \]
        and similarly $\sum_{n=1}^\infty B_n<\infty$, while
        \[
        \sum_{n=1}^\infty D_n \;=\; \sum_{n=1}^\infty (1-\gamma)\;=\;\infty.
        \]
        Therefore, the conditions of Corollary~\ref{cor:RS} are satisfied for the adapted, nonnegative process $(Z_n)_{n\ge 0}$.
        Hence $Z_n\to 0$ almost surely, i.e., we have verified that
        \[
        \|Q_n^{(0)}-Q^*\|_\infty \;\longrightarrow\; 0 \qquad \text{a.s. as } n\to\infty.
        \]
    \end{proof}

\subsection{Auxiliary Result}

\begin{theorem}[Theorem~1 in \cite{ROBBINS1971233}]\label{thm:RS}
Let $(\Omega,\mathcal A,\mathcal F,\mathbb P)$ be a filtered probability space, $(Z_k)_{k\in\N}$, $(A_k)_{k\in\N}$, $(B_k)_{k\in\N}$ and $(C_k)_{k\in\N}$ be non-negative and $\mathcal F$-adapted stochastic processes such that
\[\sum_{k=0}^\infty A_k<\infty \quad \text{and}\quad \sum_{k=0}^\infty B_k<\infty\]
almost surely. Moreover, suppose
\[\E[Z_{k+1}\mid \mathcal F_k] \le Z_k (1+A_k) + B_k - C_k. \]
Then 
\begin{enumerate}
\item there exists an almost surely finite random variable $Z_\infty$ such that $Z_k\to Z_\infty$ almost surely for $k\to\infty$,
\item it holds that $\sum_{k=0}^\infty C_k<\infty$ almost surely. 
\end{enumerate}
\end{theorem}

\begin{proof}(Corollary~\ref{cor:RS})
    Setting $C_k=Z_kD_k$ for all $k\in\mathbb N$ in the above theorem readily yields the assertion.
\end{proof} 
    
\section{TUF Design: Details and Proofs of Section~\ref{sec:cycle-design}}
\label{app:proofs_cl_design}

\subsection{Quasi-Optimal TUF Schedules}
In this section, we give more details on the construction of the optimal TUF design. Recall that we want to choose the cycle lengths $(K_n)$ with the aim of minimizing the total computational cost for a given target accuracy. The cost of computing $Q_N^{(0)}$ is given as
\[{\mathrm{cost}}(Q_N^{(0)}) = \sum_{j=0}^{N-1} K_j\,. \]
Given $\delta>0$, the goal is to select $N$ and $(K_n)_{n=0}^{N-1}$ that solve the (relaxed) constrained optimization problem 
\begin{equation} \label{eq:constrproblapp} \min_{N\in\N,(K_n)_{n=0}^{N-1}\in\mathbb R^{N}}\ {\mathrm{cost}}(Q_{N}^{(0)}) \quad \text{s.t.}\quad e_N:=\E[E_N]\le \delta\,. 
\end{equation}

As observed in Section~\ref{sec:cycle-design}, for any effective contraction factor \(\mu\in(\gamma,1)\) a sufficiently large minimal cycle can be enforced such that for all $n\in\N_0$,
\begin{equation} \label{eq:mincycleapp}
    0 <\gamma + \sqrt{C_1(K_n)} \le \mu <1
\end{equation}
Thus, taking expectation on both sides in Equation~\eqref{eq:outer-recursion} 
yields
\begin{equation*}
     e_{n+1} \le \mu\, e_n + \sqrt{C_2(K_n)}, \qquad n \in \N_{0}\,.
\end{equation*}
Unrolling this recursion gives
$
    e_n \le \mu^n e_0 + \sum_{j=0}^{n-1}\mu^{n-1-j}\sqrt{C_2(K_j)}
$
for all $n \in \N$.
From now on, we optimize this upper bound with
\begin{align} \label{eq:pql-unroll_app}
    b_n:= b_n\big((K_j)_{j=0}^{n-1}\big):=\mu^n e_0 + \sum_{j=0}^{n-1}\mu^{n-1-j}\sqrt{C_2(K_j)}, \quad n \in \N
\end{align}
under the additional constraint that $\min_{n} K_n \ge K_{\min}(\mu)$. Thus the resulting schedules certify $e_N\le\delta$. For simplicity, we allow the cycle lengths $(K_n)$ to be positive real numbers.  If we consider a fixed cycle length we simply write $b_n = b_n(K)$.
As discussed in Section~\ref{sec:cycle-design}, we enforce the error constraint $b_N\le \delta$ by decomposing it into 
\[ \mu^N e_0 \le \frac{\delta}2\quad \text{and}\quad \sum_{j=0}^{N-1}\mu^{N-1-j}\sqrt{C_2(K_j)}\le \frac\delta 2\,.\]
This has the advantage that it fixes the number of required outer loops to 
$$N(\delta)\ge\Bigg\lceil \frac{\log(\delta/(2e_0))}{\log(\mu)} \Bigg\rceil$$ 
and reduces the design problem to selecting $K_n(\delta),\ n=0,\dots,N(\delta)-1$. While this results in a simpler constraint optimization problem to be solved, a-priori, it is unclear whether an asymmetric splitting of the two error terms may improve the complexity. Therefore, we first introduce our notion of optimality. We are interested in TUF design choices that, asymptotically for $\delta\to0$, can only be improved by constants. 

\begin{definition}[Quasi-optimal TUF schedule]\label{def:quasi-optimal}
For $N\in\mathbb N$ and given a sequence of cycle lengths $(K_j,j=0,\dots,N-1)\subset \mathbb R_+$ consider $b_N = b_N\big((K_j)_{j=0}^{N-1}\big)$ defined in \eqref{eq:pql-unroll_app}.
    \begin{enumerate}
    \item Let $(N(\delta),K(\delta,N(\delta)))_{\delta>0}$ be a family of integers $N(\delta)\in \mathbb N$ and positive real numbers $K(\delta,N(\delta))\in\mathbb R_+$ that satisfy $b_{N(\delta)}(K(\delta,N(\delta)))\le \delta$ for all sufficiently small $\delta>0$. We say that $(N(\delta),K(\delta,N(\delta)))_{\delta>0}$ is a \textit{quasi-optimal fixed target update frequency schedule} if 
\[ N(\delta) \, K(\delta,N(\delta)) \in \mathcal O\big( \inf\big\{ \hat N \hat K: b_{\hat N}(\hat K) \le \delta,\ \hat N\in\mathbb N,\ \hat K>0\big\}\big)\quad \text{as}\ \delta\to0\,.\]
    \item Let $(N(\delta),K_j(\delta,N(\delta)),0\le j\le N(\delta)-1)_{\delta>0}$ be a family of integers $N(\delta)\in \mathbb N$ and positive, real-valued sequences $(K_j(\delta,N(\delta)),j=0,\dots, N(\delta)-1)\subset \mathbb R_+$ such that it holds $b_{N(\delta)}(K_j(\delta,N(\delta)),\ j=0,\dots, N(\delta)-1)\le\delta$ for all sufficiently small $\delta>0$. We say that $(N(\delta),K_j(\delta,N(\delta)),0\le j\le N(\delta)-1)_{\delta>0}$ is a \textit{quasi-optimal variable target update frequency schedule} if 
\[ \sum_{j=0}^{N(\delta)-1}\hspace{-8pt} K_j(\delta,N(\delta)) \hspace{-1pt}\in\hspace{-1pt} \mathcal O\big( \inf\big\{ \sum_{j=0}^{\hat N-1} \hspace{-2pt}\hat K_j: b_{\hat N}\big((\hat K_j)_{j=0}^{\hat N -1}\big) \hspace{-1pt}\le\hspace{-1pt} \delta,\ \hspace{-1pt} \hat N\in\mathbb N,\ \hspace{-1pt} \hat K_j>0\ \forall j<\hat N-1\big\}\big)\quad\]
    as $\delta\to0$.
    \end{enumerate}
\end{definition}

\subsection{Proofs of Sample Complexities}
\label{app:proofs-sample-complexity}

We first give concrete constants in the estimates $C_2(k)=O(k^{-1})$ for the
four settings of Theorem~\ref{prop:inner-conv}.

\begin{proposition}
\label{prop:TUFconstants}
Suppose the assumptions of Theorem~\ref{prop:inner-conv} hold. Then in all cases there exists a term $c_2>0$
such that
\[
    C_2(k)\leq\frac{c_2}{k},
    \qquad k\geq1.
\]
More precisely,
\begin{enumerate}
\item
under globally soft state-action distributions with state-action independent stepsizes
and $c=\xi/2$,
\begin{equation*}
c_2
=
\frac{
2(\sigma^2+2\gamma^2\|Q^*\|_\infty^2)
}{c^2}
\left(
    \frac{d+2c}{d+c}
\right)^2,
\end{equation*}

\item
under globally soft state-action distributions with state-action dependent stepsizes,
\begin{equation*}
c_2
=
\frac{
4|\mathcal S||\mathcal A|
(\sigma^2+2\gamma^2\|Q^*\|_\infty^2)
}{
c\xi
}
\left(
    \frac{5}{4c}+\frac{1}{d\mathrm e}
\right),
\end{equation*}

\item
under Doeblin ergodic state-action distributions with state-action independent
stepsizes and
\(
    c=\frac{(\varepsilon\rho)^{M-1}}{2M},
\)
\begin{equation*}
c_2
=
\frac{
2(\sigma^2+2\gamma^2\|Q^*\|_\infty^2)
}{c^2}
\left(
    \frac{d+2cM}{d+c}
\right)^2,\quad\text{and}
\end{equation*}

\item
under Doeblin ergodic state-action distributions with state-action dependent stepsizes,
\begin{equation*}
c_2
=
\frac{
4M|\mathcal S||\mathcal A|
(\sigma^2+2\gamma^2\|Q^*\|_\infty^2)c_2(d,c)
}{
c(\varepsilon\rho)^{M-1}
},
\end{equation*}
where $c_2(d,c)$ denotes the constant defined in
Theorem~\ref{prop:inner-conv}.
\end{enumerate}
\end{proposition}

\begin{proof}
Assume first state-action independent stepsizes. Then it holds
$$C_2(k)=c_2(k)2(\sigma^2+2\gamma^2\|Q^*\|_\infty^2),$$
so bounding $c_2(k)$ adequately yields the claimed bounds. For
globally soft state-action distributions and $c=\xi/2$, Theorem~\ref{prop:inner-conv} yields
\[
    c_2(k)
    =
    \left(
        \frac{d+2c}{d+c}
    \right)^2
    \frac{k}{(d+c(k+1))^2}\leq
    \frac{1}{c^2k}
    \left(
        \frac{d+2c}{d+c}
    \right)^2
\]
because $d+c(k+1)\geq ck$, which gives the first assertion. Now assume Doeblin ergodic state-action distributions with
\(
    c=\frac{(\varepsilon\rho)^{M-1}}{2M}
\). Then Theorem~\ref{prop:inner-conv} yields
\begin{align*}
    c_2(k)
    &\leq
    \left(
        \frac{d+cM}{d+c}
    \right)^2
    \left[
        \left(
            \frac{d+2cM}{d+cM}
        \right)^2
        \frac{Ml}{(d+cM(l+1))^2}
        +
        \frac{q}{(d+cM(l+1))^2}
    \right]\\
    &\leq
    \frac{1}{c^2k}
    \left(
        \frac{d+2cM}{d+c}
    \right)^2
\end{align*}
because $d+cM(l+1)\geq ck$, and since
\[
    \left(\frac{d+2cM}{d+cM}\right)^2\geq1,
\]
it also holds
\[
    \left(
        \frac{d+2cM}{d+cM}
    \right)^2Ml+q
    \leq
    \left(
        \frac{d+2cM}{d+cM}
    \right)^2k.
\]
Now assume state-action dependent stepsizes. Then it holds
$$C_2(k)=\lvert\mathcal{S}\rvert\lvert\mathcal{A}\rvert c_2(k)2(\sigma^2+2\gamma^2\|Q^*\|_\infty^2)$$
and again we only need to bound $c_2(k)$ adequately. For globally soft state-action distributions,
Theorem~\ref{prop:inner-conv} gives
\[
    c_2(k)
    \leq
    \frac{
    \frac{5}{4c}+\frac{1}{d\mathrm e}
    }{
    d+\frac{c\xi}{2}k
    }\leq
    \frac{2}{c\xi k}
    \left(
        \frac{5}{4c}+\frac{1}{d\mathrm e}
    \right),
\]
because
\(
    d+\frac{c\xi}{2}k
    \geq
    \frac{c\xi}{2}k
\). Finally, assume Doeblin ergodic state-action distributions. Then Theorem~\ref{prop:inner-conv} and an analogous inequality yields
\[
    c_2(k)
    \leq
    \frac{c_2(d,c)}
    {d+\frac{c(\varepsilon\rho)^{M-1}}{2M}k}
    \leq
    \frac{
    2Mc_2(d,c)
    }{
    c(\varepsilon\rho)^{M-1}k
    }.
\]
\end{proof}

\begin{proof}(Theorem~\ref{thm:pql-fixed-cl})
First, we suppress the lower bound $K\ge K_{\min}$ required in Equation~\eqref{eq:mincycleapp} and use $C_2(k)\leq\frac{c_2}{k}$ with the constant from Proposition~\ref{prop:TUFconstants}. Equation~\eqref{eq:pql-unroll_app} with constant cycle length \(K\) gives
    \[
    b_n = \mu^n e_0 + \sqrt{\frac{c_2}{K}}\frac{1-\mu^n}{1-\mu}.
    \]
    We consider the separate constraints
    \begin{equation}\label{eq:errdecomp}
        \mu^n e_0 \le \frac{\delta}{2} \quad \text{and}\quad 
        \sqrt{\frac{c_2}{K}}\frac{1-\mu^n}{1-\mu} \le \frac{\delta}{2}.
    \end{equation}
    Similarly to Theorem~5 in \cite{weissmann2022multileveloptimizationinverseproblems}, solving these constraints with equality and for \(n\) and \(K\) gives the choices: 
    \[
    N(\delta) = 
    \Big\lceil \frac{\log(\delta/(2e_0))}{\log(\mu)} \Big\rceil,\quad K(\delta) = 
    \frac{4c_2}{\delta^2}\Big(\frac{1-\mu^{N(\delta)}}{1-\mu}\Big)^2 
    \]

    Next we set $\mu=\frac{1+\gamma}2\in(\gamma,1)$. Since $K(\delta)\to\infty$ as $\delta\to0$, we have $K(\delta)\ge K_{\min}(\mu)$ for every sufficiently small $\delta>0$. Thus, the previously suppressed lower bound does not affect the asymptotic result. The associated computational cost satisfies
    \begin{align*}
        \textnormal{cost}(Q_{N(\delta)}^{(0)})
        = N(\delta)\,K 
        &\leq \Big\lceil \frac{\log((2e_0)/\delta)}{\log(2(1+\gamma)^{-1})} \Big\rceil
        \frac{16c_2}{(1-\gamma)^2\delta^2}.
    \end{align*}
    
    If we additionally assume \(R(s,a)\in[-C,C]\) for some $C>0$ it follows directly that \(\sigma^2\le C^2\), \(\|Q^*\|_\infty \le \tfrac{C}{1-\gamma}\) and hence with $c_2$ from Proposition~\ref{prop:TUFconstants} and assuming $\|Q_0^{(0)}\|_\infty\le \frac C{(1-\gamma)}$ the stated sample complexities of the theorem. 
    Finally, we have to justify quasi-optimality. Suppose we select arbitrary $\hat{N},\hat{K}$ satisfying $b_{\hat N}(\hat K)$. Then necessarily $\mu^{\hat N}e_0\leq\delta$, and hence $\hat N\geq N(2\delta)$. Moreover, 
    $$\sqrt{\frac{c_2}{\hat{K}}}\frac{1-\mu^{\hat N}}{1-\mu}\leq\delta,$$
    which implies 
    $$\hat K\geq\frac{c_2}{\delta^2}\bigg(\frac{1-\mu^{\hat N}}{1-\mu}\bigg)^2\geq K(2\delta).$$
    Consequently, it holds $N(2\delta)K(2\delta)\leq \hat{N}\hat{K}$, implying quasi-optimality.
\end{proof}

\begin{proof}(Theorem~\ref{thm:pql-growing-cl})

Since we do not fix the cycle lengths, we begin with the error decomposition of \eqref{eq:pql-unroll_app} into
\begin{equation*}
    \mu^N e_0 \le \frac{\delta}2 \quad \text{and}\quad  \sum_{j=0}^{N-1}\mu^{N-1-j}\sqrt{C_2(K_j)}\le\frac{\delta}2.
\end{equation*}
    Ignoring the required minimal cycle lengths and using $C_2(k)\leq\frac{c_2}{k}$ with the constant from Proposition~\ref{prop:TUFconstants}, the application of Theorem~8 in \cite{weissmann2022multileveloptimizationinverseproblems} with the identifications
    \[
        c = \mu,
        \qquad
        \ell_j = \frac{K_j}{c_2},
        \qquad
        \alpha = \tfrac{1}{2}
    \]
    gives a solution of the relaxed constrained problem 
    \begin{equation*} \min_{(K_n)_{n=0}^{N(\delta)-1}}\ {\mathrm{cost}}(Q_{N(\delta)}^{(0)}) \quad \text{s.t.}\quad \sum_{j=0}^{N(\delta)-1}\mu^{N(\delta)-1-j}\sqrt{\frac{c_2}{K_j}}\le\frac{\delta}2\,. 
    \end{equation*}
    This solution can be written as
    \[ N(\delta)
    = \Big\lceil \tfrac{\log(\frac{\delta}{2e_0})}{\log(\mu)} \Big\rceil\]
    and 
    \begin{equation*}
    \begin{split}
    K_j(\delta) = C_{\delta}\mu^{\frac{2}{3}(N(\delta)-1-j)}\,\quad  \text{ with } \quad 
    C_{\delta}
    &= \frac{4c_2}{\delta^2}
    \left(\frac{1-\mu^{\frac{2}{3}N(\delta)}}{1-\mu^{\frac{2}{3}}}\right)^2\,.
    \end{split}
    \end{equation*}
    It remains to verify that the required lower bound on the cycle lengths is satisfied. Since $K_j(\delta)$ is increasing in $j$, it suffices to consider $K_0(\delta)$. Since $K_0(\delta)\to\infty$ as $\delta\to0$, we have $K_j(\delta)\geq K_{\text{min}}$ for all $j=0,\dots,N(\delta)-1$ for every sufficiently small $\delta>0$. 
    The total costs can be computed by applying the geometric series as
    \begin{align*}
    {\mathrm{cost}}(Q_{N(\delta)}^{(0)})
    &\;=\; 
    \sum_{j=0}^{N(\delta)-1}\max(C_{\delta}\mu^{\frac{2}{3}(N(\delta)-1-j)},K_{\min}) 
    \;=\; 
    \frac{4c_2}{\delta^2}
    \left(\frac{1-\mu^{\frac{2}{3}N(\delta)}}{1-\mu^{2/3}}\right)^{\!3}.\label{eq:IC-costs}
    \end{align*}
    Further, we use
    $$1-\mu^{\frac{2}{3}}\geq\frac{2}{3}(1-\mu)=\frac{1}{3}(1-\gamma)$$
    due to concavity of $x\mapsto x^\frac{2}{3}$ on $[0,1]$, such that
    \[
    \left(\frac{1-\mu^{\frac{2}{3}N(\delta)}}{1-\mu^{2/3}}\right)^{3}
    = \mathcal{O}\!\Big(\frac{1}{(1-\gamma)^{3}}\Big).
    \]
    Together with $c_2$ from Proposition~\ref{prop:TUFconstants} and the bounds on $\sigma^2$ and $\|Q^*\|_\infty$ from the preceding proof this gives the stated sample complexities of the theorem.
    The argument for the quasi-optimality of the derived frequency update follows in line with the argument of the proof of Theorem~\ref{thm:pql-fixed-cl} showing that 
    \begin{align*} 
    &\sum_{j=0}^{N(2\delta)-1} K_j(2\delta) = \left(\frac{\delta}{\sqrt{c_2}}\right)^{-2}
    \left(\frac{1-\gamma^{\frac{2}{3}N(2\delta)}}{1-\gamma^{2/3}}\right)^{\!3}\\ &\le \inf\big\{ \sum_{j=0}^{\hat N-1} \hat K_j: b_{\hat N}(\hat K_j,\ j=0,\dots, \hat N-1) \le \delta,\ \hat N\in\mathbb N,\ \hat K_j>0\ \forall j<\hat N-1\big\} \\ &\le \sum_{j=0}^{N(\delta)-1} K_j(\delta) = \left(\frac{\delta}{2\sqrt{c_2}}\right)^{-2}
    \left(\frac{1-\gamma^{\frac{2}{3}N(\delta)}}{1-\gamma^{2/3}}\right)^{\!3}\,.
    \end{align*}
\end{proof}

\vskip 0.2in
\bibliography{references}

\end{document}